\documentclass[final,hidelinks,onefignum,onetabnum]{siamart251216}

\usepackage{amsmath}
\usepackage{lipsum}
\usepackage{amsfonts}
\usepackage{amssymb}
\usepackage{graphicx}
\usepackage{algorithmic}
\usepackage{algorithm}
\usepackage{booktabs}
\usepackage{multirow}
\PassOptionsToPackage{url}{hyperref}
\usepackage{enumitem}
\usepackage{bbm}
\usepackage{bm}
\usepackage{tikz, tikz-cd}
\usetikzlibrary{shapes.geometric, arrows.meta, positioning, calc,
                decorations.pathreplacing, fit, backgrounds}

\makeatletter
\AddToHook{cmd/caption/before}[neuraltsc/figure-caption-spacing]{%
  \ifx\@captype\@figtxt
    \ifhmode\par\fi
    \nointerlineskip
    \setlength{\abovecaptionskip}{5pt}%
  \fi
}
\makeatother

\definecolor{boxbluedraw}{RGB}{58, 94, 120}
\definecolor{boxbluefill}{RGB}{228, 236, 243}
\definecolor{boxbrowndraw}{RGB}{186, 133, 81}
\definecolor{boxbrownfill}{RGB}{253, 246, 240}
\definecolor{textred}{RGB}{178, 34, 34}
\definecolor{textorange}{RGB}{210, 105, 30}
\definecolor{boxgreendraw}{RGB}{46, 139, 87}
\definecolor{boxgreenfill}{RGB}{230, 245, 232}
\definecolor{corrblue}{RGB}{50, 120, 190}
\definecolor{nngreen}{RGB}{80, 170, 80}
\usepackage[normalem]{ulem}
\ifpdf
  \DeclareGraphicsExtensions{.eps,.pdf,.png,.jpg}
\else
  \DeclareGraphicsExtensions{.eps}
\fi

\newsiamremark{remark}{Remark}
\newsiamremark{hypothesis}{Hypothesis}
\crefname{hypothesis}{Hypothesis}{Hypotheses}
\newsiamthm{claim}{Claim}
\crefname{claim}{Claim}{Claims}
\newsiamthm{exm}{Example}
\crefname{exm}{example}{examples}
\Crefname{exm}{Example}{Examples}

\headers{Neural Time-Spectral Compensation}{Z. Liang and H. Gao}

\title{\textbf{Neural} \textbf{T}ime-\textbf{S}pectral
\textbf{C}ompensation for Uniformly Accurate Integrators from Relativistic
to Nonrelativistic Multiscale Regimes\thanks{\funding{This work was supported by the National Natural Science Foundation of China under grant 12572138.}}}

\author{Zhangyong Liang\thanks{National Center for Applied Mathematics, Tianjin University, Tianjin, 300072, China (\email{zyliang1994@tju.edu.cn}).}
\and Huanhuan Gao\thanks{Corresponding author. School of Mechanical and Aerospace Engineering, Jilin University, Changchun, 130025, China (\protect\href{mailto:gao_huanhuan@jlu.edu.cn}{gao\_huanhuan@jlu.edu.cn}).}}

\usepackage{amsopn}

\makeatletter
\newcommand*{\addFileDependency}[1]{% argument=file name and extension
  \typeout{(#1)}% latexmk will find this if $recorder=0 (however, in that case, it will ignore #1 if it is a .aux or .pdf file etc and it exists! if it doesn't exist, it will appear in the list of dependents regardless)
  \@addtofilelist{#1}% if you want it to appear in \listfiles, not really necessary and latexmk doesn't use this
  \IfFileExists{#1}{}{\typeout{No file #1.}}% latexmk will find this message if the file doesn't exist (yet)
}
\makeatother

\usepackage{placeins}

\makeatletter
\providecommand{\headerps@out}[1]{}
\def\bibcite#1#2{\svbibcite{#1}{#2}}
\makeatother

\ifpdf
\hypersetup{
  pdftitle={Neural Time-Spectral Compensation for Uniformly Accurate Integrators from Relativistic to Nonrelativistic Multiscale Regimes},
  pdfauthor={Zhangyong Liang, Huanhuan Gao}
}
\fi

\begin{document}

\maketitle

\begin{abstract}
In this paper, we propose \textbf{Neural} \textbf{T}ime-\textbf{S}pectral
\textbf{C}ompensation (NeuralTSC), a hybrid Schur-residual preconditioner
for parallel-in-time integration of dispersive wave equations.
As the multiscale parameter $\varepsilon$ decreases from the relativistic regime ($\varepsilon\to1$)
to the nonrelativistic limit ($\varepsilon\to0$), the carrier frequencies scale as
$\mathcal{O}(\varepsilon^{-2})$. At a fixed time step, classical
integrators can lose accuracy as $\varepsilon$ decreases, particularly
when the step is comparable to the oscillation period.
Pure neural operators struggle to resolve rapid
carriers and stall at their approximation floor. Exploiting this
separation of scales, NeuralTSC delegates the fast carriers and
commuting unitary dynamics to numerical propagation, while a neural
operator compensates the remaining slowly varying phase and envelope
defects in demodulated parameters without modifying the fine discrete
equations. Our framework comprises two complementary realizations:
Schur-residual correction between successive sweeps, and
coarse-propagator compensation, which embeds the learned
correction directly into the coarse propagator. We derive the exact
singular spectrum of the Schur Jacobian for a causal unitary model and
establish sufficient conditions for local contraction of a
reduced-inverse preconditioner. Numerical experiments across five wave
equations demonstrate robust generalization to out-of-distribution data
and varying problem resolutions, and validate substantial reductions in
iteration counts and wall-clock time relative to classical splitting
methods, sequential uniformly accurate integrators, and classical
Parareal in stiff oscillatory regimes, while fourth-order splitting
remains competitive for weak oscillations.
\end{abstract}



\section{Introduction}\label{sec:introduction}

We study parallel-in-time integration for a class of dispersive wave
equations from the relativistic regime to the nonrelativistic limit.
These equations arise in quantum mechanics and wave propagation
\cite{grundland1992,messiah2014,bao2012analy}. We consider the nonlinear
Klein--Gordon equation~\cite{bao2019jcp}, the linear Dirac
equation~\cite{bao2016dirac}, and the nonlinear Dirac equation~\cite{cai2021uni}.
We also study two coupled systems: Klein--Gordon--Schr\"odinger~\cite{bao2017uniform}
and Klein--Gordon--Dirac~\cite{yi2019kgd}.
As $\varepsilon$ decreases from order one toward zero, the relativistic
components develop rapid temporal oscillations. A coarse propagator
may capture the dominant oscillations yet accumulate phase errors
across time blocks. Our aim is to correct these errors in fewer
iterations while preserving the discrete equations of a prescribed
fine integrator.

The nonlinear Klein--Gordon equation illustrates this scale separation:
\begin{equation}\label{eq:kg_intro}
\varepsilon^{2}\, \partial_{tt} u
\;-\; \Delta u
\;+\; \frac{1}{\varepsilon^{2}}\, u
\;+\; f(u)
\;=\; 0,
\qquad x\in\Omega,\ \ t>0,\ \ 0<\varepsilon\le 1,
\end{equation}
with suitable initial and boundary conditions. In the nonrelativistic
regime $\varepsilon\ll1$, the model considered here has temporal
oscillations on the $\mathcal O(\varepsilon^2)$ scale and spatial
wavelengths on the $\mathcal O(1)$ scale. Standard time discretizations
require small steps to resolve the fast oscillations
\cite{bao2014mti,bao2012analy}.

Multiscale time integrators (MTI) treat the dominant phases
$e^{\pm it/\varepsilon^2}$ analytically, so the time grid need not
resolve each oscillation. A typical multiscale formulation
\cite{bao2014mti,bao2017uniform} writes the solution on the step
$[t_n,t_{n+1}]$ as
\begin{equation}\label{eq:mdf_intro}
u(x,t_{n}+s)
\;=\;
e^{\,i s/\varepsilon^{2}}\, z_{+}^{n}(x,s)
\;+\;
e^{-i s/\varepsilon^{2}}\, z_{-}^{n}(x,s)
\;+\;
r^{n}(x,s),
\qquad 0\le s\le \tau ,
\end{equation}
where $\tau$ is the fine time step, $z_{+}^{n}$ and $z_{-}^{n}$ are
slowly varying envelopes, and $r^n$ is the remainder outside the leading
oscillatory spectrum. We write $u(t)$ for a trace at a fixed spatial
point, suppressing spatial and step indices in $z_\pm$. The integrator
advances the envelopes numerically \cite{bao2014mti,bao2017uniform,bao2019comp}.

The oscillatory variables differ across equations, but the difficulty
for time-parallel integration is the same. Uniform accuracy describes
the fine discretization, while the coarse sweep governs iteration convergence.
Even when the coarse propagator resolves the fast carriers, phase and
envelope errors can persist over successive sweeps: non-commuting
operator terms, nonlinear envelope coupling, and phase-characteristic
errors are costly to invert in a coarse sweep, whereas standalone
neural operators suffer from spectral bias on
$\mathcal{O}(\varepsilon^{-2})$ carriers~\cite{rahaman2019,xu2019freq}
and plateau at their approximation floor without fine-grid correction.
Analogously to HINTS~\cite{zhang2022hybrid}, which pairs numerical
relaxation for high spatial frequencies with a learned correction for
low frequencies, we remove known carrier phases so the neural operator
acts solely on the slowly varying defects left by the numerical sweep.

Building on this principle of spectral complementarity, we propose
\textbf{Neural} \textbf{T}ime-\textbf{S}pectral
\textbf{C}ompensation (NeuralTSC), a hybrid
preconditioner for the parallel-in-time integration of dispersive
wave equations. In \eqref{eq:mdf_intro}, the numerical
integrator resolves the leading carriers at physical time frequencies
$\omega=\pm\varepsilon^{-2}$. In the carrier frame, a small frequency
$|\nu|$ corresponds to slow modulation of these oscillations. The
network corrects selected phase and envelope errors in this frame.

All five equation families impose the same matching condition at time-block
interfaces. Let $\Psi_{\tau}^{\varepsilon}$ denote
one step of the fine integrator for the equation under consideration.
The $m$-fold composition $F_{\varepsilon}=(\Psi_{\tau}^{\varepsilon})^m$ advances the full
state over a block of duration $H=m\tau$. We call the interfaces
C points and denote the state at C point $j$ by $C_j$. The nonlinear
C-point Schur residual is
\begin{equation}\label{eq:intro_schur}
\mathcal{S}_{\varepsilon,m}(C)_j
=F_{\varepsilon}(C_j)-C_{j+1}.
\end{equation}
An interface error can follow a characteristic of the fine map and
produce only a small Schur residual. We call these weakly observed
directions a \emph{phase-characteristic near-nullspace}. The network
estimates a correction in selected directions from the computable
residual and the current state; the fine map remains unchanged.

Between successive numerical sweeps, the residual-correction variant evaluates
the Schur residual at the post-sweep C points and predicts a correction
from demodulated features. At the C points this gives

\begin{equation}\label{eq:intro_update}
C^{(k+1)}
=\mathcal{T}_{G}\!\left(C^{(k)}+\alpha_k\,\delta C_{\theta}^{(k)}\right),
\qquad
\delta C_{\theta}^{(k)}
\approx
\operatorname{Res}_C P_\varepsilon(U_\varepsilon^\star-Z^{(k)}),
\end{equation}
where $C^{(k)}=\operatorname{Res}_C Z^{(k)}$ restricts the post-sweep
trajectory $Z^{(k)}$ to the C points. The network with parameters
$\theta$ estimates the projected error relative to the sequential fine
trajectory $U_\varepsilon^\star$. We define the full-grid projector
$P_\varepsilon$ in \cref{subsec:method_characteristic}. We record each
cycle after the correction and before the next sweep.

\begin{figure}[t]
\centering
\resizebox{\linewidth}{!}{% ============================================================================
%  NeuralTSC schematic  (Neural Time-Spectral Compensation)
%  \input{figs/NeuralTSC-schematic} inside ex_article.tex (in \resizebox).
%
%  Three minimal rows that read top-to-bottom:
%   (a) physical oscillation: the Klein--Gordon solution sharpens as eps
%       decreases (relativistic -> transition -> nonrelativistic limit);
%   (b) time-spectral compensation: WKB/MTI resolves the LEADING spectrum,
%       i.e. the two peaks at omega = +-1/eps^2 (phases e^{+- is/eps^2}),
%       while the learned preconditioner acts on the demodulated residual;
%   (c) how this enters the blocked solver:
%         C^{k+1} = T_G(C^k + alpha_k delta C_theta^k).
% ============================================================================
\begin{tikzpicture}[>=Stealth, font=\sffamily,
  every node/.style={inner xsep=0.6pt, inner ysep=0.4pt, outer sep=0pt},
  flow/.style={-{Stealth[length=1.8mm,width=1.45mm,inset=0.4mm]},
    line width=1.2pt}]

% ============================================================
% (a) PHYSICAL OSCILLATION ACROSS THE eps-REGIMES
% ============================================================
\def\xL{0.60}\def\xA{4.80}\def\xB{9.20}\def\xR{13.40}
\def\yaM{5.05}
\def\wavea{\yaM + 0.46*sin(58*(\x-\xL) + 30*(\x-\xL)*(\x-\xL))}

% regime tints
\fill[boxbrownfill] (\xL,4.45) rectangle (\xA,5.65);
\fill[black!3]      (\xA,4.45) rectangle (\xB,5.65);
\fill[boxbluefill]  (\xB,4.45) rectangle (\xR,5.65);
\draw[black!42, densely dashed, line width=1.1pt] (\xA,4.45)--(\xA,5.65);
\draw[black!42, densely dashed, line width=1.1pt] (\xB,4.45)--(\xB,5.65);
\draw[black!40, line width=1.1pt, rounded corners=2pt] (\xL,4.45) rectangle (\xR,5.65);

% single physical wave u(t)
\draw[corrblue, line width=1.3pt, domain=\xL:\xR, samples=900, smooth]
  plot (\x,{\wavea});
% slow envelope after demodulation (nonrelativistic band)
\draw[boxgreendraw, line width=1.1pt, densely dashed, domain=\xB:\xR, samples=90, smooth]
  plot (\x,{\yaM + 0.22*sin(55*(\x-\xB))});

% regime labels
\node[font=\sffamily\scriptsize\bfseries, text=black] at (2.70,5.88) {Relativistic: $\varepsilon=\mathcal{O}(1)$};
\node[font=\sffamily\scriptsize\bfseries, text=black]      at (7.00,5.88) {Transition: $\varepsilon^{2}\sim H$};
\node[font=\sffamily\scriptsize\bfseries, text=black]   at (11.40,5.88){Nonrelativistic: $\varepsilon\ll1$};
% decreasing-eps arrow
\draw[->,>=Stealth, line width=1.1pt, black!68] (\xL,4.18)--(\xR,4.18);
\node[font=\sffamily\scriptsize, text=black] (regimeScale) at (7.00,3.96) {Decreasing $\varepsilon$\quad Time scale: $\mathcal{O}(1)\!\to\!\mathcal{O}(\varepsilon^{2})$};

% ============================================================
% TIME-SPECTRAL COMPENSATION IN TWO COORDINATE FRAMES
% ============================================================
\def\base{1.18}
\def\pL{2.32}
\def\pR{5.02}
\def\wc{10.35}

\node[font=\sffamily\footnotesize\bfseries] (compensationTitle) at (7.00,3.52) {Time-spectral compensation};
\begin{scope}[yshift=-0.35cm]
\node[font=\sffamily\footnotesize\bfseries] at (3.67,3.18) {Fast temporal carriers};
\node[font=\sffamily\footnotesize\bfseries,anchor=east] (slow) at (13.35,3.18)
  {Phase--envelope error left by coarse propagation};
% Divider below the compensation title and above the panel headings.
\coordinate (sectionDivider) at ($(compensationTitle.south)!0.5!(slow.north)$);
\draw[black!28,line width=0.80pt,dash pattern=on 3pt off 2pt]
  (\xL,0 |- sectionDivider) -- (\xR,0 |- sectionDivider);
\node[font=\sffamily\scriptsize] at (3.67,2.72) {Physical frequency};
\node[font=\sffamily\scriptsize] (schur) at (8.84,2.42)
  {Schur residual \(\mathcal S_{\varepsilon,m}(C^{(k)})\)};
\node[font=\sffamily\scriptsize] (demod) at (12.03,2.42) {Demodulate};
% Dashed: the residual is a signature of the error, not an evaluation of it.
\draw[flow,black!68,dash pattern=on 1.2pt off 1.2pt,shorten <=1.6pt,shorten >=1.6pt]
  (schur.north |- slow.south) -- (schur.north);
\draw[flow,boxgreendraw!80!black,shorten <=3pt,shorten >=3pt]
  (schur.east) -- (demod.west);
\draw[flow,boxgreendraw!80!black,shorten <=2pt]
  (demod.south) -- (12.03,2.20) -| (\wc,\base+0.77);

% Left: the analytic propagator accounts for both carrier phases.
\draw[boxbrowndraw, line width=1.3pt, domain=1.60:3.04, samples=180, smooth]
  plot (\x,{\base + 1.10/(1 + ((\x-\pL)/0.09)^2)});
\draw[boxbrowndraw, line width=1.3pt, domain=4.30:5.74, samples=180, smooth]
  plot (\x,{\base + 1.10/(1 + ((\x-\pR)/0.09)^2)});
\draw[->,line width=1.1pt,black!68] (0.85,\base)--(6.48,\base);
\foreach \xx/\lab in {\pL/{-1/\varepsilon^{2}}, \pR/{+1/\varepsilon^{2}}}{
  \draw[black!68,line width=1.1pt] (\xx,\base)--(\xx,\base-0.10);
  \node[font=\scriptsize] at (\xx,\base-0.29) {$\lab$};
}
\node[font=\scriptsize,anchor=west] at (6.17,\base-0.27) {$\omega$};

% Right: a schematic envelope in the carrier frame, not a low-pass split.
\fill[boxgreendraw!15]
  plot[domain=8.01:12.69,samples=110,smooth] (\x,{\base + 0.67*exp(-((\x-\wc)*(\x-\wc)))})
  -- (12.69,\base)--(8.01,\base)--cycle;
\draw[boxgreendraw!80!black,line width=1.2pt,densely dashed,domain=8.01:12.69,samples=110,smooth]
  plot (\x,{\base + 0.67*exp(-((\x-\wc)*(\x-\wc)))});
\draw[->,line width=1.1pt,black!68] (7.52,\base)--(13.15,\base);
\draw[black!68,line width=1.1pt] (\wc,\base)--(\wc,\base-0.10);
\node[font=\scriptsize] (slowzero) at (\wc,\base-0.29) {$0$};
\node[font=\scriptsize,anchor=west] at (12.84,\base-0.27) {$\nu$};

% The two roles enter the actual direct iteration, with correction before sweep.
\node[draw=boxbrowndraw,fill=boxbrownfill,line width=1.1pt,
  minimum width=5.25cm,minimum height=0.50cm,font=\sffamily\scriptsize] (num) at (3.67,0.17)
  {\textbf{Numerical sweep}\quad \(\mathcal T_G\)};
\node[draw=boxgreendraw!80!black,fill=boxgreendraw!10,line width=1.1pt,
  minimum width=5.25cm,minimum height=0.50cm,font=\sffamily\scriptsize] (nn) at (10.35,0.17)
  {\textbf{Neural preconditioner}\quad \(\alpha_k\delta C_\theta^{(k)}\)};
\draw[flow,boxbrowndraw,shorten >=2pt] (3.67,\base-0.09) -- (num.north);
\draw[flow,boxgreendraw!80!black,shorten <=2pt,shorten >=2pt]
  (slowzero.south) -- (nn.north);
% A signed coordinate of a retained slow mode illustrates what is removed.
% The bar heights are schematic and do not represent a measured reduction.
\draw[fill=black!2,draw=black!25,line width=1.1pt,rounded corners=2pt]
  (4.20,-0.47) rectangle (13.14,-2.38);
\node[font=\sffamily\scriptsize] at (8.80,-0.73)
  {\textbf{Compensation at one slow mode}};
\draw[black!50,line width=1.1pt] (4.60,-1.72)--(13.00,-1.72);
\draw[fill=black!25,draw=black!65,line width=1.1pt]
  (5.28,-1.72) rectangle (6.04,-1.01);
\draw[fill=boxgreendraw!26,draw=boxgreendraw!80!black,line width=1.1pt]
  (8.42,-1.72) rectangle (9.18,-1.19);
\draw[fill=black!25,draw=black!65,line width=1.1pt]
  (11.56,-1.72) rectangle (12.32,-1.54);
\node[font=\small] at (7.23,-1.42) {$-$};
\node[font=\small] at (10.37,-1.42) {$=$};
\node[font=\sffamily\scriptsize] at (5.66,-2.02) {Error before};
\node[font=\sffamily\scriptsize] at (8.80,-2.02) {Neural correction};
\node[font=\sffamily\scriptsize] at (11.94,-2.02) {Error remaining};

\node[font=\small\rmfamily] (update) at (7.00,-3.04)
  {\(\displaystyle C^{(k+1)}=\mathcal T_G
  \bigl(C^{(k)}+\alpha_k\delta C_\theta^{(k)}\bigr)\)};
\draw[flow,boxbrowndraw,shorten >=2pt]
  (num.south) -- (3.67,-3.04) -- (update.west);
% The inset explains the effect of the update; it is not an online step.
\draw[black!40,densely dashed,line width=1.1pt]
  (nn.south) -- (10.35,-0.47);
\draw[flow,boxgreendraw!80!black,shorten >=2pt]
  (nn.east) -- (13.37,0.17) |- (update.east);

\end{scope}
\end{tikzpicture}}
\caption{Time-spectral compensation in NeuralTSC. Numerical propagation resolves fast carriers; the demodulated C-point residual guides the slow correction before the next sweep.}
\label{fig:neuraltsc_schematic}
\end{figure}
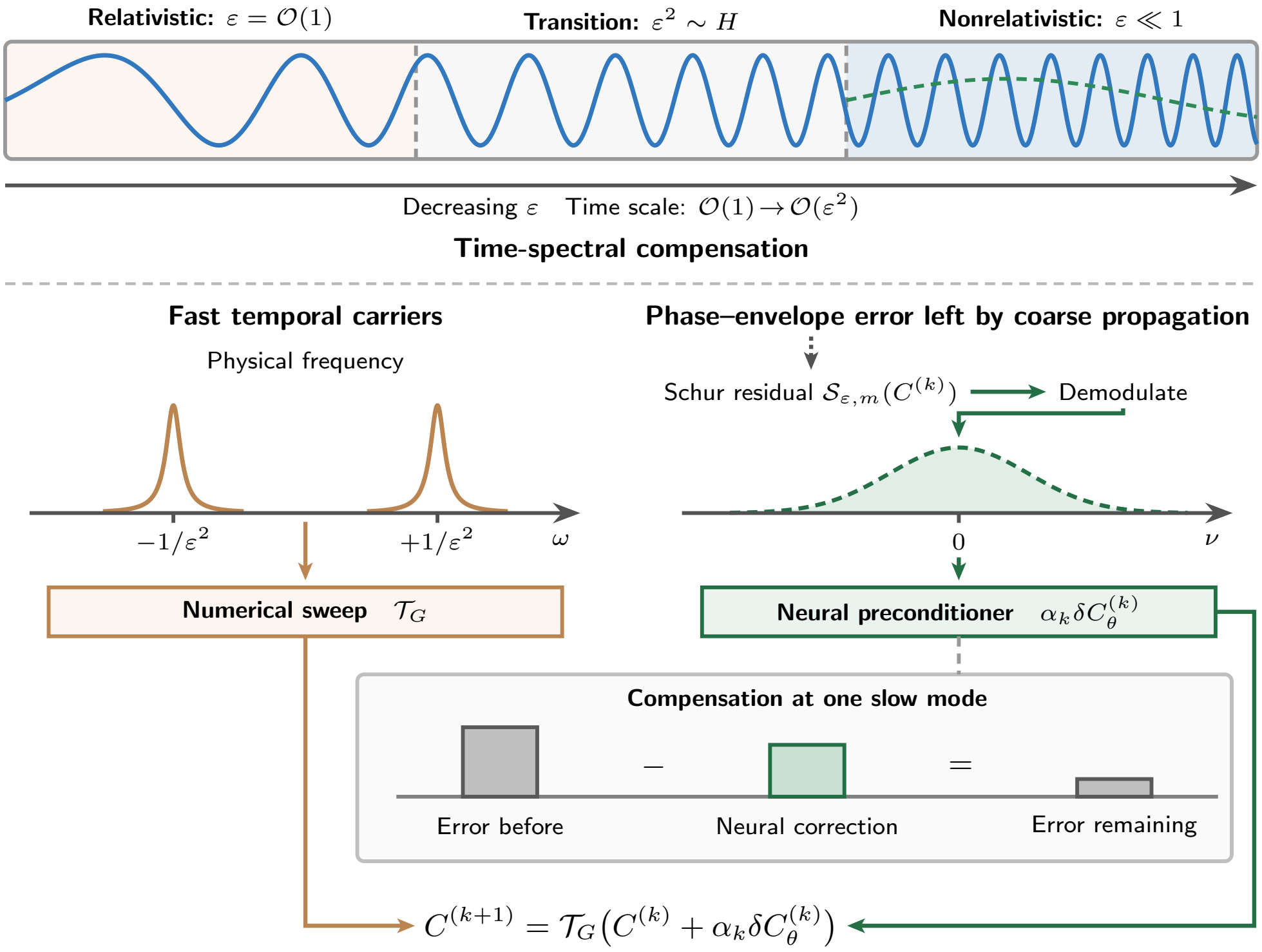

Here $\mathcal T_G$ denotes the numerical sweep with coarse propagator
$G$, and $\alpha_k$ scales the correction at cycle $k$.
\Cref{fig:neuraltsc_schematic} shows how the two steps interact.

Our main contributions can be summarized as follows:
\begin{itemize}[leftmargin=1.5em,itemsep=2pt,topsep=3pt]
\item We propose NeuralTSC by partitioning the time-parallel iteration error
into fast carrier components and slowly varying demodulated defects. The
fast carriers and commuting unitary dynamics are propagated numerically,
while hard-to-invert phase-characteristic, nonlinear, and commutator
defects are compensated by a neural operator, either through residual
correction between successive sweeps or by embedding the correction directly
into the coarse propagator. This approach addresses error components across
distinct temporal scales while leaving the fine discrete equations unchanged.
\item We derive the exact singular spectrum of the Schur operator for a
causal unitary model and bound the trajectory error in terms of the
interface residual. For a residual-factorized reduced inverse, we
establish sufficient conditions for local contraction and recover the
fine-MTI error bound when the iteration error matches the discretization
error.
\item We evaluate NeuralTSC on five families of dispersive wave equations
across the relativistic-to-nonrelativistic regime, including
out-of-distribution data, grid transfer, higher dimensions, and longer
horizons. Numerical experiments show that, in stiff oscillatory regimes,
NeuralTSC requires fewer iterations and less runtime than classical
splitting methods, uniformly accurate sequential integrators, and
classical Parareal, while preserving coarse-grid accuracy and reliable
online stopping.
\end{itemize}

This paper is organized as follows. In \cref{sec:preliminaries} we
introduce the fine-grid time discretization. In \cref{sec:method} we
construct the NeuralTSC preconditioner. In \cref{sec:analysis_summary} we
establish its analytical scope. In \cref{sec:numerics} we report the
numerical comparisons, and in \cref{sec:conclusion} we summarize the
findings. The supplement collects the proofs, training details, and
additional comparisons.

\providecommand{\NTSCRelatedCite}[1]{\cite{#1}}

\section{Related work}\label{sec:related_work}

\subsection{Uniformly accurate time integration}

The nonrelativistic limit has been studied for the nonlinear
Klein--Gordon equation~\NTSCRelatedCite{machihara2002nonrelativistic,najman1990nonrelativistic}
and the Klein--Gordon--Zakharov system~\NTSCRelatedCite{masmoudi2002nonlinear}.
An alternative to solving the limiting equations is to integrate the
original Klein--Gordon equation with an asymptotic-preserving
scheme~\NTSCRelatedCite{faou2014asymptotic}.
Standard approaches include finite differences~\NTSCRelatedCite{duncan1997symp,jimenez1990,strauss1978},
splitting~\NTSCRelatedCite{mclachlan2002splitting,dong2014time}, and exponential wave integrators~\NTSCRelatedCite{hochbruck2010exponential,bao2012analy}.
For the schemes studied in~\NTSCRelatedCite{bao2012analy}, resolving the fast oscillations
requires smaller time steps as $\varepsilon$ decreases.
Uniformly accurate integrators account for the fast phase explicitly.
Multiscale time integration (MTI), for example, separates the oscillatory
carriers from their slowly varying envelopes and a remainder~\NTSCRelatedCite{bao2014mti}.
Related methods treat Dirac equations~\NTSCRelatedCite{bao2016dirac,bao2017dirac},
Klein--Gordon--Zakharov and Klein--Gordon--Schr\"odinger systems~\NTSCRelatedCite{baodong2013ewi,bao2016ua_kgz,bao2017uniform},
and oscillatory ODEs~\NTSCRelatedCite{bao2014uniformly,bao2019comp}.
Two-scale formulations introduce an independent fast phase
variable~\NTSCRelatedCite{chartier2015,crouseilles2017ua_vp,baumstark2018ua}.
For Dirac equations, uniformly accurate schemes include multiscale
and nested Picard integrators~\NTSCRelatedCite{cai2021uni,cai2022uni}.
For the nonlinear Klein--Gordon equation, the comparison
in~\NTSCRelatedCite{bao2019jcp} provides a benchmark for time integration.
Subsequent work includes nested Picard
integrators~\NTSCRelatedCite{cai2022npi} and nonrelativistic-limit
super-resolution methods~\NTSCRelatedCite{li2025uniform}.

\subsection{Spectral complementarity in hybrid solvers}

DeepONet~\NTSCRelatedCite{lu2021learning} and Fourier neural
operators~\NTSCRelatedCite{li2020fourier} approximate maps between functions.
Physics-informed networks constrain solutions with the governing
equations~\NTSCRelatedCite{raissi2019phy,cuomo2022sci}, an idea extended to
operator learning~\NTSCRelatedCite{goswami2022physics}.
Training difficulties~\NTSCRelatedCite{wang2021learning,wang2022why,krishnapriyan2021}
have motivated causality-respecting strategies~\NTSCRelatedCite{wang2022resp,wang2023sci}.
The frequency principle characterizes learning speed across spectral
components~\NTSCRelatedCite{rahaman2019,xu2019freq,xu2025view}, while
generalization bounds address unseen data~\NTSCRelatedCite{luo2022upper}.
In iterative methods, learned maps select coarse multigrid
variables~\NTSCRelatedCite{greenfeld2019learning,luz2020learning} or
accelerate convergence and smooth errors~\NTSCRelatedCite{antonietti2021accelerating,chen2022meta,huang2022learning}.
Learned preconditioners also target Helmholtz problems and Krylov
methods~\NTSCRelatedCite{azulay2022multigrid,lerer2023multigrid,kopanicakova2024deeponet}.
Other applications include Fourier sparse solvers and contractive
iterations~\NTSCRelatedCite{cui2022fourier,hsieh2019learning}, geometry
transfer~\NTSCRelatedCite{kahana2022geometry}, and time-dependent
flows~\NTSCRelatedCite{tompson2017accelerating,kochkov2021machine,um2020solver}.
Networks also correct geometric multigrid methods, including
Navier--Stokes solvers~\NTSCRelatedCite{margenberg2022neural,margenberg2021deep}.
HINTS~\NTSCRelatedCite{zhang2022hybrid} exploits spectral complementarity in space:
numerical relaxation and a learned residual correction reduce different
spatial error modes. In parallel-in-time solvers, characteristic-variable
preconditioners exploit the propagation of waves~\NTSCRelatedCite{krzysik2025charpinT}.

\section{Fine-grid time discretization}\label{sec:preliminaries}
On the periodic domains used in the experiments, we solve
\eqref{eq:kg_intro} with initial data
\begin{equation}\label{eq:kg_initial}
u(x,0)=\phi_1(x),\qquad \partial_t u(x,0)=\frac{1}{\varepsilon^2}\phi_2(x),
\end{equation}
where $\phi_1$ and $\phi_2$ are independent of $\varepsilon$.
MTI advances the envelopes $z_\pm^n$ and remainder $r^n$ of
\eqref{eq:mdf_intro}. The Fourier pseudospectral discretization (MTI-FP) satisfies
\begin{equation}\label{eq:mti_two_bounds}
\|e^n\|\lesssim h_x^{m_0}+\tau^2+\varepsilon^2,\qquad
\|e^n\|\lesssim h_x^{m_0}+\frac{\tau^2}{\varepsilon^2},
\end{equation}
where $e^n$ is the numerical solution minus the exact solution at
$t_n=n\tau$. The norm is the spatial norm in the MTI estimate.
The mesh widths in space and time are $h_x$ and $\tau$, respectively,
and $m_0$ depends on spatial regularity. Under the assumptions of the fine
integrator, the smaller bound gives first-order accuracy in time
uniformly in $\varepsilon$. The smaller bound gives second-order accuracy when
$\varepsilon$ is bounded away from zero or $\varepsilon\le\tau$.
The multiscale formulation above is common to the existing uniformly
accurate algorithms for this class of oscillatory wave equations: they
all separate the dominant carriers analytically and integrate the slow
envelopes and remainder on a fine grid. NLKG is used here to present
this discretization and its fine-step error bounds in concrete form.

\section{\textbf{Neural} \textbf{T}ime-\textbf{S}pectral \textbf{C}ompensation}\label{sec:method}

Our goal is to recover the trajectory of the sequential integrator
$\Psi_\tau^\varepsilon$ while advancing different time blocks in parallel.
The difficulty is that an accurate description of the fast carrier
does not guarantee that the coarse sweep removes the error in its
envelope. We remove the known carrier phase before learning the correction.

The variants differ in where the learned correction enters the iteration. In
\cref{alg:neuraltsc_allatonce}, DeepONet corrects the state left by
a sweep. For the three-dimensional extension, a numerical inverse
handles the modes outside the learned band. The causal additive update
\eqref{eq:method_additive_order} uses only information available
up to the current interface. We examine its dependence on the
retained modes in \cref{subsec:num_per_eps_spectral_comp} and
time its block-local increment-tangent form in
\cref{subsec:work_precision}.

The coarse-compensated form of NeuralTSC instead modifies the coarse
propagator inside Parareal. The resulting propagator combines a scalar-commuting unitary base
$G_{\mathrm{comm}}$ with a learned slow-envelope residual
$\mathcal{R}_\theta$: $G_{\mathrm{NT}}(U_j)=G_{\mathrm{comm}}(U_j)+\mathcal{R}_\theta(U_j)$.
This places the learned term in the initial coarse solve as well
as in subsequent sweeps; see \cref{subsec:work_precision}.

\subsection{Multiscale parameters and fine-step interface}\label{subsec:method_mdf}
\begin{figure}[tbp]
\centering
\includegraphics[width=0.96\linewidth]{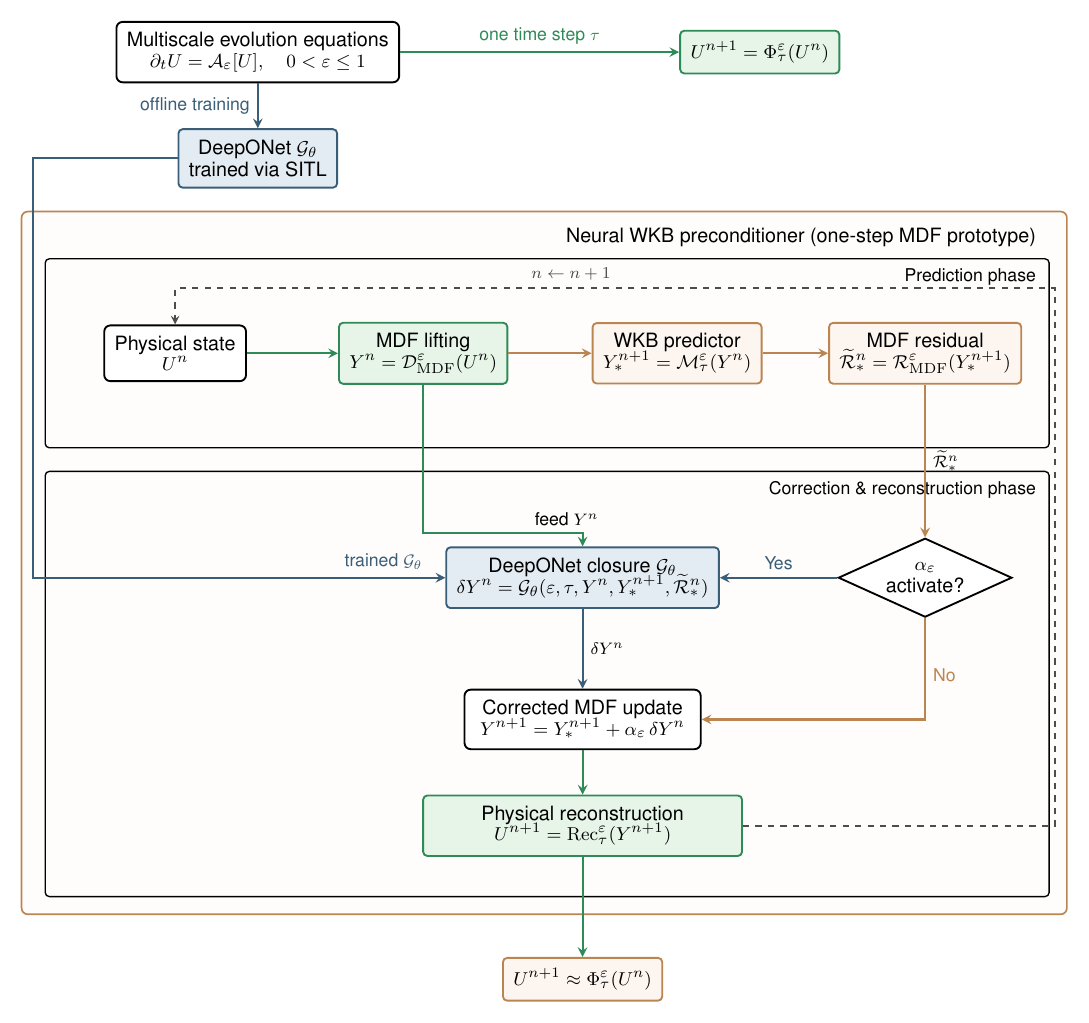}
\caption{NeuralTSC spectral-separation principle across relativistic to
nonrelativistic regimes: the multiscale integrator advances the leading
fast carriers while the neural operator corrects slow demodulated errors
without modifying the fine discrete fixed point.}
\label{fig:neuraltsc_framework}
\end{figure}

For the Klein--Gordon model \eqref{eq:kg_intro}, the physical state at time
$t_n=n\tau$ is $U^n=(u^n,p^n)$, where
$p^n=\varepsilon^2\partial_t u(t_n)$ is the scaled velocity. A fine MTI
step lifts $U^n$ into multiscale decomposition (MDF) parameters
$Y^n(0)=\mathcal D_{\rm MDF}^\varepsilon(U^n)$ with $z_\pm^n=(u^n\mp ip^n)/2$,
advances the envelopes and remainder with $\mathcal M_\tau^\varepsilon$,
and reconstructs the physical carriers at $s=\tau$:
\begin{equation}\label{eq:method_fine_block}
\Psi_\tau^\varepsilon
=\mathcal R_{\rm rec}^\varepsilon\circ
 \mathcal M_\tau^\varepsilon\circ
 \mathcal D_{\rm MDF}^\varepsilon .
\end{equation}
The one-step prototype in \cref{fig:neuraltsc_framework} illustrates
this separation for $\partial_t U=\mathcal A_\varepsilon[U]$ with
exact flow $\Phi_\tau^\varepsilon$. A star marks the predictor.
The MDF residual $\widetilde{\mathcal R}_*^n$ drives the DeepONet
correction $\delta Y^n$, scaled by $\alpha_\varepsilon$ before
reconstruction. SITL denotes solver-in-the-loop training.
In the block iteration below, we correct the interfaces and leave
$\Psi_\tau^\varepsilon$ unchanged.

\subsection{Schur system at block interfaces}

\subsubsection{Fine and coarse block propagators}\label{subsec:method_allatonce}

Composing $m$ fine steps over $H=m\tau$ gives
\begin{equation}\label{eq:method_F_block}
F_\varepsilon=(\Psi_\tau^\varepsilon)^m .
\end{equation}
Let $N_t=mN_c$ be the number of fine steps in $N_c$ blocks.
For fixed $U_0$, the trajectory $U=(U_1,\ldots,U_{N_t})$ satisfies
\begin{equation}\label{eq:method_allatonce_system}
A_F^\varepsilon(U)=0,\qquad
A_F^\varepsilon(U)_n = U_{n+1}-\Psi_\tau^\varepsilon(U_n),
\quad n=0,\ldots,N_t-1 .
\end{equation}
This causal nonlinear system has a lower block-bidiagonal Jacobian, and
its unique solution is the sequential fine trajectory
$U_\varepsilon^\star$. We partition the fine grid into block endpoints,
called C-points, with $C_j=U_{jm}$ for $j=0,\ldots,N_c$, and block
interiors, called F-points. A low-cost approximation
$G_\varepsilon\approx F_\varepsilon$ defines the two-level preconditioner
$P_G^\varepsilon$ and the associated nonlinear C-point sweep
$\mathcal T_{G,\varepsilon}$. At the fine C-point solution
$C_\varepsilon^\star$, the derivative of this sweep propagates local
interface errors according to
\begin{equation}\label{eq:method_classical_local_propagator}
E_{G,\varepsilon}=D\mathcal T_{G,\varepsilon}(C_\varepsilon^\star).
\end{equation}
By contrast, $J_F^\varepsilon=DA_F^\varepsilon(U_\varepsilon^\star)$
acts on errors over the full fine grid.
We assess the effect of $G_\varepsilon$ on convergence using four coarse
controls, labeled C0--C3 in \Cref{subsec:numerics_setup}.

Propagating each block from its left endpoint with the fine map eliminates
the F-points exactly. The resulting Schur equation enforces continuity
at the block interfaces:
\begin{equation}\label{eq:method_schur}
\mathcal{S}_{\varepsilon,m}(C)_j
=F_\varepsilon(C_j)-C_{j+1}=0,\qquad j=0,\ldots,N_c-1 .
\end{equation}
With $C_0$ fixed, the Schur residual in \eqref{eq:method_schur} vanishes
exactly at $C_\varepsilon^\star$. We use it to construct the correction
features introduced below. For analysis, we also define the right-indexed
residual
$r_j(C)=C_j-F_\varepsilon(C_{j-1})
=-\mathcal S_{\varepsilon,m}(C)_{j-1}$ for $1\le j\le N_c$.
Its Jacobian is $J_r(C)=Dr(C)$, and we write
$J_r=J_r(C_\varepsilon^\star)$ at the fine solution. Stacking the
forward residuals in order from $0$ to $N_c-1$ gives
$D\mathcal S_{\varepsilon,m}(C)=-J_r(C)$. Thus $J_r(C)$ has identity
diagonal and block $-DF_\varepsilon(C_j)$ in position $(j+1,j)$
for $1\le j<N_c$; the prescribed $C_0$ is not an unknown.

\subsection{Schur correction in demodulated parameters}
\subsubsection{Residual features}\label{subsec:method_residual}

For a fine-grid iterate $U$, let $C$ denote its C-point restriction.
The lift $\mathsf L_m$ places each Schur residual at the right endpoint
of its block and sets all other entries to zero. We apply the
carrier demodulation $\mathsf D_\varepsilon$ and normalize:
\begin{equation}\label{eq:method_residual_normalization}
 R=\mathsf D_\varepsilon\mathsf L_m\mathcal S_{\varepsilon,m}(C),\qquad
 \gamma(U)=\operatorname{rms}(R)+10^{-12},\qquad
 \widetilde{\mathcal S}(U)=R/\gamma(U).
\end{equation}
Here $\operatorname{rms}$ is the root mean square over real encoded
entries. For stopping we use the Frobenius norm of the full residual:
\[
 \rho_F(U)=\frac{\|A_F^\varepsilon(U)\|_F}
 {\sqrt{N_t+1}\|U_0\|_2+10^{-30}} .
\]

\subsubsection{Learning the correction in multiscale parameters}\label{subsec:method_characteristic}

The free linear Klein--Gordon model isolates an error component that a
coarse sweep can leave behind. A spatial mode $\ell_x$ has block
multipliers $e^{\pm i\omega_{\ell_x}^\varepsilon H}$, where
$\omega_{\ell_x}^\varepsilon=\varepsilon^{-2}\sqrt{1+\varepsilon^2|\ell_x|^2}$.
On the positive branch, write $e_j=\mu^j a_j$, where
$\mu=e^{i\omega_{\ell_x}^\varepsilon H}$ and $a_0=0$. The right-indexed
Schur derivative acts on the envelope by first differencing:
\begin{equation}\label{eq:method_nullspace}
\bigl(J_r^{\rm lin} e\bigr)_j=\mu^j(a_j-a_{j-1}),
\qquad
\|J_r^{\rm lin} e\|_2=\|(a_j-a_{j-1})_{j=1}^{N_c}\|_2 .
\end{equation}
An envelope that changes little across blocks can have a large error norm
but a small residual norm. We call these slow phase--envelope modes the
\emph{phase-characteristic near-nullspace} $\mathcal{C}_\varepsilon$.
A coarse sweep can correct them poorly when its phase differs from the
fine map. To target these errors, we retain slow temporal Fourier modes
in the encoded carrier frame with $\widetilde P_\varepsilon$. Its
physical counterpart is
$P_\varepsilon=\mathsf D_\varepsilon^{-1}
\widetilde P_\varepsilon\mathsf D_\varepsilon$.
Demodulation by $e^{\pm it/\varepsilon^2}$ removes the leading carrier
and leaves the mode-dependent phase shift. The retained modes provide a
compact representation space for the learned correction.

DeepONet approximates the projected fine-grid error:
\begin{equation}\label{eq:method_schur_closure}
 \mathcal G_\theta(U,\mathcal S_{\varepsilon,m}(C),\varepsilon,m)
 =\delta U_\theta\approx P_\varepsilon(U_\varepsilon^\star-U).
\end{equation}
The branch input $b(U)$ contains the C-point mask and separately
normalized encoded state and residual. We define the descriptor parameter
by
\begin{equation}\label{eq:method_conditioning_anchor}
 \widetilde\varepsilon=\max(\varepsilon,\varepsilon_a),\qquad
 \varepsilon_a=2\times10^{-2}.
\end{equation}
The block phase advance and its network parameter are
\begin{equation}\label{eq:method_regime_coordinate}
 \kappa=H/\varepsilon^2,\qquad
 \widetilde\kappa=H/\widetilde\varepsilon^2,\qquad H=m\tau.
\end{equation}
At grid parameter $\xi$ and channel $\ell$, the network output is
\begin{equation}\label{eq:method_blocked_branch_trunk}
 d_{\theta,\ell}(\xi)=\sum_{q=1}^{p}
 B^\theta_{\ell q}(b(U))\,T^\theta_{\ell q}(\xi;\widetilde\kappa).
\end{equation}
where $p$ is the branch--trunk rank. The trunk uses parameter harmonics,
and its output represents a full-grid field. We project this output in
encoded parameters, rescale it using the training target standard
deviation $\sigma$ and $\gamma(U)$, and apply the inverse carrier
transform. We set the initial row to zero and skip the correction when
the lifted residual norm is at most $10^{-14}$. The correction acts over
the full time window; its C-point restriction is $\delta C_\theta$.

\subsection{Composition with the numerical sweep}
\subsubsection{Residual correction}\label{subsec:method_block}

The residual-correction solver applies the numerical sweep to the recorded trajectory
$U^{(k)}$, producing $Z^{(k+1)}$. The solver corrects the swept trajectory:
\begin{equation}\label{eq:direct-recorded-cycle}
 Z^{(k+1)}=\mathcal T_G^F(U^{(k)}),\qquad
 U^{(k+1)}=Z^{(k+1)}+\alpha_{k+1}\delta U_\theta(Z^{(k+1)}).
\end{equation}
where $\mathcal T_G^F$ returns the fine-grid output of the sweep.
For $k\ge1$, define $C^{(k)}=\operatorname{Res}_C Z^{(k)}$ and
$\delta C_\theta^{(k)}=\operatorname{Res}_C\delta U_\theta(Z^{(k)})$.
Since
$\operatorname{Res}_C U^{(k)}=C^{(k)}+\alpha_k\delta C_\theta^{(k)}$,
the next sweep receives the corrected interface trajectory:
\begin{equation}\label{eq:method_complementary_block}
 C^{(k+1)}=\mathcal T_G(C^{(k)}+\alpha_k\,\delta C_\theta^{(k)}).
\end{equation}
The first sweep starts from $U^{(0)}$. The gain is zero on inactive
cycles and one on active cycles unless an experiment specifies another
value. The C-point sweep $V^+=\mathcal T_G(V)$ advances the corrected
interfaces according to

\begin{equation}\label{eq:method_parareal_sweep}
 V_0^+=V_0,\qquad
 V_{j+1}^+=G_\varepsilon(V_j^+)+F_\varepsilon(V_j)-G_\varepsilon(V_j),
 \quad 0\le j<N_c .
\end{equation}
The network uses both the interface values $C$ and the interior values
of $Z$ to compute the correction. When the interior values are
determined by $C$, we write the induced interface correction as
$N_{D,k}(C)=C+\alpha_k\delta C_\theta(C)$. If stopping is disabled and
the sweep and correction maps are differentiable at the fine root, the
one-cycle derivative is
\begin{equation}\label{eq:method_composite_propagator}
 E_{D,k}=E_{G,\varepsilon}D N_{D,k}(C_\varepsilon^\star).
\end{equation}
When the interior values of $Z$ are not determined by $C$, we instead
use $Z$ as the swept state and write the cycle map as
$\mathcal T_G^F\circ(I+\alpha_k\delta U_\theta)$.
With scheduled gains, the corresponding derivatives form an ordered
product across cycles. The positive cutoff on the continuous lifted
residual sets the residual correction to zero near the fine root, so the
iteration there reduces to the numerical sweep. The residual-factorized
reduced-inverse variant in Section~\ref{sec:analysis_summary} uses a
different correction map, whose derivative is denoted by
$E_{N,\varepsilon}$.

We also evaluate two variants: a residual-safeguarded line search and a
3D hybrid modal-complement correction. The latter combines a learned
correction on low-frequency modes with an analytic Schur inverse on the
strict modal complement. Implementation details are given in the
supplement.

The floating-point floor for the solver coefficients differs from the
network cutoff in \eqref{eq:method_conditioning_anchor}. We set
$\varepsilon_{\rm fp}=64\sqrt{u_{\rm mach}}\simeq9.5\times10^{-7}$,
and use the working parameter
$\varepsilon_{\rm run}=\max(\varepsilon,\varepsilon_{\rm fp})$.
For $\varepsilon<\varepsilon_{\rm fp}$, we record the cycle history at
$\varepsilon_{\rm run}$ and restore the requested carrier by analytic
phase retargeting rather than solving directly at $\varepsilon$.

\Cref{alg:neuraltsc_allatonce} summarizes the direct iteration under the
recorded-cycle convention of \eqref{eq:direct-recorded-cycle}.
The carrier-frame correction preserves the fine MTI scheme.
\begin{algorithm}[tbp]
\caption{Direct NeuralTSC Schur-correction iteration}\label{alg:neuraltsc_allatonce}
\begin{algorithmic}[1]
\setlength{\abovedisplayskip}{0pt}%
\setlength{\belowdisplayskip}{-12pt}%
\setlength{\abovedisplayshortskip}{0pt}%
\setlength{\belowdisplayshortskip}{-12pt}%
\REQUIRE Initial state $U_0$, $\varepsilon$, fine step $\tau$, block size $m$,
maps $F_\varepsilon,G_\varepsilon$; trained DeepONet and its normalization
statistics, gains $\{\alpha_k\}_{k=1}^K$, cycle budget $K$, tolerance $\mathrm{tol}_F$.
\STATE Construct the coarse initial trajectory $U^{(0)}$ with initial row $U_0$.
\FOR{$k=0,\ldots,K-1$}
    \STATE Apply the numerical sweep \eqref{eq:method_parareal_sweep} and
    reconstruct its fine-grid output:
    \[
        Z=\mathcal T_G^F(U^{(k)}),\qquad C=\operatorname{Res}_C Z .
    \]
    \STATE Initialize the correction $\delta U_\theta=0$.
    \IF{$\alpha_{k+1}\ne 0$}
        \STATE Evaluate the C-point Schur residual on the swept trajectory:
        \[
        \mathcal S_{\varepsilon,m}(C)_j=F_\varepsilon(C_j)-C_{j+1},
        \qquad j=0,\ldots,N_c-1 .
        \]
        \IF{$\|\mathsf L_m\mathcal S_{\varepsilon,m}(C)\|>10^{-14}$}
            \STATE Demodulate and normalize the lifted residual:
            \[
            R=\mathsf D_\varepsilon\mathsf L_m\mathcal S_{\varepsilon,m}(C),\quad
            \gamma(Z)=\operatorname{rms}(R)+10^{-12},\quad
            \widetilde{\mathcal S}(Z)=R/\gamma(Z).
            \]
            \STATE Form $b(Z)$ from the C-point mask and the normalized
            state and residual features, and evaluate the branch--trunk sum
            \eqref{eq:method_blocked_branch_trunk} to obtain $d_\theta$.
            \STATE Project, rescale and restore the carrier:
            \[
            \delta U_\theta
              =\mathsf D_\varepsilon^{-1}
                 \bigl(\gamma(Z)\,\sigma\widetilde P_\varepsilon d_\theta\bigr).
            \]
            \STATE Set the initial row of $\delta U_\theta$ to zero.
        \ENDIF
    \ENDIF
    \STATE Record the corrected trajectory
    $U^{(k+1)}=Z+\alpha_{k+1}\delta U_\theta$.
    \IF{$\rho_F(U^{(k+1)})<\mathrm{tol}_F$}
        \STATE Return $U^{(k+1)}$.
    \ENDIF
\ENDFOR
\STATE Return $U^{(K)}$ when the cycle budget is exhausted.
\end{algorithmic}
\end{algorithm}

Windows are processed sequentially. The terminal state from each accepted
window initializes the next, and fine intervals within each window are
evaluated in parallel.

\subsubsection{Causal additive correction}\label{subsec:method_interpretation}

The causal additive variant uses the same interface equations but
evaluates both terms at the same state $C$. Under the right-endpoint
convention $r_j(C)=-\mathcal S_{\varepsilon,m}(C)_{j-1}$, its update is
\begin{equation}\label{eq:method_additive_order}
\mathcal T_{\rm add}(C)=\mathcal T_G(C)-\mathcal B(C,r(C))\,r(C).
\end{equation}
where $\mathcal B$ approximates the difference between the fine and
coarse inverses. Unlike the residual correction in
\eqref{eq:method_complementary_block}, this update adds the correction
to the sweep output.

The distinction between these updates determines which convergence
results apply to the experiments in \cref{sec:numerics}. In
\cref{subsec:num_convergence}--\ref{subsec:num_completions}, we vary
$\varepsilon$ and $m$ for the parametric branch--trunk DeepONet in
\cref{alg:neuraltsc_allatonce}. This implementation uses a $10^{-14}$
fixed-point guard and retargets the phase below $\varepsilon_{\rm fp}$.
\Cref{thm:main_conditional_inheritance} concerns a smooth,
residual-factorized model of the correction and requires contraction
hypotheses uniform in $\varepsilon$. In three dimensions, the network
corrects the low modes after each sweep, while an exact Schur inverse
acts on the high modes; see Section~SM3.3.

For fixed $\varepsilon$, we test two causal corrections across all five
equation families in
\cref{subsec:num_per_eps_spectral_comp}--\ref{subsec:work_precision}.
The additive update \eqref{eq:method_additive_order} acts linearly on
$r(C)$. Its block-local Simpson--Duhamel variant acts linearly on the
low-pass interface increment $\delta z_j^{\rm lo}$. Both preserve the
fine root and the causal prefix by Proposition~SM2.2. Only the residual
form admits the two-space inverse-difference test of Proposition~SM2.3
directly. Sections~SM2 and~SM4.5 describe the two constructions.

The coarse-compensated form preserves the fine fixed point and the causal prefix
through cancellation in the Parareal update. With the coarse map
$G_{\mathrm{NT}}(U_j)=G_{\mathrm{comm}}(U_j)+\mathcal{R}_\theta(U_j)$
defined in \eqref{eq:neuraltsc_sc} and Section~SM4.5, the two coarse
terms cancel at the fine solution:
$G_{\mathrm{NT}}(U_j^\star)-G_{\mathrm{NT}}(U_j^\star)=0$.
The learned coarse propagator in \cref{tab:per_eps_e6_ablations}
replaced $C_3$ directly. The learned propagator lacked the commuting analytic base,
fixed-point cancellation, and spectral-derivative quadrature
used in NeuralTSC.

\subsection{Training the residual correction}\label{subsec:method_training_data}

The network learns the error left by a sweep. We collect $M$ states
$Z_s$ from runs with and without the correction. At $\varepsilon_s$,
we subtract $Z_s$ from the sequential fine trajectory $U_s^\star$
and express the difference in the normalized carrier frame:
\[
 Y_s=\frac{\widetilde P_{\varepsilon_s}\mathsf D_{\varepsilon_s}
        (U_s^\star-Z_s)}{\gamma(Z_s)\,\sigma}.
\]
For predictions $\widehat Y_s(\theta)$ in the same parameters, the loss
averages squared error over the $M$ snapshots and their $d$ real entries:
\begin{equation}\label{eq:method_solver_loss}
 \mathcal L(\theta)=\frac{1}{Md}
 \sum_{s=1}^{M}\|\widehat Y_s(\theta)-Y_s\|_2^2.
\end{equation}
where $\|\cdot\|_2$ denotes the Euclidean norm after vectorization.
The fine trajectories supply targets only during training. We augment
the supervised loss with rollout terms and select the model using the
physical trajectory error of the complete solver on held-out data.

\section{Convergence analysis}\label{sec:analysis_summary}

The Schur residual measures a mismatch between consecutive blocks.
How large an interface error can this mismatch conceal? For unitary
block maps we answer this question by computing the singular values
of the Schur Jacobian. Convergence also depends on how the correction
and the sweep act on that error. For the reduced inverse in
\eqref{eq:main_residual_homogeneous_variant}, we bound their product
on two complementary subspaces. The supplement treats the additive
update \eqref{eq:method_additive_order}, whose derivative is a
difference rather than a product.

\subsection{Error sensitivity of the Schur residual}

\begin{theorem}[Causal unitary Schur spectrum]\label{thm:main_unitary_schur}
Fix $N_c\ge1$ and $d\ge1$. For unitary $U_j$ on $\mathbb C^d$,
$j=1,\ldots,N_c-1$, let
\begin{equation}\label{eq:main_unitary_schur_operator}
\mathcal J_U(e_1,\ldots,e_{N_c})
=(-e_1,U_1e_1-e_2,\ldots,U_{N_c-1}e_{N_c-1}-e_{N_c}).
\end{equation}
For $N_c=1$ the operator has a single output block, $-e_1$.
The singular values are
\begin{equation}\label{eq:main_unitary_singular_values}
2\sin\!\left(\frac{(2q-1)\pi}{4N_c+2}\right),
\qquad 1\le q\le N_c,
\end{equation}
each with multiplicity $d$. Thus
$\sigma_{\min}\sim\pi/(2N_c)$ and $\kappa_2=\mathcal O(N_c)$
as $N_c\to\infty$, uniformly in the unitary blocks and $d$.
\end{theorem}

\begin{proof}
Set $Q_1=I$, $Q_{j+1}=U_jQ_j$, and $e_j=Q_jy_j$.
Multiplying output block $j$ by $Q_j^*$ gives $y_{j-1}-y_j$,
with $y_0=0$. For the scalar difference matrix $D$, the eigenproblem
for $D^*D$ is the second-difference recurrence with $y_0=0$ and
$y_{N_c+1}=y_{N_c}$. The modes $y_j=\sin(j\theta)$ have eigenvalue
$4\sin^2(\theta/2)$; the right boundary gives
$\theta=(2q-1)\pi/(2N_c+1)$, $1\le q\le N_c$. These distinct
eigenvalues exhaust the scalar spectrum. Unitary transport preserves
these scalar singular values.
\end{proof}

Slowly varying transported errors can produce small residuals.
The spectrum and sweep dynamics jointly determine which errors persist.
For a nonlinear fine map, let
$e_j=C_j-C_j^\star$ and $S_j=F_\varepsilon(C_j)-C_{j+1}$.
The prescribed initial state $C_0=C_0^\star$ gives $e_0=0$.
If $F_\varepsilon$ is Lipschitz on each segment from $C_j^\star$ to
$C_j$ with constant $L_j$,
\begin{equation}\label{eq:main_causal_error_bound}
\|e_j\|
\le \sum_{i=0}^{j-1}
       \left(\prod_{\ell=i+1}^{j-1}L_\ell\right)\|S_i\|,
\qquad 1\le j\le N_c.
\end{equation}
The recurrence $e_{j+1}=F_\varepsilon(C_j)-F_\varepsilon(C_j^\star)-S_j$
gives the bound by induction, with an empty product equal to one.
The reference here is the fine discrete trajectory. The supplement
gives perturbation estimates for the unitary model.

\subsection{Local convergence of the reduced-inverse iteration}

Recall that $J_r=Dr(C_\varepsilon^\star)$. If the linearized fine
blocks are unitary, $D\mathcal S_{\varepsilon,m}(C_\varepsilon^\star)
=\mathcal J_U=-J_r$. In this subsection $\mathsf D_\varepsilon$
acts only on the active interfaces $1,\ldots,N_c$ and is invertible.
Let $V_\varepsilon$ have orthonormal
columns spanning the retained space in these parameters. Define
$A_{r,\varepsilon}=V_\varepsilon^*\mathsf D_\varepsilon
J_r\mathsf D_\varepsilon^{-1}V_\varepsilon$. We analyze
the following residual-factorized realization:
\begin{align}
b_\varepsilon(C)&=V_\varepsilon^*\mathsf D_\varepsilon r(C),\qquad
\widehat b_\varepsilon=\frac{b_\varepsilon}{\eta+\|b_\varepsilon\|_2},
\quad \eta>0,\nonumber\\[-0.3ex]
N_{\theta,\varepsilon}(C)&=
C-\mathsf D_\varepsilon^{-1}V_\varepsilon
B_{\theta,\varepsilon}(\zeta(C),\widehat b_\varepsilon)b_\varepsilon(C),
\qquad
\mathcal T_{\theta,\varepsilon}=\mathcal T_{G,\varepsilon}
\circ N_{\theta,\varepsilon}.
\label{eq:main_residual_homogeneous_variant}
\end{align}
where $\zeta(C)$ denotes the state features. The correction vanishes at
zero residual but need not be homogeneous if the coefficient depends
on $\widehat b_\varepsilon$. The minus sign follows from defining $r$
as the negative of the forward residual $\mathcal S_{\varepsilon,m}$.

Assume that $r$ is differentiable and that the evaluated coefficient
is continuous at the root. We use real Fr\'echet derivatives
even for complex channel parameters. With
$B_{\varepsilon,*}=B_{\theta,\varepsilon}(\zeta(C_\varepsilon^\star),0)$,
the zero factor $b_\varepsilon(C_\varepsilon^\star)=0$ yields
\begin{equation}\label{eq:main_neural_root_derivative}
E_{N,\varepsilon}=DN_{\theta,\varepsilon}(C_\varepsilon^\star)
=I-\mathsf D_\varepsilon^{-1}V_\varepsilon B_{\varepsilon,*}
         V_\varepsilon^*\mathsf D_\varepsilon J_r .
\end{equation}

\begin{proposition}[Reduced-inverse quality]\label{prop:main_reduced_inverse}
If
\begin{equation}\label{eq:main_reduced_inverse_defect}
\|I-B_{\varepsilon,*}A_{r,\varepsilon}\|_2\le\rho_\theta<1,
\end{equation}
the neural derivative reduces the norm of retained-subspace inputs by
a factor at most $\rho_\theta$ in demodulated parameters, and
\begin{equation}\label{eq:main_reduced_conditioning}
\kappa_2(B_{\varepsilon,*}A_{r,\varepsilon})
\le\frac{1+\rho_\theta}{1-\rho_\theta}.
\end{equation}
\end{proposition}
\begin{proof}
Apply \eqref{eq:main_neural_root_derivative} to
$e=\mathsf D_\varepsilon^{-1}V_\varepsilon z$. Its reduced output is
$(I-B_{\varepsilon,*}A_{r,\varepsilon})z$. The triangle and reverse
triangle inequalities give
$(1-\rho_\theta)\|z\|_2\le
\|B_{\varepsilon,*}A_{r,\varepsilon}z\|_2
\le(1+\rho_\theta)\|z\|_2$, which bounds the largest and smallest
singular values.
\end{proof}

To track coupling with the complementary subspace, put
$P_1=V_\varepsilon V_\varepsilon^*$ and $P_2=I-P_1$. Define the
block comparison matrix and weighted norm by
\begin{equation}\label{eq:main_block_comparison}
M_\varepsilon(E)_{ab}
=\|P_a\mathsf D_\varepsilon E\mathsf D_\varepsilon^{-1}P_b\|_2,\qquad
\|e\|_{w,\varepsilon}
=\max_{a=1,2}\frac{\|P_a\mathsf D_\varepsilon e\|_2}{w_a}.
\end{equation}

\begin{theorem}[Conditional contraction and error inheritance]
\label{thm:main_conditional_inheritance}
Fix the discretization and one window. Under the preceding conditions
on $r$ and the reduced coefficient, assume the sweep
$\mathcal T_{G,\varepsilon}$ is differentiable at and fixes
$C_\varepsilon^\star$. Write $E_{G,\varepsilon}$ for its derivative there.
Assume that a weight vector $w=(w_1,w_2)^\top\in\mathbb R_{>0}^2$
and constants $0\le q_0<1$, $R>0$, and $L\ge0$ satisfy the following
conditions uniformly for $0<\varepsilon\le1$:
\begin{equation}\label{eq:main_common_comparison}
M_\varepsilon(E_{G,\varepsilon}) M_\varepsilon(E_{N,\varepsilon})w
\le q_0w
\end{equation}
componentwise. Assume also that $D\mathcal T_{\theta,\varepsilon}$ is
Lipschitz with constant $L$ in the induced norm on the ball of radius $R$
about the root and that the iteration is differentiable on a
neighborhood of that ball. For a common $r_*>0$ and $q=(1+q_0)/2$,
\begin{equation}\label{eq:main_local_contraction}
\|\mathcal T_{\theta,\varepsilon}(C)-C_\varepsilon^\star\|_{w,\varepsilon}
\le q\|C-C_\varepsilon^\star\|_{w,\varepsilon},
\quad \|C-C_\varepsilon^\star\|_{w,\varepsilon}\le r_*.
\end{equation}
Let $C^{(K)}$ result from $K$ applications of
\eqref{eq:main_residual_homogeneous_variant} starting in this ball.
Assume the reconstruction $\mathcal R$ satisfies
$\mathcal R(C_\varepsilon^\star)=U_\varepsilon^\star$ and is
$C_{\rm rec}$-Lipschitz from $\|\cdot\|_{w,\varepsilon}$ to the
maximum over time of the spatial norm in \eqref{eq:mti_two_bounds}.
If both fine MTI bounds hold with common constant $C_{\rm MTI}$ and
$C_{\rm rec}$ is independent of $\varepsilon$, the reconstructed
trajectory $U_{\theta,h_x,\tau}^{\varepsilon,(K)}=\mathcal R(C^{(K)})$
satisfies
\begin{equation}\label{eq:main_total_error}
\|U_{\theta,h_x,\tau}^{\varepsilon,(K)}-U^\varepsilon\|_{\ell^\infty}
\le C_{\rm MTI}\!\left[
h_x^{m_0}+\min\!\left\{\tau^2+\varepsilon^2,\frac{\tau^2}{\varepsilon^2}\right\}
\right]
+C_{\rm rec}q^K\|C_\varepsilon^{(0)}-C_\varepsilon^\star\|_{w,\varepsilon}.
\end{equation}
\end{theorem}
\begin{proof}
Both factors fix the root, since $b_\varepsilon(C_\varepsilon^\star)=0$
and the sweep fixes it by assumption. Hence
$D\mathcal T_{\theta,\varepsilon}(C_\varepsilon^\star)
=E_{G,\varepsilon}E_{N,\varepsilon}$.
The two block magnitudes of $Ee$ are bounded componentwise by
$M_\varepsilon(E)$ times those of $e$. Apply this successively to $E_N$ and $E_G$. The chain rule and \eqref{eq:main_common_comparison}
give the derivative bound $q_0$ at the root. For $L>0$ take
$r_*=\min\{R,(1-q_0)/(2L)\}$, and for $L=0$ take $r_*=R$.
The derivative norm is at most $q$ on this ball. Integrating along the
segment from the root to $C$ proves \eqref{eq:main_local_contraction}
and shows that the ball is invariant. Iteration gives the factor $q^K$.
Split the error at the fine discrete trajectory and apply the
reconstruction and discretization bounds to get \eqref{eq:main_total_error}.
The MTI minimum is at most $2\tau$ for $0<\tau\le1$:
use the first term if $\varepsilon^2\le\tau$ and the second otherwise.
\end{proof}

The contraction factor $q^K$ applies to complete reduced-inverse iterations
\eqref{eq:main_residual_homogeneous_variant} within the local ball
$B(C_\varepsilon^\star,r_*)$; matching fine accuracy under refinement
requires the iteration error to remain at or below the discretization bound.

\section{Numerical results}\label{sec:numerics}

We first ask which phase errors persist after a coarse sweep and how
they affect convergence to a fixed fine trajectory. We also compare
the cost of reaching a prescribed terminal accuracy. The distinction
matters because a correction saves time only if the sweeps it replaces
cost more than the correction itself.

\subsection{Coarse propagators and convergence criterion}\label{subsec:numerics_setup}

We use \eqref{eq:kg_intro}
with $f(u)=11u^3$ on the periodic domain $\Omega=[-32,32]$. The fine
solver uses 64 Fourier modes, $\tau=0.02$, and $T=2.56$. The integrator remains
stable at this coupling, allowing us to examine the phase error introduced
by coarse propagation. Gaussian initial conditions are divided by role:
variants 0--2 form the training set, variant 3 is reserved for checkpoint
selection, and variant 4 is held out for testing.

For $m\in\{8,16\}$, C0 reproduces the fine trajectory in one cycle
by taking all $m$ fine steps, whereas C1 replaces them with a single
uniformly accurate MTI step of size $H$. To isolate the effect of
phase accuracy at equal cost, we compare two linear propagators.
For spatial wavenumber $\ell_x$, C2 uses
$\omega_{\ell_x}^\varepsilon\approx\varepsilon^{-2}+\tfrac12\ell_x^2$,
whereas C3 uses the exact dispersion in \cref{subsec:method_characteristic}.
We use C3 as the linear baseline.

In \cref{alg:neuraltsc_allatonce}, a branch--trunk DeepONet acts on
the C-point residual, and \eqref{eq:method_complementary_block}
composes the correction with the numerical sweep. The conditioning
anchor is $\varepsilon_a=0.02$; the training rollouts are described
in \cref{subsec:method_training_data}.

To compare all solvers at the accuracy of the fine discretization,
we compute the sequential trajectory $U_\tau$ and denote the step-halved
trajectory restricted to the same nodes by $U_{\tau/2}^{\downarrow}$.
Their relative difference defines the tolerance $e_{\rm disc}$.
We denote by $K_{\rm disc}$ the first cycle that meets it:
\begin{equation}\label{eq:num_kdisc}
e_{\rm disc}=\frac{\|U_\tau-U_{\tau/2}^{\downarrow}\|_F}{\|U_{\tau/2}^{\downarrow}\|_F},\qquad
K_{\rm disc}=\min\left\{k\ge0:\frac{\|U^{(k)}-U_\tau\|_F}{\|U_\tau\|_F}\le e_{\rm disc}\right\}.
\end{equation}
The Frobenius norm includes all time nodes, and the initial guess
counts as cycle zero. We use the same target and tolerance for each
pair and record nonfinite iterates separately. Only finite iterates
can satisfy \eqref{eq:num_kdisc}. Unlike $\rho_F$, $K_{\rm disc}$
requires a precomputed fine trajectory.

\subsection{Phase errors in coarse propagation}
\subsubsection{Effect of the time step and block length}\label{subsec:num_motivation}
One large MTI step and a block of grouped fine steps define different
propagators.
Among 35 unseen parameters, a single MTI step is nonfinite in four
cases at $H=8\tau$ and five at $H=16\tau$. Grouping fine steps over
the same intervals avoids those failures. On stable pairs, blocking
gives median endpoint-error reduction factors of $44.35$ and
$214.62$, respectively, against the same refined MTI reference.

\subsubsection{Residual sensitivity to phase-aligned perturbations}\label{subsec:num_mechanism}

\begin{figure}[tbhp]
\centering
\includegraphics[width=\linewidth]{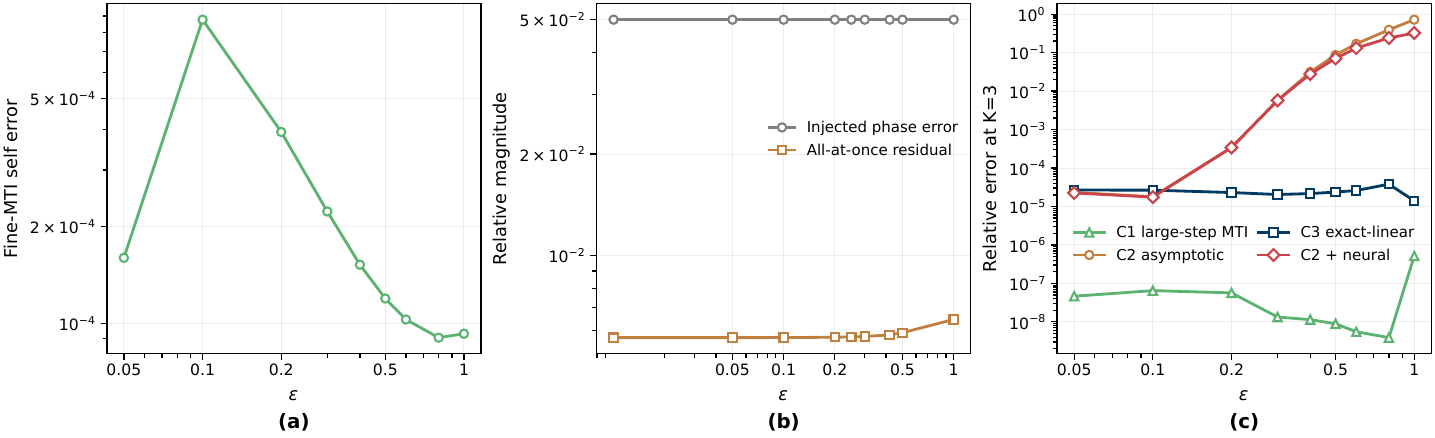}
\caption{Fine-MTI accuracy, phase-error sensitivity, and coarse propagators.}
\label{fig:num_mechanism}
\end{figure}

The full-grid residual is insensitive to some phase-aligned errors.
In \cref{fig:num_mechanism}, a $5\%$ demodulated perturbation yields
a residual below $1\%$, consistent with the near-zero fine-step
symbol $1-e^{-i\vartheta}e^{\pm i\omega_{\ell_x}^\varepsilon h}$
in the sampled resonance bands. Here $\vartheta$ is the temporal
Fourier angle and $h=\tau$ is the fine step.
In the weakly nonlinear regime, C3 removes the stall seen with
C2 by correcting the linear phase at the same coarse cost. C1 also
converges, but its coarse step costs about $14$ times as much. At
$\lambda=11$, amplitude-dependent phase shifts can offset the benefit
of exact linear dispersion.

\subsubsection{Directional gains of the Schur Jacobian}
To identify the error components that the residual detects poorly,
we approximate $J_r(C)$ by finite differences at the coarse initial
guess and the fine fixed point for held-out trajectories with $m=8$.
The residual responds less to phase-aligned perturbations than to
random ones. When C3 stalls, most of the error lies in the trailing
singular directions of $P_G^{-1}J_r$. Neither observation depends on
the sign convention for the residual.

This weak response has a practical consequence. A phase correction
can reduce the trajectory error even when the residual grows. Requiring
a decrease in the residual can exclude useful corrections.
The supplement examines transient growth in this nonnormal iteration.

\subsection{Convergence analysis}
\subsubsection{Comparison of learned corrections}\label{subsec:num_convergence}

We compare an FNO trained on the fine residual with a DeepONet trained
on the Schur residual. Since both the network and its input change,
the comparison measures their combined effect. At $T=2.56$, the mean
cycle count over the 18 validation cases falls from 5.83 for C3 to
4.50 for the FNO and 3.50 for DeepONet--Schur. DeepONet--Schur reaches
the tolerance before C3 in every case. The FNO ties once and improves
on C3 in the other cases. We reserve variant 4 and the blind parameter
grid for testing.

The observed error reduction factor is $0.75$ in the retained band
but $0.98$ in its complement. Even a correction computed from the
projected true error loses its advantage over C3 if each update must
also reduce the residual.

\subsubsection{Dependence of convergence on $\varepsilon$}\label{subsec:num_uniformity}

On the blind variant-4 grid spanning $\varepsilon\in[10^{-12},1]$,
NeuralTSC reaches the tolerance earlier than C3 and remains finite at
every cycle; see \cref{tab:num_uniformity}. C3 also reached the target
in some runs after nonfinite intermediate iterates. At the
small-$\varepsilon$ end, the correction uses the
conditioning anchor and analytic phase retargeting of
\cref{subsec:method_block}, with thresholds from retargeted fine
histories. These cases evaluate the implemented phase lift at small
$\varepsilon$; the unmodified residual-correction map is analyzed under separate
contraction hypotheses.

\begin{table}[tbhp]
\centering
\caption{Convergence and finite-run rates for NeuralTSC and C3 across oscillatory regimes.}
\label{tab:num_uniformity}
{\footnotesize
\begin{tabular}{lcccccc}
\toprule
\multirow[c]{2}{*}{Subset} & \multirow[c]{2}{*}{\#cases} & \multicolumn{2}{c}{$\overline{K}_{\rm disc}$} & \multirow[c]{2}{*}{strict wins} & \multicolumn{2}{c}{all iterations finite} \\
\cmidrule(lr){3-4}\cmidrule(lr){6-7}
 &  & C3 & \textbf{NeuralTSC} &  & C3 & \textbf{NeuralTSC} \\
\midrule
all $\varepsilon\in[10^{-12},1]$ & 74 & 6.49 & $\mathbf{4.45}$ & $\mathbf{74/74}$ & 44/74 & $\mathbf{74/74}$ \\
$m=8$ only & 37 & 7.35 & $\mathbf{5.03}$ & $\mathbf{37/37}$ & 9/37 & $\mathbf{37/37}$ \\
$m=16$ only & 37 & 5.62 & $\mathbf{3.86}$ & $\mathbf{37/37}$ & 35/37 & $\mathbf{37/37}$ \\
\bottomrule
\end{tabular}
}\end{table}

For blind variant~4, the frozen spectral
DeepONet--Schur model runs for eight cycles with $T=2.56$, $m=8$, and
$h=0.02$ on $128$ physical nodes. The model restricts the residual to the
$64$-node training grid and prolongs the correction back to the test
grid. Against an independent MTI-FP trajectory computed with $h/2$ on the test
grid, the relative $L^2$ errors combine iteration and fine-discretization
error. The errors are
$2.16\%$, $0.75\%$, and $2.53\%$ at $\varepsilon=0.90$, $0.45$,
and $0.075$, respectively.

\subsubsection{Sensitivity to the coarse propagator}
\label{subsec:num_completions}
A more accurate coarse map need not be more reliable. Adding an
averaged amplitude shift to C3 improves the mean cycle score but
increases the number of runs with nonfinite iterates. A coarse cubic
kick costs less per cycle and is fastest in the relativistic regime
at $m=8$. At $m=16$, however, the kick produces nonfinite iterates in the
transition regime. The supplement distinguishes attainment from
finiteness throughout the iteration.

For the spatially inhomogeneous problem
$\varepsilon^2u_{tt}-u_{xx}+u/\varepsilon^2+W(x)u+\lambda(x)u^3=0$,
the exact-linear control C3V uses the eigenbasis of $-\partial_{xx}+W$.
The fine solver retains MTI and uses a splitting kick for the
inhomogeneous terms, with first-order treatment of the potential.
Across 26 comparisons, including eight unseen parameter values,
the retrained correction reaches tolerance earlier in 15 pairs.
In the remaining 11, its advantage over C3V is that every iterate
stays finite.

\subsubsection{Residual correction in two dimensions}\label{subsec:num_2d_confirmation}

In two dimensions we compare C3 with and without the learned correction
on a $64^2$ Fourier grid. Both solvers use de-aliased MTI-FP with
$\lambda=2.50$, $h=0.02$, and $T=2.56$. NeuralTSC applies the frozen
correction with gain $\alpha=1.25$ in its first three active cycles.
We include inference and residual evaluation in the timing. The
residual uses the fine endpoints already computed during the sweep.

We vary the block length relative to the fast time scale by setting
\begin{equation}\label{eq:num_2d_kappa}
 \kappa=\frac{mh}{\varepsilon^2}\in
 \left\{\tfrac14,\tfrac12,1,2,4\right\},\qquad m\in\{4,8,16\},
\end{equation}
with $\varepsilon=\sqrt{mh/\kappa}$. Omitting $\varepsilon>1$ leaves
fourteen physical cases per network. The two arms share the held-out
trajectory, initial guess, and eight-cycle budget. This fixed grid yields
$56$ pairs across four independently trained models.

\begin{table*}[tbhp]
\centering
\caption{Cycles and time saved versus C3, with contraction ratios in the 2D transition regime.}
\label{tab:num_2d_transition}
\footnotesize
\resizebox{\textwidth}{!}{%
\begin{tabular}{ccccccc}
\toprule
Network seed & cases & W/T/L & $\overline{\Delta K}_{\rm disc}$ & $\overline{\Delta t}_{\rm disc}$ (s) & $q_e^{\rm N}/q_e^{\rm C3}$ & $q_r^{\rm N}/q_r^{\rm C3}$ \\
\midrule
42 & 14 & 12/2/0 & $1.29\,[0.93,1.64]$ & $0.44\,[0.22,0.65]$ & $0.79\,[0.72,0.87]$ & $0.82\,[0.75,0.88]$ \\
7 & 14 & 12/2/0 & $1.21\,[0.86,1.57]$ & $0.38\,[0.17,0.59]$ & $0.82\,[0.75,0.88]$ & $0.82\,[0.77,0.88]$ \\
19 & 14 & 12/2/0 & $1.29\,[0.93,1.64]$ & $0.45\,[0.22,0.66]$ & $0.83\,[0.78,0.89]$ & $0.83\,[0.77,0.88]$ \\
73 & 14 & 10/4/0 & $0.86\,[0.50,1.21]$ & $0.16\,[-0.03,0.36]$ & $0.88\,[0.83,0.94]$ & $0.85\,[0.81,0.90]$ \\
four-seed pooled & 56 & 46/10/0 & $1.16\,[0.89,1.39]$ & $0.36\,[0.19,0.51]$ & $0.83\,[0.79,0.88]$ & $0.83\,[0.80,0.86]$ \\
\bottomrule
\end{tabular}}
\end{table*}

\begin{figure*}[tbhp]
\centering
\includegraphics[width=\textwidth]{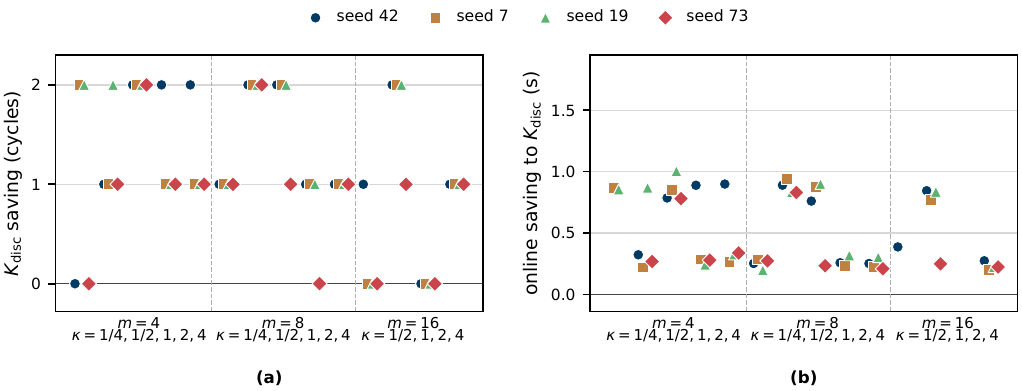}
\caption{Cycle and online-time savings relative to C3 at the fine-MTI target.}
\label{fig:num_2d_pairwise}
\end{figure*}

NeuralTSC reaches tolerance no later than C3 in every pair in
\cref{fig:num_2d_pairwise}. The pooled time saving remains positive
after accounting for inference, although the interval for one model
includes zero. In \cref{tab:num_2d_transition}, W/T/L distinguishes
earlier, equal, and later attainment, and $q_e$ and $q_r$ measure
geometric contraction of the error and residual up to the common
threshold. The pooled 95\% bootstrap interval accounts for variation
across both training seeds and physical cases.

\begin{figure}[!htbp]
\centering
\includegraphics[width=0.95\linewidth]{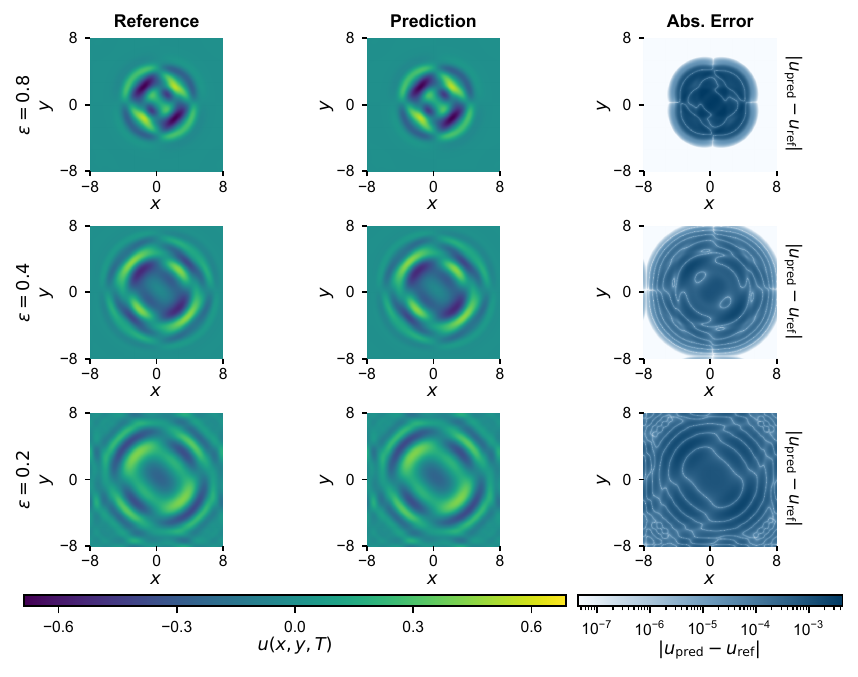}
\caption{Reference and predicted terminal fields, with pointwise errors, for the 2D NLKG problem.}
\label{fig:num_2d_prediction_distribution}
\end{figure}

To test spatial transfer, we apply the model trained with seed 42 to
variant~6 on a $256^2$ grid without changing the retained modes.
We halve the step to $h=0.01$ and take $m=16$ to keep the block
length at $0.16$. After eight cycles at $T=2.56$, the relative $L^2$
errors against a half-step MTI-FP reference are $0.60\%$, $0.23\%$,
and $0.38\%$ for $\varepsilon=0.80,0.40,0.20$, respectively.
\Cref{fig:num_2d_prediction_distribution} shows where these errors occur.

\subsection{Convergence of the additive preconditioner}
\label{subsec:num_per_eps_spectral_comp}
For the additive update \eqref{eq:method_additive_order}, we ask
whether improvement over a numerical sweep requires a nonlinear
correction. We fit a separate map at each parameter setting and compare
controls that remove or replace one component while holding the initial
data, fine target, and cycle budget fixed. The 34 configurations cover
one- and two-dimensional NLKG and one-dimensional KGS, linear Dirac,
NLDE, and KGD. We denote the frozen linear tangent by $D_0$ and
measure the relative error of the stacked C-point trajectory against
the sequential fine solution.

\begin{table}[tbp]
\centering
\caption{Tolerance attainment for the full additive preconditioner and its causal ablations.}
\label{tab:per_eps_e6_ablations}
{\footnotesize\setlength{\tabcolsep}{3.5pt}
\begin{tabular}{@{}lccccccc@{}}
\toprule
 & & \multicolumn{3}{c}{Both attain} & \multicolumn{3}{c}{Other outcomes}\\
\cmidrule(lr){3-5}\cmidrule(l){6-8}
Control & Pairs & Earlier & Same & Later & Full only & Control only & Neither\\
\midrule
Classical sweep & 224 & 106 & 78 & 4 & 20 & 0 & 16\\
Frozen linear tangent $D_0$ & 224 & 17 & 167 & 24 & 0 & 0 & 16\\
\midrule
Random subspace & 56 & 28 & 20 & 4 & 0 & 0 & 4\\
High-frequency subspace & 56 & 0 & 0 & 0 & 52 & 0 & 4\\
Learned inverse without sweep & 56 & 0 & 0 & 0 & 52 & 0 & 4\\
Learned coarse propagator & 56 & 30 & 13 & 1 & 8 & 4 & 0\\
\bottomrule
\end{tabular}
}\end{table}

Removing the numerical sweep prevents convergence in the seed-42
tests, even with the learned inverse. Keeping the sweep but moving
the correction to high spatial frequencies has the same effect
under the same training probes; see \cref{tab:per_eps_e6_ablations}.
These comparisons distinguish the role of the learned subspace
from that of the sweep.

The band measurements in Table~SM6 explain why the two steps work
well together. The sweep reduces low and high spatial frequencies
by similar factors. The correction removes about nine tenths
of the remaining low-band error in the median, leaving the high
band unchanged. In time, both steps attenuate both bands after
demodulation. The spatial restriction does not imply
a sharp separation of temporal frequencies.

Slow decay alone is a poor guide to which modes need correction.
In the cubic NLKG test at $\varepsilon=1$, the slowest modes carry
almost none of the envelope error after three C3 sweeps. Weighting
decay by the remaining error energy identifies the modes that
dominate the trajectory error. The supplement examines this
criterion across the full parameter range.

A separate question is whether the correction must be nonlinear.
At fixed parameters the frozen tangent $D_0$ usually reaches
tolerance in the same cycle as the nonlinear map. Changes in the
parameters or initial amplitude test whether this local approximation
remains adequate; see \cref{tab:pinned_coarse_online}.

\subsection{Generalization of the preconditioner}\label{subsec:multidim_e10}
\begin{figure}[!htb]
\centering
\includegraphics[width=\textwidth]{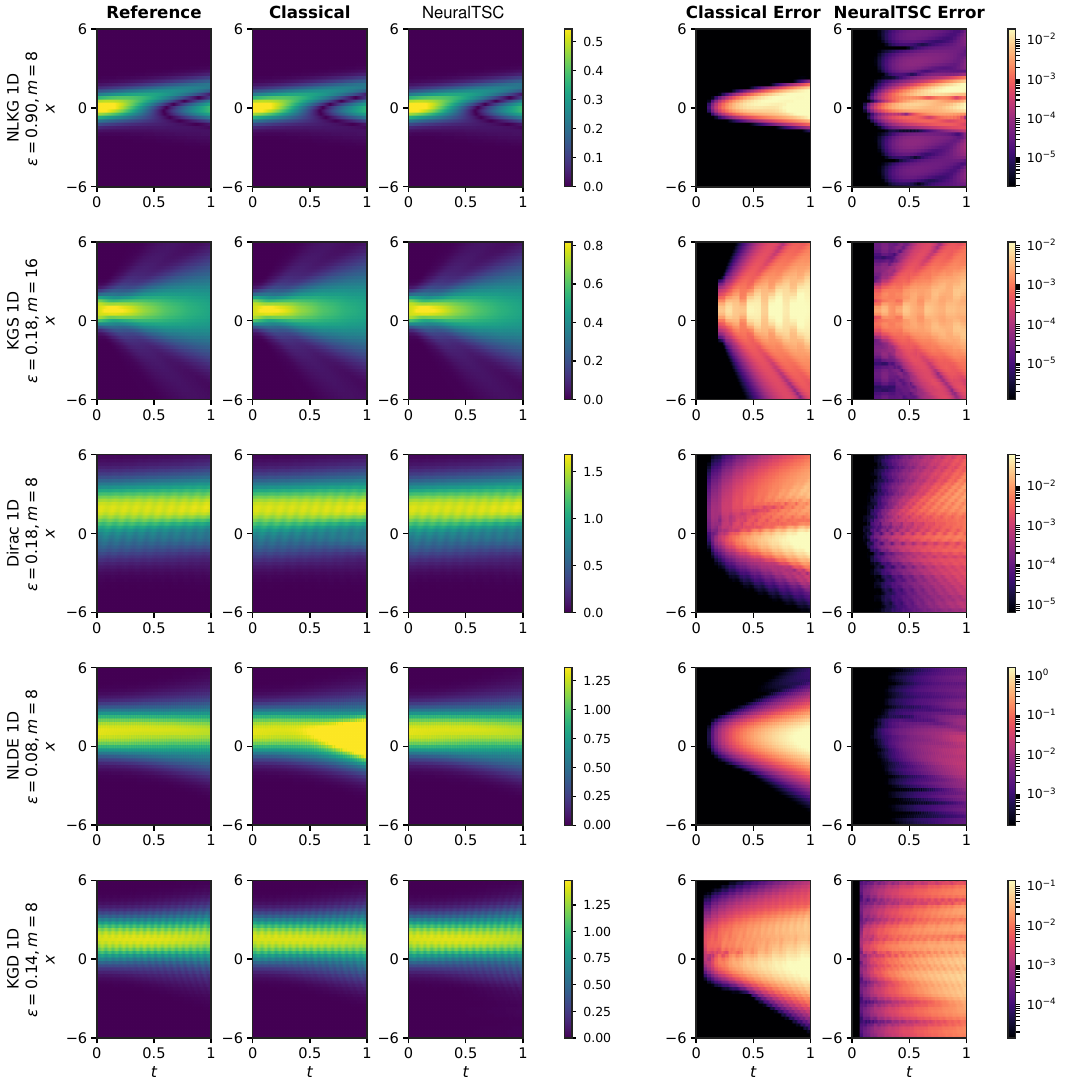}
\caption{Space--time solutions and pointwise errors across one-dimensional test equations.}
\label{fig:1d_cross_eq_dist}
\end{figure}

The 1D fields in \cref{fig:1d_cross_eq_dist} locate the errors at selected
cycles. We rerun the previously held-out initial conditions on a common
mesh with $\Delta x=1/4$ and $\Delta t=1/256$, refitting the correction
on the original training split with seed 42. All five runs use the
physical time interval $0\le t\le 1$. We reconstruct the fine
steps within each block after cycle $k=2$, or $k=1$ for KGD. Each row
shows the pointwise Euclidean error in the full state relative to the
sequential fine solution on a common log scale.

These snapshots compare solutions after a fixed number of sweeps.
To determine how many sweeps each method needs, we return to the
equation-specific grids in Table~SM7. We test new initial data at
fixed parameters for linear Dirac and unseen parameters for NLDE
and KGD.

\begin{figure}[!htb]
\centering
\includegraphics[width=\linewidth]{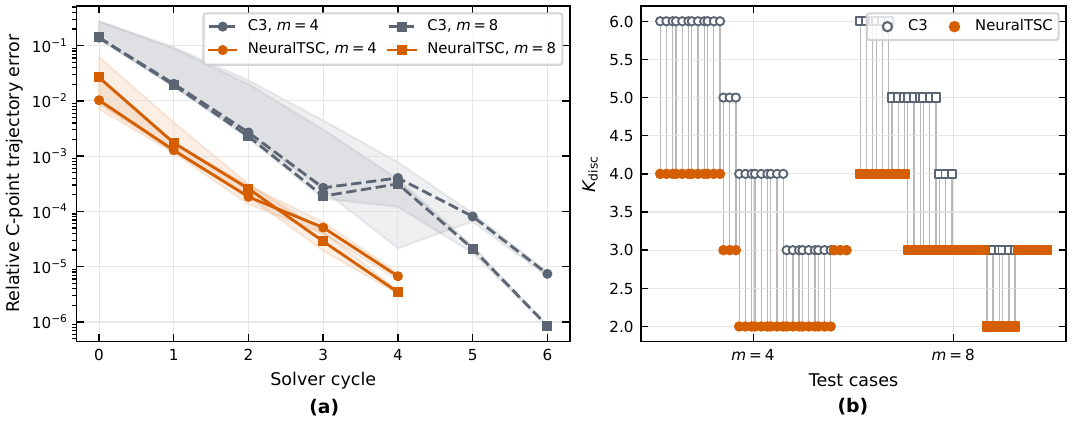}
\caption{Trajectory errors and first-hit cycles for the one-dimensional linear Dirac problem.}
\label{fig:num_linear_dirac_transfer}
\par\vspace{8pt}
\includegraphics[width=\linewidth]{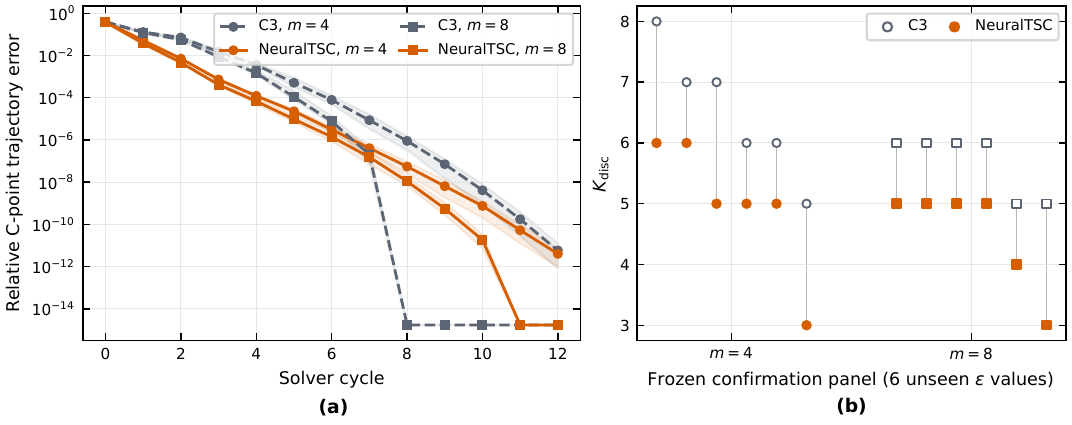}
\caption{Trajectory errors and first-hit cycles for the one-dimensional nonlinear Dirac problem.}
\label{fig:num_nlde_transfer}
\par\vspace{8pt}
\includegraphics[width=\linewidth]{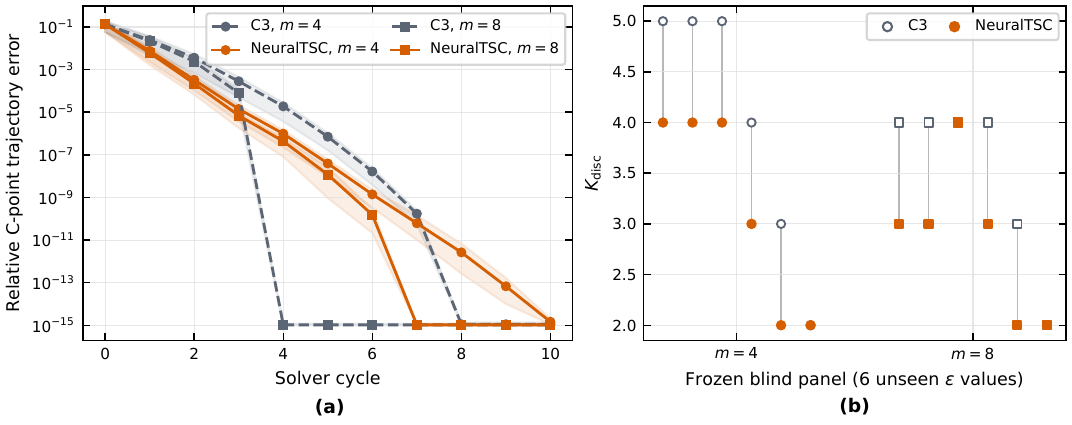}
\caption{Trajectory errors and first-hit cycles for one-dimensional KG--Dirac transfer.}
\label{fig:num_kgd_transfer}
\end{figure}

In \cref{fig:num_linear_dirac_transfer,fig:num_nlde_transfer,fig:num_kgd_transfer},
the left panels show the median and interquartile range of the
trajectory error. The right panels compare the first cycles at which
the two methods meet the same fine-MTI tolerance.

For linear Dirac, NeuralTSC saves $1.292$ cycles on average across
72 pairs, with 15 ties and no losses. The improvement persists under
parameter changes for NLDE: a single checkpoint saves $1.333$ cycles
on average and improves all 12 cases. The gain is smaller for KGD.
With the seed and resolution fixed, NeuralTSC reaches tolerance earlier
in nine of the 12 blind comparisons and ties in three.

\begin{figure}[!htbp]
\centering
\includegraphics[width=\textwidth]{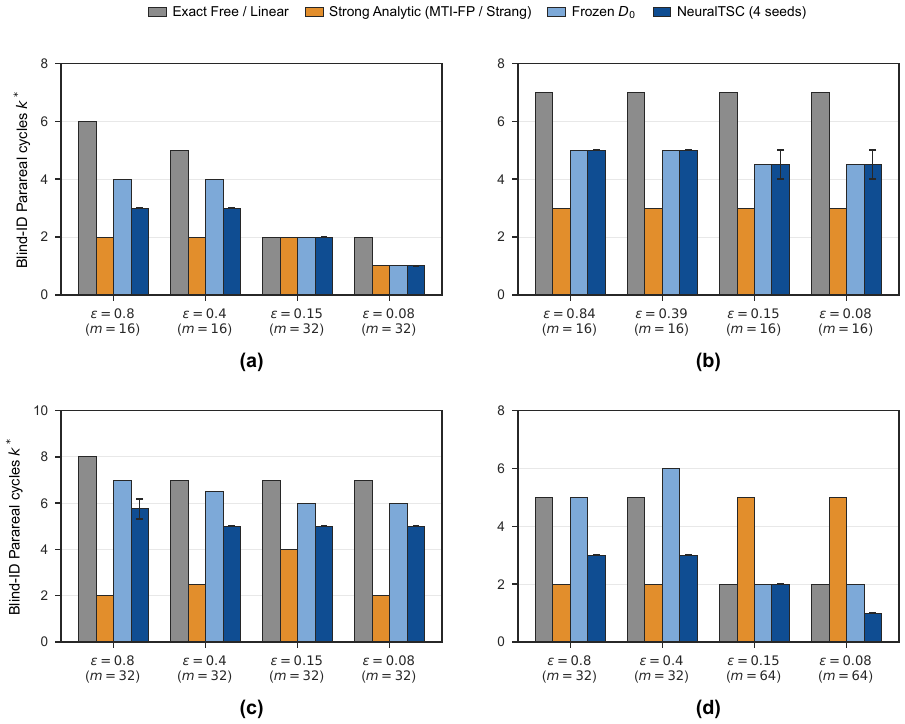}
\caption{First-hit cycle counts across the two-dimensional benchmarks.}
\label{fig:cross_eq_2d}
\end{figure}

The blind in-distribution comparison in \cref{fig:cross_eq_2d} uses
four 2D equations on $32^2$ grids. Across 16 configurations, two unseen
initial conditions and four training seeds give 128 paired comparisons.
The first-hit count $k^*$ is the first cycle at which the stacked
relative $L^2$ error over block boundaries is at most $1.5$ times the
fine solver's error against the same-grid reference, subject to a
tolerance floor of $10^{-6}$ and a ten-cycle cap. The controls are
the exact free or linear propagator, a strong analytic method, and
the frozen $D_0$. Bars show means over eight initial-condition--seed pairs per configuration;
NeuralTSC error bars show standard deviations.

The choice of coarse propagator changes the comparison. NeuralTSC
requires no more cycles than the free or linear map or the frozen
tangent $D_0$. The stronger analytic control usually needs fewer
cycles, except at the two smallest $\varepsilon$ values for KGD.
We compare the costs of these sweeps in \cref{subsec:work_precision}.

\begin{figure}[!htbp]
\centering
\includegraphics[width=\textwidth]{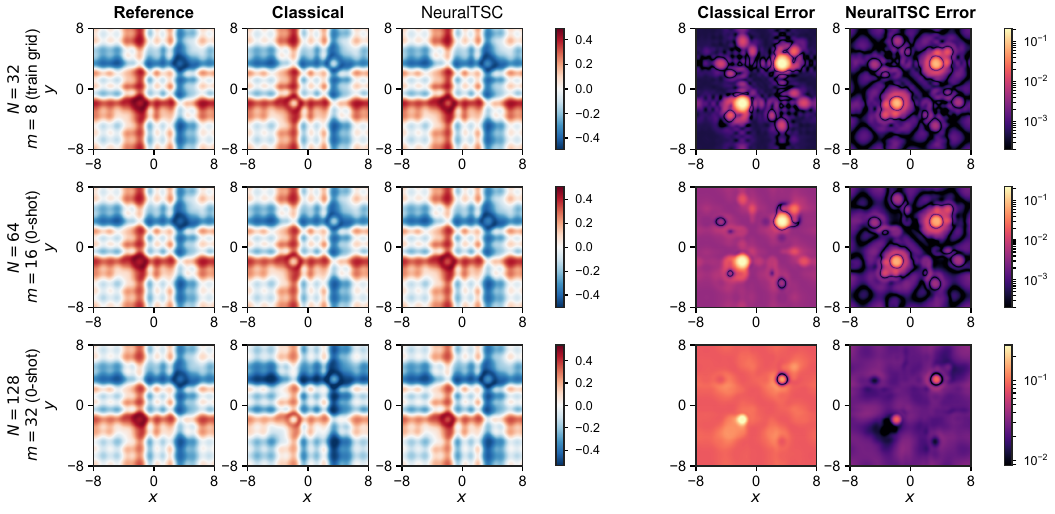}
\caption{Terminal fields and pointwise errors for zero-shot grid transfer in 2D NLKG.}
\label{fig:2d_nlkg_xres_dist}
\end{figure}

The NLKG transfer example in \cref{fig:2d_nlkg_xres_dist} trains a
pointwise Duhamel correction on $32^2$ with $m=8$ and applies the same
model on $64^2$ with $m=16$ and $128^2$ with $m=32$.
At $\varepsilon=0.40$ and $T=1.28$, the terminal fields at $k=3$ are
compared with sequential fine-MTI on each solver grid. The plotted
errors are absolute differences after Fourier interpolation to
common plotting points.

At the cycle shown, NeuralTSC gives a smaller terminal-field error than the
classical sweep on each grid. For both solvers, however, the error relative to each grid's sequential
fine-MTI target increases from $64^2$ to $128^2$.

\begin{figure}[!htbp]
\centering
\includegraphics[width=\textwidth]{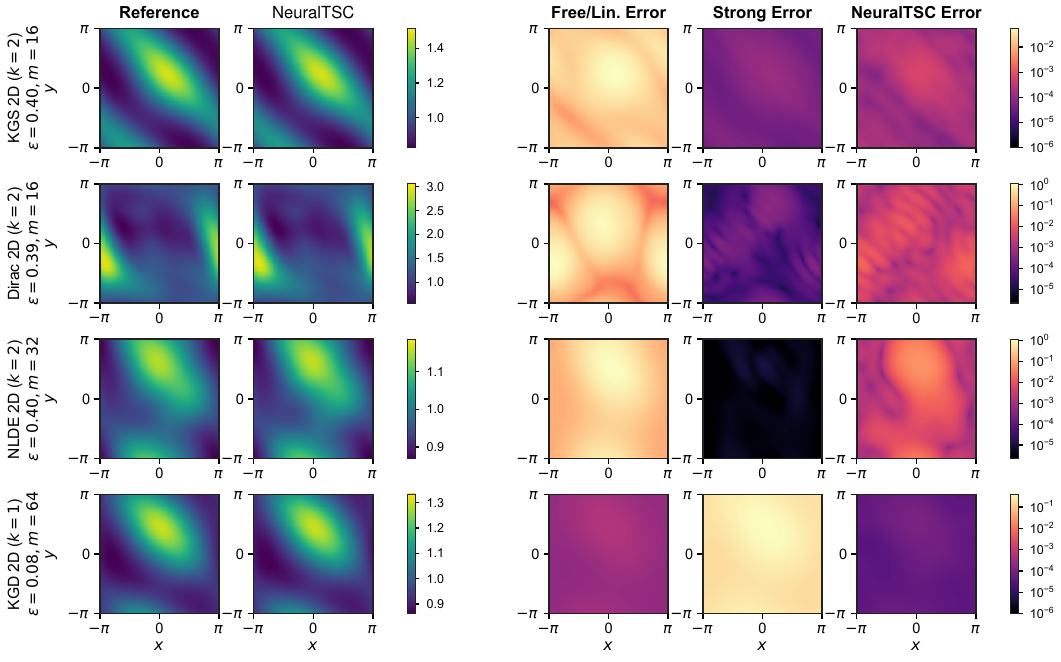}
\caption{Final-time fields and pointwise errors across two-dimensional test equations.}
\label{fig:2d_cross_eq_dist}
\end{figure}

For the four other 2D equations, \cref{fig:2d_cross_eq_dist} compares
terminal fields from fixed-parameter operators trained on $32^2$ and
evaluated on $128^2$. Each row uses one blind
in-distribution initial condition and seed 42. The snapshots use
$k=2$ for KGS, linear Dirac, and NLDE, and $k=1$ for KGD. A shared
logarithmic scale within each row compares the pointwise errors
of the free or linear propagator, the strong analytic control,
and NeuralTSC.

At the displayed cycles, the learned correction reduces the error of
free or linear propagation for all four equations. For strongly coupled
KGD it also improves on the specialized analytic control.

\begin{figure}[!htbp]
\centering
\includegraphics[width=\textwidth]{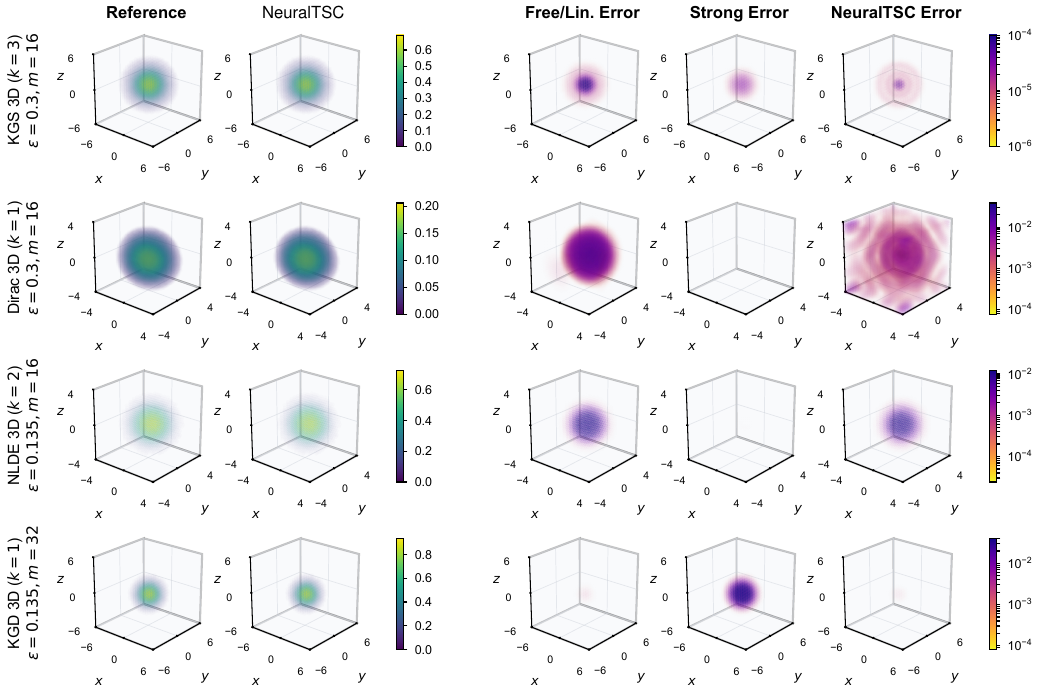}
\caption{Terminal fields and pointwise errors across three-dimensional test problems.}
\label{fig:3d_cross_eq_dist}
\end{figure}

In three dimensions we transfer the models from $16^3$ to $64^3$
without retraining. \Cref{fig:3d_cross_eq_dist} shows one blind
initial condition per equation for seed 42 on a $32^3$ display grid.
We compare the methods after three cycles for KGS, two for NLDE,
and one for linear Dirac and KGD. The spatial window and logarithmic
error scale are common to each row. We show the full domain for linear
Dirac because the error reaches the boundary. Blank panels indicate
that the analytic control's error falls below the display threshold.

The transfer plots hold cycle count fixed within each comparison, whereas
work comparisons require a common accuracy target. The supplement reports
summed transfer costs and repeated end-to-end timings separately.

\subsection{Computational cost}\label{subsec:work_precision}

We first test the 1D cubic NLKG benchmark of~\cite{bao2019jcp}:
\begin{equation}\label{eq:kg_bao_zhao}
\varepsilon^2 u_{tt} - u_{xx} + \frac{1}{\varepsilon^2}u + u^3 = 0,
\qquad x\in[-16,16],\ \ t\in[0,1.60],\ \ N=256,
\end{equation}
with periodic boundary conditions, scaled velocity $p=\varepsilon^2 u_t$,
and dyadic $\varepsilon\in\{1,2^{-1},\ldots,2^{-6}\}$. We compare
eighteen verified sequential integrators---finite differences,
exponential wave integrators~\cite{bao2012analy,bao2019jcp}, splitting
schemes~\cite{yoshida1990,dong2014time}, limit and multiscale
integrators~\cite{faou2014asymptotic,bao2014mti}, two-scale methods,
and nested Picard schemes~\cite{baumstark2018ua,chartier2015,cai2022npi}---against
Parareal with C3 and NeuralTSC (Table~SM16 lists setup and training
details). References use spectral DOP853 for $\varepsilon\ge2^{-4}$ and
refined fourth-order splitting for smaller $\varepsilon$. Each method is
timed on its fastest qualifying grid (all seeds meeting the final
relative $L^2$ tolerance; four models for NLKG and three for the other
equations), reporting median runtimes over repeated runs at the first
qualifying cycle. Online timings include coarse sweeps, inference, and
communication, and exclude training and offline stopping-cycle search;
misses report the smallest recorded error.

\begin{figure}[tbp]
\centering
\includegraphics[width=\linewidth]{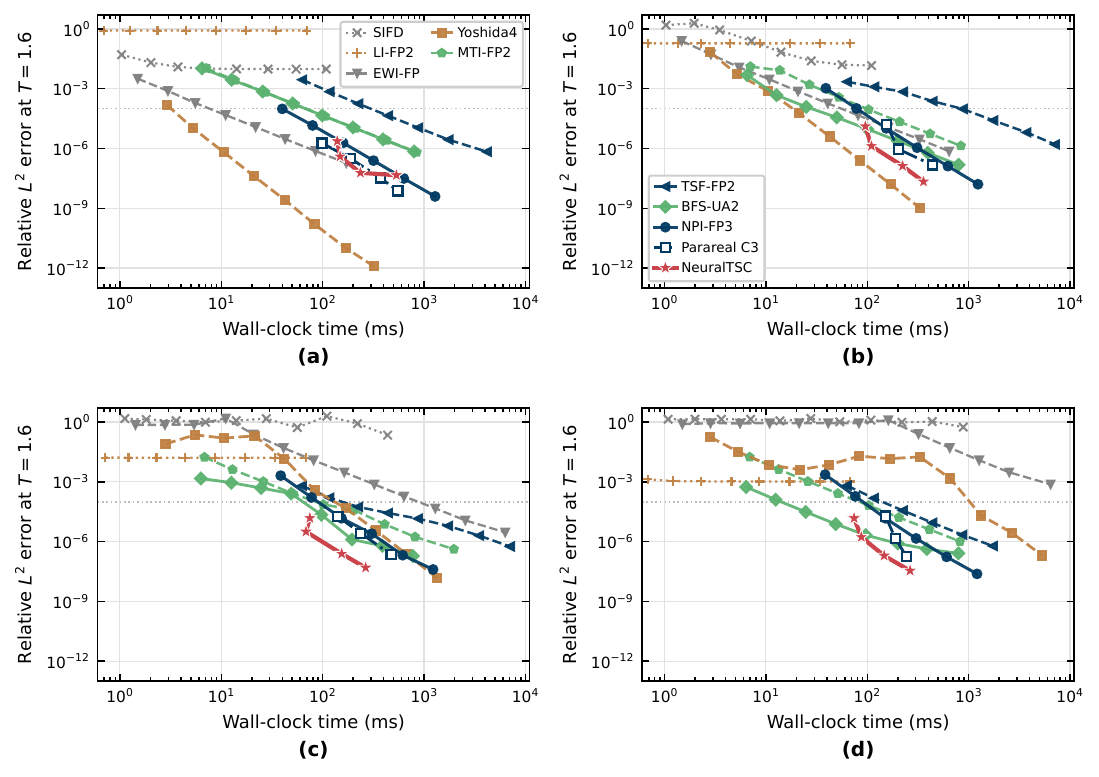}
\caption{Work--precision comparison for cubic NLKG across oscillatory regimes.}
\label{fig:work_precision_main}
\end{figure}

\begin{figure}[tbhp]
\centering
\includegraphics[width=\linewidth]{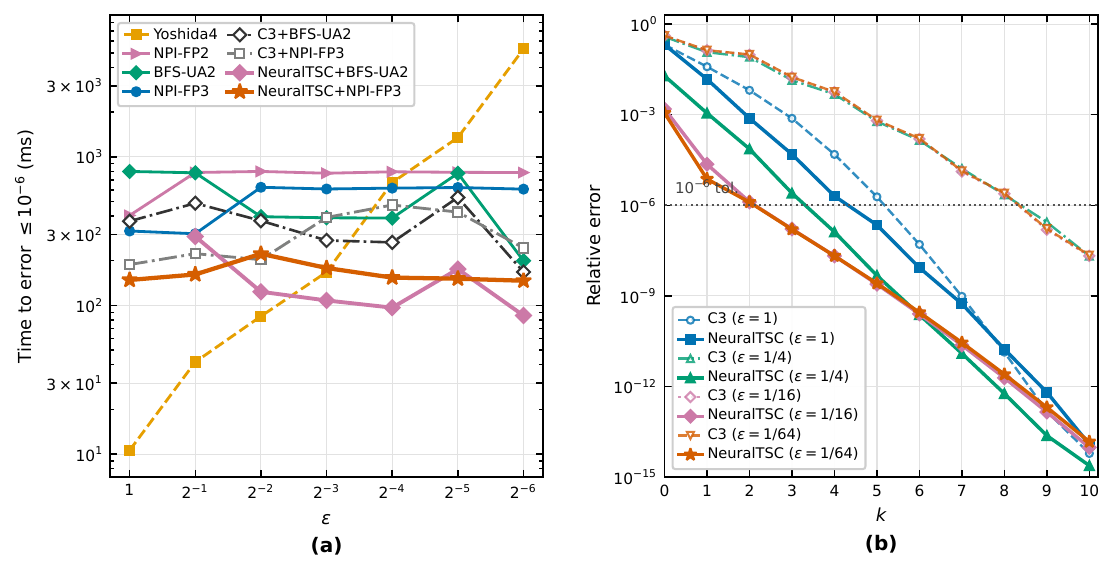}
\caption{Cubic NLKG: (a)~time to tolerance; (b)~iteration error across regimes.}
\label{fig:regime_runtime_scaling}
\end{figure}

For cubic NLKG on $[0,1.60]$ ($32$ blocks, $H=0.05$), we apply the causal
correction~\eqref{eq:method_additive_order} on $|\ell_x|\le48$ with NPI-FP3
and BFS-UA2 fine propagators. In \cref{fig:work_precision_main,tab:work_precision_summary},
fourth-order splitting is fastest for $\varepsilon\ge2^{-2}$, whereas
NeuralTSC leads all four transition and stiff regimes ($\varepsilon\le2^{-3}$);
\cref{fig:regime_runtime_scaling} separates runtime from maximum four-seed
error decay on a fixed NPI-FP3 grid.

\begin{table}[tbp]
\centering
\caption{Cubic NLKG runtimes (ms) at $10^{-6}$ tolerance (parentheses: best error on a miss). Bold marks the shortest runtime among UA/parallel solvers (below the rule) and, for $\varepsilon\ge2^{-2}$, classical splitting when faster overall; shm uses a zero-IPC barrier.}
\label{tab:work_precision_summary}
{\scriptsize\setlength{\tabcolsep}{0.65pt}
\begin{tabular*}{\linewidth}{@{\extracolsep{\fill}}llccccccc@{}}
\toprule
 & & \multicolumn{3}{c}{Relativistic ($H/\varepsilon^2<1$)} & \multicolumn{4}{c}{Transition \& nonrelativistic ($H/\varepsilon^2\ge1$)} \\
\cmidrule(lr){3-5}\cmidrule(l){6-9}
Method & Family & $\varepsilon=1$ & $2^{-1}$ & $2^{-2}$ & $2^{-3}$ & $2^{-4}$ & $2^{-5}$ & $2^{-6}$ \\
\midrule
Strang TS-FP & TS-FP & 74.7 & 155.0 & 361.9 & 688.8 & 1231.7 & 2944.0 & 5659.7 \\
Yoshida4 & TS-FP & \textbf{10.6} & \textbf{41.7} & \textbf{84.6} & 167.7 & 671.8 & 1347.5 & 5323.8 \\
EWI-FP (stb.) & EWI & 84.9 & 161.2 & 641.9 & 3156.4 & $(2.9{\times}10^{-6})$ & $(4.7{\times}10^{-5})$ & $(7.5{\times}10^{-4})$ \\
EWI-FP (uns.) & EWI & 148.5 & 143.5 & 594.5 & 2791.9 & $(2.2{\times}10^{-6})$ & $(3.4{\times}10^{-5})$ & $(5.4{\times}10^{-4})$ \\
MTI-FP2 & MTI (UA2) & 845.1 & 824.1 & $(1.4{\times}10^{-6})$ & 1971.2 & 1968.1 & 2089.8 & $(1.0{\times}10^{-6})$ \\
BFS-UA2 & BFS (UA2) & 797.6 & 780.7 & 395.7 & 389.0 & 387.5 & 774.9 & 199.8 \\
TSF-FP2 & TSF (UA2) & 4169.8 & 7355.3 & $(1.6{\times}10^{-6})$ & $(2.5{\times}10^{-6})$ & 7042.3 & 3480.7 & 1731.8 \\
NPI-FP2 & NPI (UA2) & 403.3 & 784.7 & 797.6 & 775.6 & 793.2 & 787.0 & 783.7 \\
NPI-FP3 & NPI (UA3) & 317.0 & 303.8 & 624.0 & 607.7 & 615.9 & 621.6 & 606.4 \\
\midrule
C3 Parareal & BFS-UA2 & 369.1 & 487.6 & 371.6 & 273.9 & 265.8 & 533.3 & 168.0 \\
C3 Parareal & NPI-FP3 & 188.4 & 223.2 & 203.3 & 391.1 & 474.2 & 425.0 & 243.5 \\
\textbf{NeuralTSC} & BFS-UA2 & $(1.1{\times}10^{-6})$ & 291.4 & 123.6 & 108.1 & 96.7 & 175.8 & 85.5 \\
\textbf{NeuralTSC} & NPI-FP3 & 148.4 & 161.7 & 222.8 & 178.7 & 154.0 & 151.4 & 146.7 \\
\shortstack[l]{C3 Parareal\\(shm)} & UA2/NPI3 & 95.9 & 221.2 & 185.6 & 163.5 & 140.5 & 229.5 & 105.4 \\
\shortstack[l]{\textbf{NeuralTSC}\\(shm)} & UA2/NPI3 & \textbf{48.3} & \textbf{47.9} & \textbf{96.3} & \textbf{63.6} & \textbf{65.0} & \textbf{116.4} & \textbf{58.5} \\
\bottomrule
\end{tabular*}}
\end{table}

\begin{figure}[tbp]
\centering
\includegraphics[width=\linewidth]{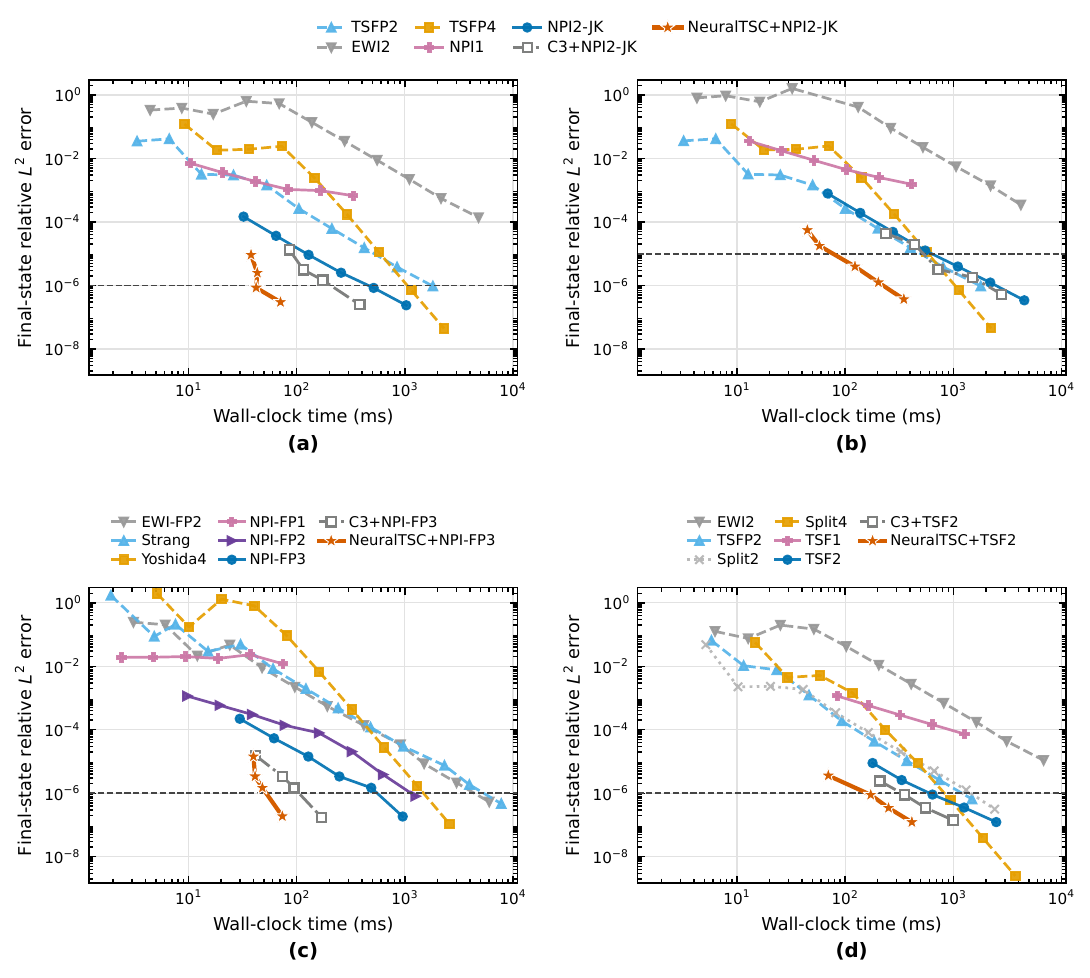}
\caption{Work--precision curves for four strongly oscillatory wave problems.}
\label{fig:all4_work_precision}
\end{figure}

\begin{figure}[tbhp]
\centering
\includegraphics[width=\linewidth]{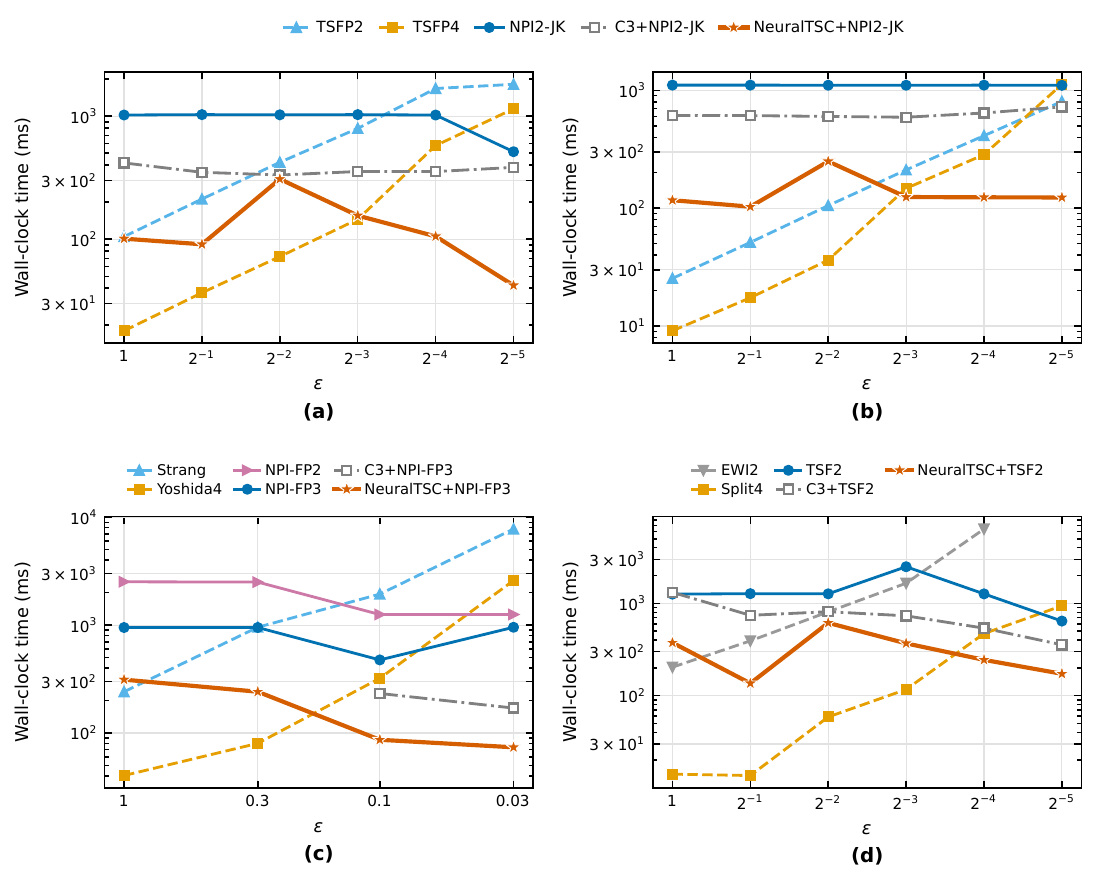}
\caption{Runtime to tolerance across the tested wave equations and oscillatory regimes.}
\label{fig:all4_regime_scaling}
\end{figure}

We extend the same protocol to linear and cubic nonlinear Dirac
equations~\cite{bao2016dirac,bao2017dirac,jahnke2024dirac},
bidirectionally coupled KGS~\cite{cai2023kgs}, and Yukawa-coupled
KGD~\cite{yi2019kgd,chartier2015} (where parallel TSF2 re-encodes the
state at each slice). \Cref{fig:all4_work_precision,tab:all5_work_precision_summary}
(full scan in Table~SM12) show that NeuralTSC achieves the shortest
runtime in every stiff benchmark, and for strongly coupled KGS it
converges where C3 exhausts the cycle budget.
\Cref{fig:all4_regime_scaling} isolates the correction on matched grids:
sweeps saved offset inference whenever phase errors persist. The
residual-decay and cycle-forecast activation rules (Table~SM14) and
alternative coarse maps (Table~SM17) confirm that cycle counts alone do
not predict wall-clock savings; in particular, a small interface
residual can conceal a phase-aligned error.

\begin{table}[tbp]
\centering
\caption{Wall-clock cost comparison across the relativistic wave benchmarks.}
\label{tab:all5_work_precision_summary}
{\scriptsize\setlength{\tabcolsep}{1.3pt}
\begin{tabular*}{\linewidth}{@{\extracolsep{\fill}}lccccccc@{}}
\toprule
Benchmark ($\varepsilon$, tol) & Fastest class. & Seq.\ UA & C3 & \textbf{NeuralTSC} & $K_{\mathrm{CL}}/\bar K_{\mathrm{NT}}$ & vs.\ UA & vs.\ C3 \\
\midrule
KG ($2^{-6}$, $10^{-6}$) & 5323.8 (Yoshida4) & 199.8 (BFS-UA2) & 168.0 & \textbf{85.5} & $9/3.00$ & $2.34\times$ & $1.96\times$ \\
Lin.\ Dirac ($2^{-5}$, $10^{-6}$) & 1148.0 (TSFP4) & 514.2 (NPI2-JK) & 383.4 & \textbf{42.1} & $7/1.00$ & $12.21\times$ & $9.10\times$ \\
NL Dirac ($2^{-5}$, $10^{-5}$) & 804.8 (TSFP2) & 1103.3 (NPI2-JK) & 723.7 & \textbf{123.4} & $9/2.00$ & $8.94\times$ & $5.87\times$ \\
KGS $\lambda{=}1$ ($0.03$, $10^{-6}$) & 1280.6 (Yoshida4) & 118.8 (NPI-FP3) & 39.4 & \textbf{34.1} & $2/1.00$ & $3.48\times$ & $1.16\times$ \\
KGS $\lambda{=}4$ ($0.03$, $10^{-6}$) & 2589.1 (Yoshida4) & 955.0 (NPI-FP3) & 170.1 & \textbf{73.6} & $3/1.00$ & $12.98\times$ & $2.31\times$ \\
KG--Dirac ($2^{-5}$, $10^{-6}$) & 940.3 (Split4) & 642.5 (TSF2) & 355.6 & \textbf{172.4} & $5/2.00$ & $3.73\times$ & $2.06\times$ \\
\bottomrule
\end{tabular*}}
\end{table}

Because the increment-tangent update acts only after the initial coarse
solve, we also embed the learned correction directly into the coarse
map. Denoting this coarse-compensated form (hereafter NeuralTSC) by
\begin{equation}\label{eq:neuraltsc_sc}
G_{\mathrm{NT}}(U_j) = G_{\mathrm{comm}}(U_j) + \mathcal{R}_\theta(U_j),
\end{equation}
we set $G_{\mathrm{comm}}=C_3$ for NLKG and weakly coupled KGS,
$G_{\mathrm{comm}}=G_{\mathrm{KGS}}$ (time-averaged mean-field unitary
flow) for strongly coupled KGS, and the symmetric norm-preserving
composition
$e^{-i\frac{H}{2}W_{\mathrm{comm}}}\circ C_3\circ e^{-i\frac{H}{2}W_{\mathrm{comm}}}$
with $W_{\mathrm{comm}}=V+\gamma|\Phi|^2$ (Dirac, updated density after
$C_3$) or $W_{\mathrm{comm}}=\omega V$ on $\Psi$ and $C_3$ on $\phi$
(KG--Dirac). Here $\mathcal{R}_\theta$ approximates the remaining
non-commuting envelope defect by three-point Simpson--Duhamel
quadrature. Inside Parareal,
\[
 U_{j+1}^{(k)} = G_{\mathrm{NT}}(U_j^{(k)})
 + \mathcal{F}(U_j^{(k-1)}) - G_{\mathrm{NT}}(U_j^{(k-1)}),
\]
the two coarse terms cancel at the fine fixed point; all analytic and
learned runs skip the exact prefix $j<k-1$ and set
$U_k^{(k)}=\mathcal{F}(U_{k-1}^{(k-1)})$ (training and safeguards in
Section~SM5.5).

\Cref{tab:pinned_coarse_online} reports pinned medians across three
sessions (four repeats each; asterisks mark missed tolerances, $\dagger$
continuous TSF2, and $\S$ C3 timings from Table~SM17; $D_0$ is omitted
where the tangent baseline missed target). NeuralTSC achieves the
shortest qualifying time on all ten stiff problems, yielding
$2.18\times$--$12.00\times$ speedups over sequential uniformly accurate
solvers on matched grids. Relative to its analytic base alone
(Table~SM20), the learned term reduces cost in every case---e.g., saving
one sweep and about $21\%$ runtime on strongly coupled KGS. Under a
$1.4\times$ amplitude scale and $12\%$ shift without retraining
(Table~SM19), NeuralTSC meets tolerance for all $13$ seeds on the four
nonlinear problems and improves on C3 and $D_0$, while for KG--Dirac
$G_V$ alone matches two cycles at lower cost. For reference-free online
stopping, we monitor
$\delta^{(k)}=\|U^{(k)}-U^{(k-1)}\|_F/\|U^{(k)}\|_F\le c\,\mathrm{tol}$
rather than the Schur residual (cf.\ \cref{thm:main_unitary_schur};
Table~SM18). With $c=0.1$, all NeuralTSC runs meet both tolerances, and
paired online savings persist except on weakly coupled KGS.

\begin{table}[tbp]
\centering
\caption{Median runtimes (ms) and cycle counts for ten stiff problems.}
\label{tab:pinned_coarse_online}
{\scriptsize\setlength{\tabcolsep}{2.2pt}\resizebox{\linewidth}{!}{%
\begin{tabular}{@{}lccccc@{\hspace{6pt}}ccc@{}}
\toprule
 & \multicolumn{5}{c}{Reference timings from Table~SM17} & \multicolumn{3}{c}{Coarse compensation} \\
\cmidrule(lr){2-6}\cmidrule(l){7-9}
Stiff benchmark ($\varepsilon$, $N_t$) & Seq.\ UA & C3 & $C_{\mathrm{split2}}$ & $C_{\mathrm{UA1}}$ & $D_0$ & $G_{\mathrm{comm}}$ & \textbf{NeuralTSC} & NT (on) \\
\midrule
NLKG ($2^{-4}$, UA2 $1024$) & 405.2 & 237.3 (9) & 239.0 (8) & 208.5 (6) & 219.3 (7) & 237.3${}^{\S}$ (9) & \textbf{99.8} (3.00) & 140.0 (4.5) \\
NLKG ($2^{-4}$, NPI3 $256$) & 603.1 & 340.8 (10) & 288.4 (8) & 277.7 (6) & 339.5 (8) & 340.8${}^{\S}$ (10) & \textbf{145.5} (3.50) & 182.5 (4.5) \\
NLKG ($2^{-6}$, UA2 $512$) & 201.2 & 173.5 (9) & 142.2 (6) & 180.9 (6) & --- & 173.5${}^{\S}$ (9) & \textbf{92.2} (3.00) & 119.3 (4.8) \\
NLKG ($2^{-6}$, UA2 $1024$) & 410.2 & 260.1 (10) & 180.3 (6) & 199.4 (6) & 249.3 (8) & 260.1${}^{\S}$ (10) & \textbf{112.2} (3.50) & 155.0 (4.8) \\
NLKG ($2^{-6}$, NPI3 $256$) & 613.3 & 328.0 (10) & 219.3 (6) & 241.8 (6) & 351.5 (8) & 328.0${}^{\S}$ (10) & \textbf{161.9} (4.00) & 191.4 (4.8) \\
Lin.\ Dirac ($2^{-5}$, $512$) & 1005.7 & 336.4 (7) & 421.8 (7) & 198.1 (2) & 233.7 (4) & 169.1 (3) & \textbf{132.3} (1.67) & 194.7 (3.0) \\
NL Dirac ($2^{-5}$, $256$) & 1088.0 & 455.9 (9) & 380.0 (6) & 338.8 (3) & 498.4 (7) & 148.9 (3) & \textbf{121.8} (2.00) & 179.2 (3.0) \\
KGS $\lambda{=}1$ ($0.03$, $64$) & 114.9 & 37.8 (2) & 117.0 (4) & 44.4${}^{*}$ (1) & 58.1 (2) & 36.6 (2) & \textbf{33.5} (1.33) & 80.8 (3.0) \\
KGS $\lambda{=}4$ ($0.03$, $512$) & 917.2 & 129.9 (3) & 491.8${}^{*}$ ($>$10) & 167.8 (3) & 188.0 (3) & 96.9 (2) & \textbf{76.4} (1.00) & 121.5 (2.0) \\
KG--Dirac ($2^{-5}$, $64$) & 637.4${}^{\dagger}$ & 380.0 (5) & 429.3${}^{*}$ (5) & 600.2 (2) & 240.9 (3) & 229.9 (3) & \textbf{167.4} (2.00) & 247.1 (3.0) \\
\bottomrule
\end{tabular}}}
\end{table}

\subsection{Accuracy on a coarse time grid}\label{subsec:coarse_grid_advantage}
The preceding comparisons allow the time step to vary with the method.
We now fix $N_t=64$ and compare the terminal errors of C3 and
increment-tangent NeuralTSC after three cycles. Both target the same
fine discretization: NPI-FP3 for KG and KGS, NPI2-JK for the Dirac
equations, and TSF2 for KG--Dirac. The dagger in
\cref{tab:coarse_grid_comparison} identifies the TSF2 target obtained
by re-encoding the state at each slice. We focus on
$\Delta t/\varepsilon^2\ge1$ and report all 33 cases in Table~SM13.

Refining the fine step helps only once the iteration error is small.
With the block partition fixed, increasing $N_t$ from 32 to 128
reduces the median terminal error of the fine solver by nearly
a factor of 40. The median error after three C3 sweeps barely changes.

The same distinction explains the variation across equations in
\cref{tab:coarse_grid_comparison}. Where C3 still differs substantially
from the fine trajectory, the learned correction can remove much of
that discrepancy. In several KGS cases C3 is already close to the
fine solution, leaving little room for further improvement.

The comparison with sequential methods has a different interpretation.
When the time step no longer resolves the fast oscillations, classical
splitting loses accuracy and the exponential wave integrator can become
unstable. The uniformly accurate fine propagator determines the accuracy
available on this grid. The correction determines how quickly the
iteration approaches it.

\begin{table}[tbp]
\centering
\caption{Terminal errors after three cycles on the common grid of $N_t=64$ steps.}
\label{tab:coarse_grid_comparison}
{\scriptsize\setlength{\tabcolsep}{2.0pt}\resizebox{\linewidth}{!}{%
\begin{tabular}{@{}lc@{\hspace{6pt}}cccc@{\hspace{7pt}}cccc@{}}
\toprule
 & & \multicolumn{4}{c}{Non-UA / UA1 serial} & \multicolumn{4}{c}{Fixed-point target \& $k=3$ iterates} \\
\cmidrule(lr){3-6}\cmidrule(l){7-10}
Benchmark ($\varepsilon$) & $\Delta t/\varepsilon^2$ & EWI & Split 2 & Split 4 & UA1 & Target & C3 & \textbf{NeuralTSC} & C3/NT \\
\midrule
KG ($2^{-3}$) & $1.60$ & $2.35{\times}10^{-1}$ & $1.68{\times}10^{-2}$ & $4.11{\times}10^{-2}$ & $6.01{\times}10^{-3}$ & $1.12{\times}10^{-5}$ & $4.39{\times}10^{-2}$ & $\mathbf{1.12{\times}10^{-5}}$ & $3914\times$ \\
KG ($2^{-4}$) & $6.40$ & $7.37{\times}10^{-1}$ & $8.87{\times}10^{-2}$ & $1.55{\times}10^{-1}$ & $4.89{\times}10^{-3}$ & $1.49{\times}10^{-5}$ & $4.71{\times}10^{-2}$ & $\mathbf{1.49{\times}10^{-5}}$ & $3168\times$ \\
KG ($2^{-5}$) & $25.60$ & $8.27{\times}10^{-1}$ & $2.10{\times}10^{-2}$ & $1.98{\times}10^{-2}$ & $1.25{\times}10^{-3}$ & $1.42{\times}10^{-5}$ & $4.80{\times}10^{-2}$ & $\mathbf{1.42{\times}10^{-5}}$ & $3379\times$ \\
KG ($2^{-6}$) & $102.40$ & $8.51{\times}10^{-1}$ & $4.05{\times}10^{-3}$ & $7.11{\times}10^{-3}$ & $3.79{\times}10^{-4}$ & $1.46{\times}10^{-5}$ & $4.83{\times}10^{-2}$ & $\mathbf{1.46{\times}10^{-5}}$ & $3299\times$ \\
\midrule
Lin.\ Dirac ($2^{-4}$) & $2.00$ & $5.38{\times}10^{-1}$ & $7.06{\times}10^{-3}$ & $9.84{\times}10^{-3}$ & $3.85{\times}10^{-3}$ & $1.37{\times}10^{-5}$ & $1.78{\times}10^{-3}$ & $\mathbf{1.37{\times}10^{-5}}$ & $130\times$ \\
Lin.\ Dirac ($2^{-5}$) & $8.00$ & $2.50{\times}10^{-1}$ & $3.17{\times}10^{-3}$ & $1.95{\times}10^{-2}$ & $1.88{\times}10^{-3}$ & $9.21{\times}10^{-6}$ & $1.75{\times}10^{-3}$ & $\mathbf{9.21{\times}10^{-6}}$ & $190\times$ \\
\midrule
NL Dirac ($2^{-4}$) & $2.00$ & Div & $7.16{\times}10^{-3}$ & $1.00{\times}10^{-2}$ & $1.00{\times}10^{-2}$ & $6.22{\times}10^{-5}$ & $1.09{\times}10^{-1}$ & $\mathbf{6.22{\times}10^{-5}}$ & $1757\times$ \\
NL Dirac ($2^{-5}$) & $8.00$ & $6.10{\times}10^{-1}$ & $3.19{\times}10^{-3}$ & $1.95{\times}10^{-2}$ & $8.76{\times}10^{-3}$ & $4.86{\times}10^{-5}$ & $1.10{\times}10^{-1}$ & $\mathbf{4.86{\times}10^{-5}}$ & $2262\times$ \\
\midrule
KGS $\lambda{=}1$ ($0.10$) & $1.56$ & $4.90{\times}10^{-3}$ & $3.07{\times}10^{-3}$ & $1.29{\times}10^{-3}$ & $4.79{\times}10^{-3}$ & $2.92{\times}10^{-6}$ & $2.90{\times}10^{-6}$ & $\mathbf{2.92{\times}10^{-6}}$ & $1.0\times$ \\
KGS $\lambda{=}1$ ($0.03$) & $17.36$ & $2.01{\times}10^{-2}$ & $1.88{\times}10^{-2}$ & $2.02{\times}10^{-1}$ & $1.26{\times}10^{-3}$ & $8.94{\times}10^{-7}$ & $8.94{\times}10^{-7}$ & $\mathbf{8.94{\times}10^{-7}}$ & $1.0\times$ \\
\midrule
KGS $\lambda{=}4$ ($0.10$) & $1.56$ & $5.11{\times}10^{-2}$ & $4.65{\times}10^{-2}$ & $2.11{\times}10^{-2}$ & $7.77{\times}10^{-2}$ & $7.09{\times}10^{-5}$ & $3.87{\times}10^{-4}$ & $\mathbf{7.09{\times}10^{-5}}$ & $5.5\times$ \\
KGS $\lambda{=}4$ ($0.03$) & $17.36$ & $2.03{\times}10^{-1}$ & $2.09{\times}10^{-1}$ & $1.30{\times}10^{0}$ & $2.03{\times}10^{-2}$ & $1.43{\times}10^{-5}$ & $1.43{\times}10^{-5}$ & $\mathbf{1.43{\times}10^{-5}}$ & $1.0\times$ \\
\midrule
KG--Dirac ($2^{-4}$) & $1.00$ & $4.35{\times}10^{-2}$ & $7.78{\times}10^{-4}$ & $3.77{\times}10^{-4}$ & $3.03{\times}10^{-4}$ & $1.40{\times}10^{-6}{}^{\dagger}$ & $5.87{\times}10^{-5}$ & $\mathbf{1.40{\times}10^{-6}}$ & $42\times$ \\
KG--Dirac ($2^{-5}$) & $4.00$ & $1.99{\times}10^{-1}$ & $7.73{\times}10^{-3}$ & $5.14{\times}10^{-3}$ & $2.91{\times}10^{-4}$ & $8.89{\times}10^{-7}{}^{\dagger}$ & $5.83{\times}10^{-5}$ & $\mathbf{8.89{\times}10^{-7}}$ & $66\times$ \\
\bottomrule
\end{tabular}}}
\end{table}

\FloatBarrier
\subsection{Convergence reliability on matched fine grids}\label{subsec:matched_fine}
Holding $N_t$ fixed separates the fine integrator's discretization accuracy
from the iteration's ability to reach its discrete fixed point within the
cycle budget. Across 33 matched high-resolution configurations, the increment-tangent
NeuralTSC baseline meets the fine-trajectory tolerance in every case. C3
Parareal reaches the cycle cap above tolerance in seven. Table~SM15 gives
the full comparison, and \cref{tab:matched_fine} lists the seven cases.

The largest discrepancy occurs in strongly coupled KGS. After ten
cycles, C3 still has terminal errors of order $10^{-2}$, whereas
NeuralTSC reaches the fine trajectory with terminal errors of order
$10^{-7}$. Since the two methods use the same fine propagator,
this difference reflects the remaining iteration error.

\begin{table}[htbp]
\centering
\caption{Terminal errors for the seven cases in which C3 misses the trajectory tolerance.}
\label{tab:matched_fine}
{\footnotesize\setlength{\tabcolsep}{4.0pt}
\begin{tabular*}{\linewidth}{@{\extracolsep{\fill}}lccccc@{}}
\toprule
Benchmark ($N_t$, fine solver) & $\varepsilon$ & Target (Fine) & C3 (cycle 10) & \textbf{NeuralTSC} & $K_{\mathrm{CL}}/\bar K_{\mathrm{NT}}$ \\
\midrule
Cubic NLKG ($512$, NPI-FP3) & $1/4$ & $1.61\times10^{-8}$ & $9.05\times10^{-8}$ & $\mathbf{1.79\times10^{-8}}$ & $>10 / \mathbf{6.00}$ \\
Cubic NLKG ($512$, NPI-FP3) & $1/8$ & $2.39\times10^{-8}$ & $6.24\times10^{-8}$ & $\mathbf{2.79\times10^{-8}}$ & $>10 / \mathbf{6.50}$ \\
Cubic NLKG ($512$, NPI-FP3) & $1/16$ & $3.98\times10^{-8}$ & $6.72\times10^{-8}$ & $\mathbf{4.96\times10^{-8}}$ & $>10 / \mathbf{6.50}$ \\
Cubic NLKG ($512$, NPI-FP3) & $1/64$ & $2.39\times10^{-8}$ & $1.00\times10^{-7}$ & $\mathbf{2.70\times10^{-8}}$ & $>10 / \mathbf{6.75}$ \\
Nonlinear Dirac ($1024$, NPI2-JK) & $1/2$ & $2.85\times10^{-7}$ & $1.06\times10^{-6}$ & $\mathbf{3.20\times10^{-7}}$ & $>10 / \mathbf{8.00}$ \\
KGS $\lambda=4$ ($512$, NPI-FP3) & $1$ & $3.22\times10^{-7}$ & $1.82\times10^{-2}$ & $\mathbf{3.85\times10^{-7}}$ & $>10 / \mathbf{8.67}$ \\
KGS $\lambda=4$ ($512$, NPI-FP3) & $0.30$ & $2.54\times10^{-7}$ & $8.81\times10^{-2}$ & $\mathbf{3.70\times10^{-7}}$ & $>10 / \mathbf{9.67}$ \\
\bottomrule
\end{tabular*}}
\end{table}
\FloatBarrier

\subsection{Spectral complementarity, out-of-distribution transfer, and scaling}\label{subsec:p0_diagnostics}
The timing comparisons in Sections~\ref{subsec:work_precision}--\ref{subsec:matched_fine}
raise a question: which components of the error account for the
sweeps saved by NeuralTSC?

\subsubsection*{Error decay by Fourier mode}
\begin{figure}[htbp]
  \centering
  \includegraphics[width=\textwidth]{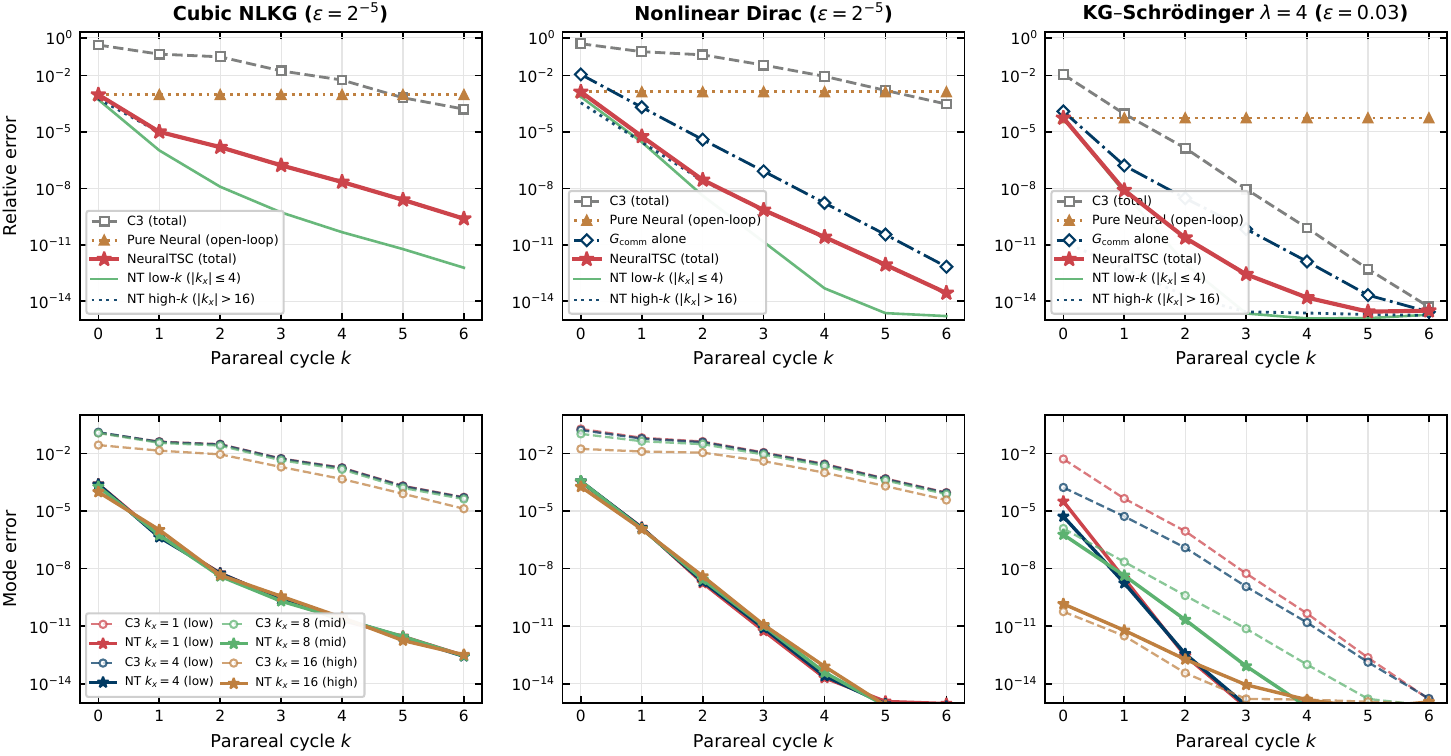}
  \caption{Interface error by spatial frequency band (top) and individual Fourier mode (bottom) over successive Parareal cycles.}
  \label{fig:p0_mode_convergence}
\end{figure}

We track the interface error $e^{(k)}=C^{(k)}-C_\varepsilon^\star$
for $k=0,\ldots,6$. We set $\varepsilon=2^{-5}$ for cubic NLKG
and nonlinear Dirac, and $\varepsilon=0.03$ with $\lambda=4$ for KGS.
\Cref{fig:p0_mode_convergence} shows individual spatial Fourier modes
and three bands defined by $|k_x|\le4$, $5\le|k_x|\le16$, and $|k_x|>16$.

The neural prediction alone gives a smaller initial error than C3,
but the error levels off. In contrast, C3 continues to reduce
the error, although low and intermediate modes decay slowly in
NLKG and nonlinear Dirac. Comparing the analytic map $G_{\mathrm{comm}}$
with NeuralTSC separates the effect of the learned correction from
that of the coarse dynamics. The correction reduces the defect left
by the analytic map, and subsequent fine sweeps reduce the error
below the level attained by the neural prediction alone.

\begin{figure}[htbp]
  \centering
  \includegraphics[width=\textwidth]{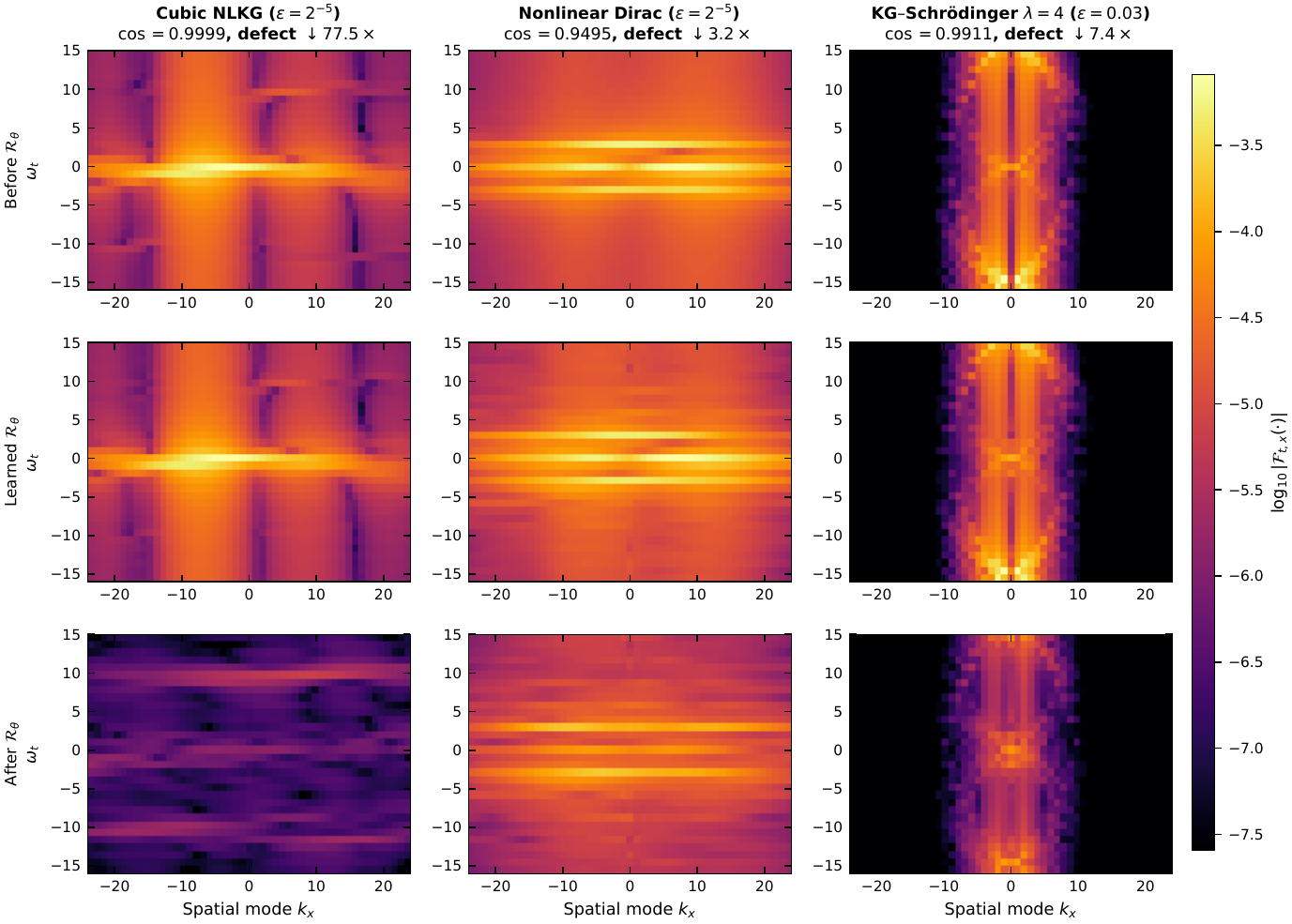}
  \caption{Spacetime Fourier spectrum $\log_{10}|\mathcal{F}_{t,x}(\cdot)|$
  of the cycle-$0$ demodulated coarse-to-fine defect before
  $\mathcal{R}_\theta$ (top), the learned correction $\mathcal{R}_\theta$
  (middle), and the remaining defect after correction (bottom).}
  \label{fig:p0_fourier_defect}
\end{figure}

The space--time spectra in \cref{fig:p0_fourier_defect} show how
the correction acts at initialization. The largest components of
$\mathcal R_\theta$ coincide with the dominant frequencies of the
demodulated coarse-to-fine defect.
The cosine similarity between the defect and the correction is
$0.9999$ for cubic NLKG, $0.9495$ for nonlinear Dirac, and $0.9911$
for strongly coupled KGS. The corresponding defect norms decrease by
factors of $77.5$, $3.17$, and $7.41$, respectively.

\subsubsection*{Transfer without retraining}
We keep the trained operators fixed and change the initial data,
physical parameters, or spatial resolution. The new initial data
include colliding wave packets, modulated super-Gaussian profiles,
and random band-limited Fourier series. We vary the NLKG coupling
over $\lambda\in\{0.5,2\}$ and the KGS coupling over
$\lambda\in\{2.5,5\}$. The Dirac tests include a double-well potential,
a shifted vector potential, and $\gamma=2$. For KG--Dirac we test
$g=1.5$ and a double-well potential.

\begin{figure}[htbp]
  \centering
  \includegraphics[width=\textwidth]{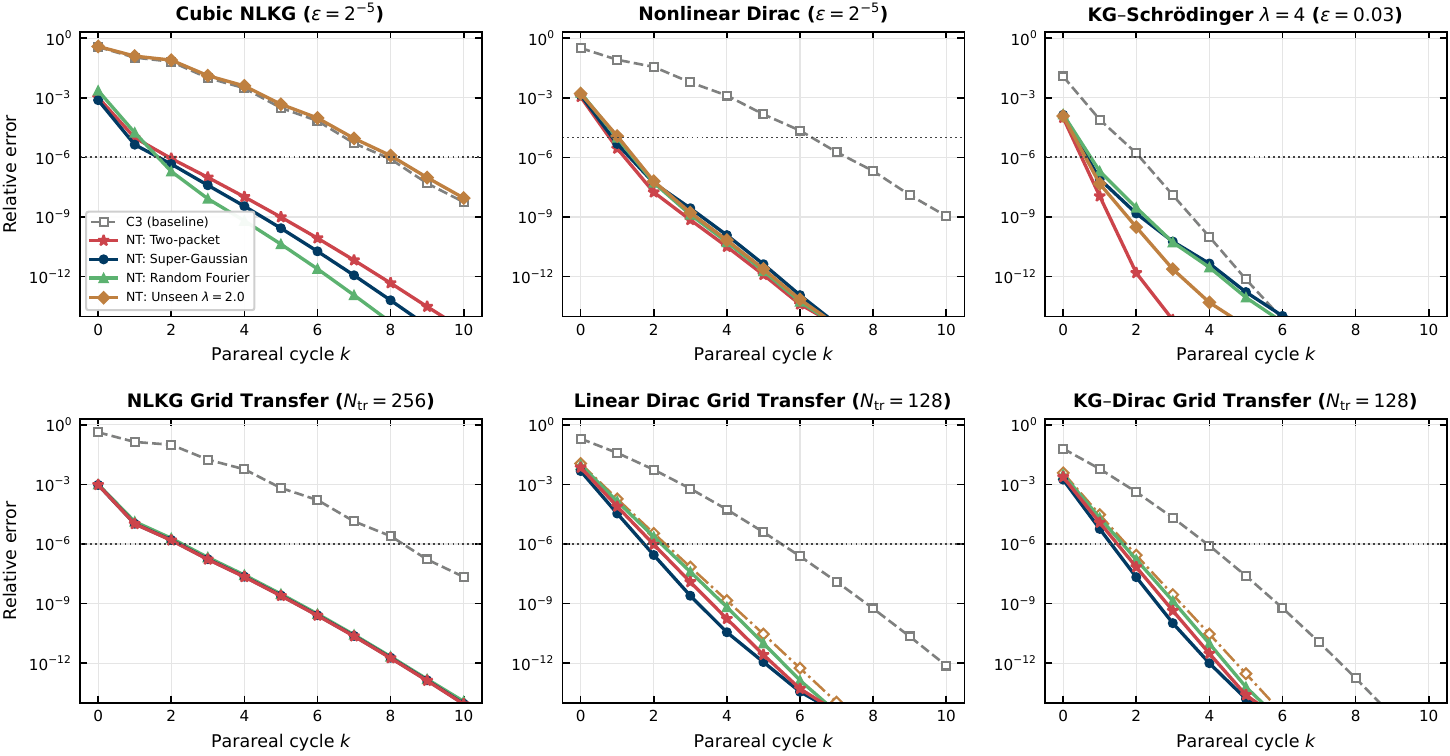}
  \caption{Zero-shot out-of-distribution convergence: unseen initial
  conditions and physical parameters (top); $0.5\times$--$4\times$
  mismatched spatial resolutions (bottom).}
  \label{fig:p0_ood_stress}
\end{figure}

NeuralTSC requires fewer cycles than C3 in every configuration in
\cref{tab:p0_ood_summary}. All three seeds meet the online stopping
criterion in each case. As \cref{fig:p0_ood_stress} shows, changing
the resolution from half to four times the training resolution
has little effect on the cycle count. The network acts on the same
band of modes even as the number of grid points increases.

Changing the equation can have a larger effect. Doubling the cubic
coupling in NLKG changes the forcing that the network learned at
$\lambda=1$. The frozen model needs nine cycles, compared
with eleven for C3. The increase is less pronounced when the
analytic propagator accounts for the new potential or coupling.

\begin{table}[htbp]
\centering
\caption{Zero-shot out-of-distribution stress summary across all five PDEs
(41 cases, 3 seeds each; cycle counts shown as $\mathrm{C3}\to\mathrm{NeuralTSC}$).}
\label{tab:p0_ood_summary}
{\scriptsize\setlength{\tabcolsep}{2.5pt}
\begin{tabular*}{\linewidth}{@{\extracolsep{\fill}}lccccc@{}}
\toprule
Benchmark ($\varepsilon$) & Unseen ICs (3) & Unseen physics & Grids ($0.5\times$--$4\times$) & vs.\ C3 & Online pass \\
\midrule
Cubic NLKG ($2^{-5}$)      & $6\text{--}8 \to \mathbf{2.00}$ & $7\text{--}11 \to \mathbf{6.00\text{--}9.00}$ & $9 \to \mathbf{2.33\text{--}2.67}$ & 8/8 & 24/24 \\
Linear Dirac ($2^{-5}$)    & $6 \to \mathbf{1.00}$           & $6 \to \mathbf{1.00\text{--}3.00}$            & $6 \to \mathbf{2.00\text{--}3.00}$ & 8/8 & 24/24 \\
Nonlinear Dirac ($2^{-5}$) & $7\text{--}10 \to \mathbf{1.00}$ & $8\text{--}11 \to \mathbf{1.00\text{--}2.00}$ & $8 \to \mathbf{2.00}$              & 9/9 & 27/27 \\
KGS $\lambda=4$ ($0.03$)   & $3 \to \mathbf{1.00}$           & $2\text{--}3 \to \mathbf{1.00}$               & $3 \to \mathbf{1.00\text{--}2.00}$ & 8/8 & 24/24 \\
KG--Dirac ($2^{-5}$)       & $4\text{--}5 \to \mathbf{1.00\text{--}1.33}$ & $4 \to \mathbf{1.67\text{--}2.00}$ & $4 \to \mathbf{2.00}$              & 8/8 & 24/24 \\
\midrule
\textbf{Total (41 cases)}  & \textbf{15/15 win} & \textbf{11/11 win} & \textbf{15/15 win} & \textbf{41/41} & \textbf{123/123 (100\%)} \\
\bottomrule
\end{tabular*}}
\end{table}

\subsubsection*{Computational scaling}
\begin{figure}[htbp]
  \centering
  \includegraphics[width=\textwidth]{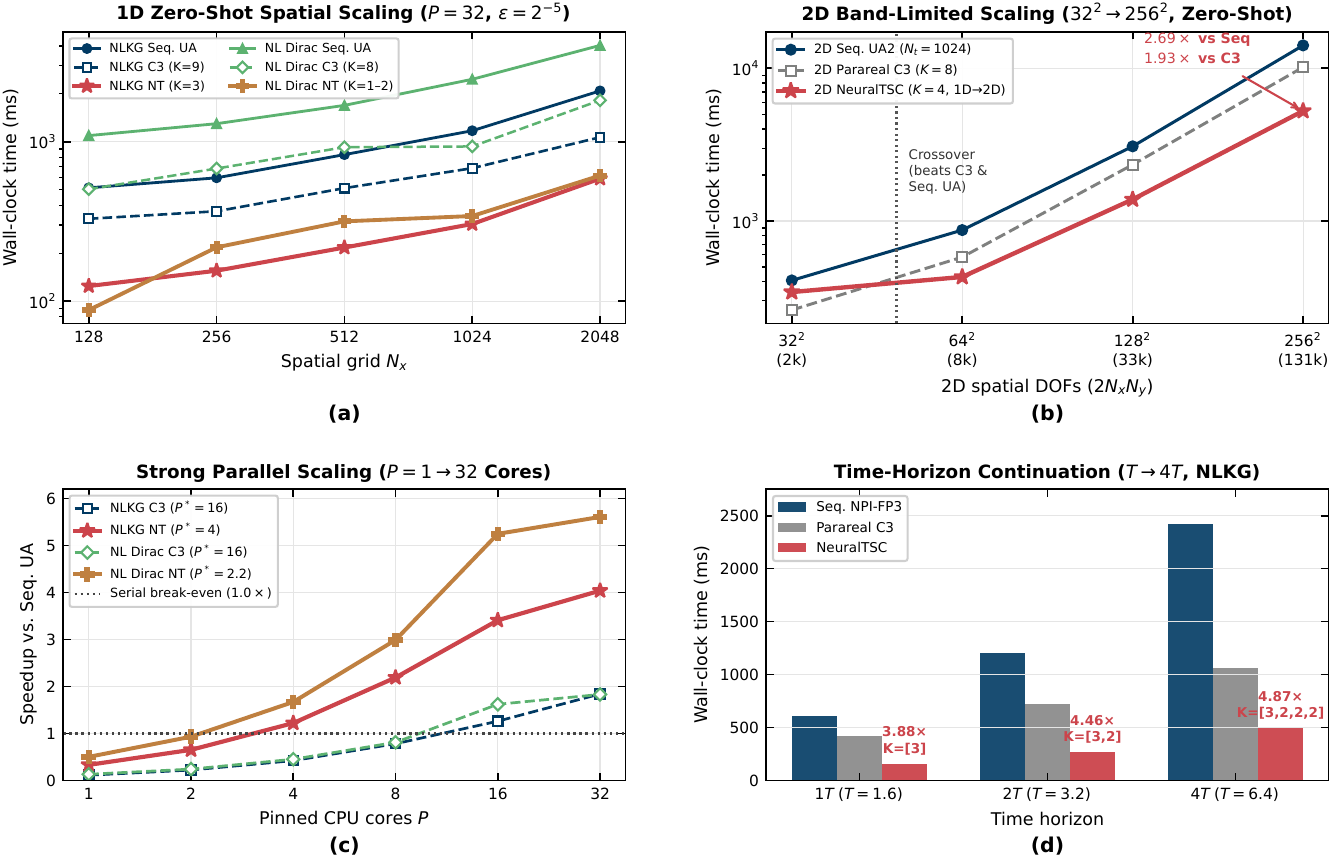}
  \caption{Pinned wall-clock scaling of NeuralTSC: (a) 1D zero-shot
  resolution scaling ($N_x=128\to2048$); (b) 2D zero-shot band-limited
  scaling ($32^2\to256^2$), crossover past $64^2$; (c) parallel scaling
  on $P=1\to32$ cores; (d) sequential window continuation from $1T$ to
  $4T$ on cubic NLKG.}
  \label{fig:p0_scaling_crossover}
\end{figure}

\Cref{fig:p0_scaling_crossover} shows when fewer sweeps translate
into shorter runtimes. With 32 pinned CPU cores, increasing $N_x$
from 128 to 2048 leaves the one-dimensional cycle count nearly
unchanged. NLKG requires three cycles and nonlinear Dirac one or two.

In two dimensions, we apply the network trained in one dimension
to a fixed $32^2$ block of low frequencies. Refining the grid
increases the cost of fine propagation without increasing the
number of modes processed by the network. C3 is slightly faster
on the smallest grid, but NeuralTSC is faster than both C3 and
sequential UA2 from $64^2$ onward. On the $256^2$ grid, the
correction halves the number of sweeps relative to C3 and nearly
halves the runtime.

Reducing the number of sweeps also lowers the number of cores
needed to outperform sequential integration. For NLKG, the
break-even point falls from about 16 cores for C3 to four for
NeuralTSC. The benefit persists over longer intervals. At
$\varepsilon=2^{-5}$, the frozen NLKG model needs three cycles
in the first window and two in each subsequent window. The
speedup over sequential NPI-FP3 increases from $3.88\times$ at
$T$ to $4.87\times$ at $4T$.

\FloatBarrier

\section{Conclusion}\label{sec:conclusion}
In this paper, we proposed NeuralTSC, a hybrid Schur-residual
preconditioner for parallel-in-time integration of multiscale
dispersive wave equations spanning the relativistic-to-nonrelativistic
regime. By delegating fast temporal carriers and commuting unitary
dynamics to numerical propagation while using a neural operator to
compensate slowly varying phase, envelope, and commutator defects in
demodulated coordinates---either between sweeps or directly within the
coarse propagator---NeuralTSC preserves the fine discrete fixed point
and exploits the complementary strengths of both approaches. We derived
the exact singular spectrum of the causal unitary Schur operator to
explain residual--error decoupling and established sufficient
local-contraction conditions for a residual-factorized reduced inverse.
Numerical experiments across five wave equations demonstrated improved
computational efficiency over classical splitting methods, sequential
uniformly accurate integrators, and classical Parareal in stiff
oscillatory regimes, together with robust generalization to
out-of-distribution data, varying spatial resolutions, and higher
dimensions. Future work will extend this framework to parameter-uniform
acceleration over long time horizons, broader nonlinear wave systems,
and distributed implementations.

\textbf{Code and data availability.}
The code and data are available at
\url{https://github.com/liangzhangyong/NeuralTSC.git}.

\begingroup
\linespread{0.96}\selectfont

\endgroup

\clearpage
\def\siamprelabel{SM}
\setcounter{page}{1}
\renewcommand{\thepage}{\siamprelabel\arabic{page}}
\setcounter{equation}{0}
\setcounter{figure}{0}
\setcounter{table}{0}
\appendix
\markboth{APPENDIX}{APPENDIX}
\newcommand{\NTSCsuppcite}[1]{\cite{#1}}
\section{Preliminaries}\label{sm:sec:preliminary_derivations}

\subsection{Residual correction in HINTS}\label{subsec:hints_prelim}

For the linear problem
\begin{equation}\label{eq:hints_pde}
\mathcal L_x(u;a)=f,\qquad x\in\Omega,
\end{equation}
let $a$ denote the coefficient field. With suitable boundary conditions,
discretization on a spatial grid $\Omega^h$ gives
\begin{equation}\label{eq:hints_linear_system}
A^h u^h=f^h.
\end{equation}
Given the iterate $v_\ell^h$ at iteration $\ell$, the residual, correction
equation, and update are
\begin{align}
r_\ell^h &= f^h-A^h v_\ell^h, \label{eq:hints_residual}\\
A^h\delta v_\ell^h &= r_\ell^h, \label{eq:hints_correction_equation}\\
v_{\ell+1}^h &= v_\ell^h+\delta v_\ell^h. \label{eq:hints_update}
\end{align}
HINTS~\NTSCsuppcite{zhang2022hybrid} approximates the correction using either
a numerical relaxation step or a trained neural operator. Damped Jacobi and DeepONet give
\begin{align}
\delta v_{\ell,\mathrm{rel}}^h
&=\omega_J(D^h)^{-1}r_\ell^h, \label{eq:hints_jacobi}\\
\delta v_{\ell,\theta}^h
&=\mathcal G_\theta(a,r_\ell)\big|_{\Omega^h}, \label{eq:hints_deeponet}
\end{align}
where $D^h$ is the diagonal of $A^h$, $\omega_J$ is the Jacobi damping
parameter, and $r_\ell$ is the function representation of $r_\ell^h$.
Periodic neural corrections give
\begin{equation}\label{eq:hints_iteration}
\delta v_\ell^h=
\begin{cases}
\delta v_{\ell,\theta}^h, & \ell\equiv 0\pmod{n_r},\\
\delta v_{\ell,\mathrm{rel}}^h, & \text{otherwise},
\end{cases}
\end{equation}
followed by \eqref{eq:hints_update}, where $n_r$ is the positive integer
spacing between neural updates. Relaxation and the learned map can reduce
different spatial error modes. NeuralTSC corrects complementary modes
without alternating updates.

\subsection{Uniformly accurate MTI for the Klein--Gordon equation}\label{subsec:mti_prelim}

Applying the multiscale decomposition (MDF) to the Klein--Gordon equation gives
\begin{equation}\label{eq:mdf_system_prelim}
\left\{
\begin{aligned}
&\varepsilon^2 \partial_{ss} z_\pm^n
\pm 2i \partial_s z_\pm^n
-\Delta z_\pm^n
+ f_\pm(z_+^n,z_-^n)=0,\\[1mm]
&\varepsilon^2 \partial_{ss} r^n
-\Delta r^n
+\frac{1}{\varepsilon^2} r^n
+ f_r(z_+^n,z_-^n,r^n;s)=0 .
\end{aligned}
\right.
\end{equation}
The nonlinear terms $f_\pm$ capture the resonant contributions of the two leading phases; $f_r$ collects the remaining non-resonant terms and remainder.

The initial data for the MDF system are chosen to match the physical solution at $t=t_n$ and to be well-prepared for the asymptotic regime. If
\begin{equation}\label{eq:local_initial_prelim}
u(x,t_n)=\phi_1^n(x),\qquad \partial_t u(x,t_n)=\frac{1}{\varepsilon^2}\phi_2^n(x),
\end{equation}
the leading envelopes are initialized by
\begin{equation}\label{eq:mti_initial_z}
z_+^n(x,0)=\frac{1}{2}\left(\phi_1^n(x)-i\phi_2^n(x)\right),\qquad
z_-^n(x,0)=\frac{1}{2}\left(\phi_1^n(x)+i\phi_2^n(x)\right).
\end{equation}
The time derivatives $\partial_s z_\pm^n(x,0)$ are obtained from the leading order envelope equations, and the remainder is initialized by
\begin{equation}\label{eq:mti_initial_r}
r^n(x,0)=0,\qquad
\partial_s r^n(x,0)=-\partial_s z_+^n(x,0)-\partial_s z_-^n(x,0).
\end{equation}
After advancing the MDF system from $s=0$ to $s=\tau$, the physical solution is reconstructed by restoring the oscillatory phases:
\begin{equation}\label{eq:mti_reconstruction_u}
u(x,t_{n+1})=e^{i\tau/\varepsilon^2}z_+^n(x,\tau)+e^{-i\tau/\varepsilon^2}z_-^n(x,\tau)+r^n(x,\tau).
\end{equation}
The time derivative is reconstructed through
\begin{equation}\label{eq:mti_reconstruction_ut}
\begin{aligned}
\partial_t u(x,t_{n+1})
=\frac{1}{\varepsilon^2}\bigg[
&e^{i\tau/\varepsilon^2}\left(\varepsilon^2\partial_s z_+^n(x,\tau)+i z_+^n(x,\tau)\right)\\
&+e^{-i\tau/\varepsilon^2}\left(\varepsilon^2\partial_s z_-^n(x,\tau)-i z_-^n(x,\tau)\right)
+\varepsilon^2 \partial_s r^n(x,\tau)\bigg].
\end{aligned}
\end{equation}

\subsection{From HINTS and MTI to NeuralTSC}\label{subsec:bridge_prelim}

The MDF parameters separate the analytically resolved carriers from the
slow envelopes. To distinguish discretization from iteration, let
$\Phi_\tau^\varepsilon$ be the exact temporal flow of the spatially
discretized problem, and let $\Psi_\tau^\varepsilon$ be the fine MTI
step in the same physical variables. The difference defines the ideal
one-step discretization defect,
\begin{equation}\label{eq:ideal_time_defect_prelim}
\mathcal D_\tau^\varepsilon
=\Phi_\tau^\varepsilon-\Psi_\tau^\varepsilon.
\end{equation}
The ideal defect is unavailable online, so NeuralTSC uses the computable
C-point Schur residual defined in the main article's Schur-system
subsection as the counterpart of the linear residual
\eqref{eq:hints_residual}. After demodulation, the network uses that residual
to correct selected phase-characteristic errors. The numerical sweep
acts on the corrected iterate in the residual-correction variant. The main article
defines this solver and distinguishes its update from the causal additive variant.

\begin{table}[tbp]
\centering
\caption{Notation for the time grid, interface corrections, and convergence criteria.}
\label{sm:tab:notation}
\small
\begin{tabular}{@{}lp{0.67\linewidth}@{}}
\toprule
Symbol & Meaning\\
\midrule
$h_x,\ \tau$ & Spatial mesh width and fine time step ($h=\tau$).\\
$m,\ H=m\tau$ & Fine steps per block and block duration.\\
$F_\varepsilon,\ G_\varepsilon$ & Fine and coarse propagators over one block.\\
$Z^{(k)},\ U^{(k)}$ & Swept and corrected fine-grid trajectories in the residual-correction solver.\\
$C^{(k)}$ & Interface restriction of $Z^{(k)}$ in the residual-correction update.\\
$\mathcal S_{\varepsilon,m}(C)_{j-1},\ r_j(C)$ & $r_j(C)=C_j-F_\varepsilon(C_{j-1})=-\mathcal S_{\varepsilon,m}(C)_{j-1}$.\\
$\omega,\ \nu$ & Physical and demodulated temporal frequencies.\\
$P,\ Q=I-P$ & Retained/complementary projectors in the given parameters.\\
$K_{\rm disc}$ & First cycle meeting the step-halving tolerance.\\
$k^*$ & First cycle meeting the block-boundary error criterion.\\
\bottomrule
\end{tabular}
\end{table}

\section{Analysis of the interface iteration}
The main article defines the residual-correction update and gives a local
convergence theorem for a residual-factorized realization. We first
bound the change in the unitary Schur spectrum under perturbations of
the fine block maps. We also analyze the additive variants separately.

\subsection{Perturbation of the Schur Jacobian}
Keep $C_0$ fixed and stack the forward residuals in increasing order.
As in the main article, $\mathcal J_U$ has diagonal $-I$ and
subdiagonal $U_j$. Thus $J_0=-\mathcal J_U$ models the derivative
$J_r=Dr(C^\star)$ of $r_j=-\mathcal S_{\varepsilon,m}(C)_{j-1}$.
Both $J_0$ and $J_r$ have diagonal $I$; their $(j+1,j)$ blocks are
$-U_j$ and $-A_j$, where $A_j=DF_\varepsilon(C_j^\star)$.

\begin{proposition}[Persistence under nonlinear modulation]
\label{sm:prop:analysis_nonlinear_perturbation}
For $N_c\ge2$ and $1\le j<N_c$, the first line implies the second:
\begin{gather}
  A_j=U_j+R_j,
  \qquad U_j^\ast U_j=I,
  \qquad \max_j\|R_j\|_2\le\delta,
  \label{sm:eq:analysis_unitary_perturbation}\\
  \|J_r-J_0\|_2=\|J_r+\mathcal J_U\|_2\le\delta,\qquad
  |\sigma_i(J_r)-\sigma_i(J_0)|\le\delta.
  \label{sm:eq:analysis_singular_perturbation}
\end{gather}
For $N_c=1$ both matrices equal $I$ and the differences vanish.
The singular values are sorted and counted with multiplicity. For
complex-linear tangents there are $dN_c$ values. For a real-linear
tangent on complex channels, use real parameters: there are $2dN_c$
values and each reference singular value of the unitary model is
counted twice. The bounds are in the corresponding Euclidean norm.
\end{proposition}

\begin{proof}
The perturbation maps $(e_1,\ldots,e_{N_c})$ to
$(0,-R_1e_1,\ldots,-R_{N_c-1}e_{N_c-1})$. Summing the squared block norms
bounds its norm by $\delta$. The singular-value perturbation inequality
gives the second bound. This is an absolute estimate. For example,
$\delta\le c\,\sigma_{\min}(\mathcal J_U)$ with $0\le c<1$ guarantees
two-sided comparability of the smallest singular values. Singular-subspace
control requires additional information.
\end{proof}

\subsection{Causal additive preconditioning}\label{subsec:causal_additive}
The fixed-parameter additive solver computes both the sweep and the
correction from the same iterate \(C\). The residual-correction solver
instead evaluates the correction after the sweep.
With \(C_0\) fixed, we index each residual by its right endpoint:
\(r_j(C)=C_j-F_\varepsilon(C_{j-1})=-\mathcal S_{\varepsilon,m}(C)_{j-1}\)
for \(1\le j\le N_c\). The additive update is
\begin{equation}\label{eq:additive-update}
\mathcal T_{\rm add}(C)=\mathcal T_G(C)-\mathcal B(C,r(C))\,r(C).
\end{equation}
Two reduced recurrences propagate the same residual.
Set \(b_j=U^*S_\varepsilon r_j\), where \(S_\varepsilon\) is an invertible,
time-independent channel scaling and \(U\) has orthonormal columns in
the scaled coordinates. At \(C_{j-1}\), \(A_{j-1}^F\) adds a learned
tangent increment to the reduced linear propagator.
Its coarse counterpart is \(A_{j-1}^G\). Starting from \(z_0=s_0=0\), we compute
\begin{equation}\label{eq:additive-twin-recurrences}
 z_j=A_{j-1}^{F}z_{j-1}+b_j,\qquad
 s_j=A_{j-1}^{G}s_{j-1}+b_j,\qquad
 (\mathcal B(C)r)_j=S_\varepsilon^{-1}U(z_j-s_j).
\end{equation}
The current input \(b_j\) cancels in \(z_j-s_j\). Thus only earlier
inputs contribute to the correction at \(j\), and \(z_1=s_1=b_1\).
This cancellation need not hold for the full-inverse ablation.
The correction vanishes at zero residual even if \(\mathcal B\) depends
on the residual and the correction is not homogeneous.
We compare the learned increment with a fitted linear map \(D_0\) held fixed.

In several dimensions, the block-local variant corrects each step
within the sweep. It uses the change \(\xi_j=C_j^+-C_j\) at node \(j\)
to update the next node:
\begin{align}
 C_{j+1}^{+}={}&G_H(C_j^{+})+F_\varepsilon(C_j)-G_H(C_j)\nonumber\\
 &+\beta W\Delta F_\theta(C_j)W^{*}\xi_j ,
 \label{eq:main_block_local_update}
\end{align}
Here \(G_H\) is the free coarse map over \(H\). The basis \(W\) restricts
the learned map \(\Delta F_\theta\) to the retained spatial modes,
and \(\beta\) fixes the correction weight.

Assume \(G_H\) and \(F_\varepsilon\) are differentiable at each root node.
Since \(\xi_j=0\) there, continuity of \(\Delta F_\theta\) suffices
for linearization. Let \(\mathbb A,\mathbb F,\mathbb K\) be the strictly
lower shifts with blocks \(DG_H(C_j^\star)\), \(DF_\varepsilon(C_j^\star)\),
and \(\beta W\Delta F_\theta(C_j^\star)W^*\), respectively.
The linearized error propagator is
\begin{equation}\label{eq:additive-nd-jacobian}
 E_K=(I-\mathbb A-\mathbb K)^{-1}(\mathbb F-\mathbb A-\mathbb K),
\end{equation}
where nilpotence of \(\mathbb A+\mathbb K\) guarantees invertibility.

An exact prefix consists of consecutive fine solution values starting
at \(C_0\).

\begin{proposition}[Preservation of the exact prefix]\label{prop:additive-prefix}
Suppose each Parareal sweep extends any incomplete exact prefix by one
node. Assume the correction vanishes at the first node and at any node
where all earlier residuals vanish. Then \eqref{eq:additive-update}
fixes the fine solution \(C^\star\) and recovers it in at most \(N_c\)
sweeps in exact arithmetic, provided all iterates are defined.
\end{proposition}
\begin{proof}
On the exact prefix, the two coarse evaluations cancel, so the fine
propagator supplies the next exact value. All residuals on the original
prefix vanish. Hence the correction preserves the extended prefix.
Induction from \(C_0\) proves the bound. Once all nodes are exact,
neither the sweep nor the correction changes them.
\end{proof}

Errors beyond the prefix can grow before they vanish. To test for
contraction, let \(P\) project orthogonally onto the corrected subspace
and set \(Q=I-P\). For the fixed-parameter solver, \(P=UU^*\) in
coordinates scaled by \(S_\varepsilon\).

\begin{proposition}[Local contraction of the additive update]
\label{prop:additive-blocks}
Assume \(r\) is differentiable at \(C^\star\) and the sweep and correction
are continuously differentiable nearby. Suppose \(\mathcal B\) is continuous
at \((C^\star,0)\) and \(B_\star=\mathcal B(C^\star,0)\) satisfies \(QB_\star=0\).
The additive Jacobian is
\[
 E_A=E_G-B_\star J_r,\qquad
 E_G=D\mathcal T_G(C^\star),\quad J_r=Dr(C^\star).
\]
Let \(M\) collect the spectral norms of its blocks:
\[
 M=\begin{pmatrix}
 \|PE_AP\|_2 & \|PE_AQ\|_2\\
 \|QE_GP\|_2 & \|QE_GQ\|_2
 \end{pmatrix}
 =\begin{pmatrix}a&b\\c&d\end{pmatrix}.
\]
The update contracts locally in a weighted block maximum norm if
\(\rho(M)<1\), or equivalently if \(a<1\), \(d<1\), and \(bc<(1-a)(1-d)\).
\end{proposition}
\begin{proof}
Since \(r(C^\star)=0\), the first-order correction for a perturbation
\(e\) is \(B_\star J_re\). Subtracting it gives \(E_A\), with
\(QE_A=QE_G\). The scalar test follows from the quadratic formula
for the eigenvalues of \(M\).

Choose \(\rho(M)<q<1\). The Neumann series gives positive weights
\(w=(I-M/q)^{-1}(1,1)^{\mathsf T}\) with \(Mw\le qw\).
The block triangle inequality then gives
\[
 \|E_Ae\|_w\le q\|e\|_w,\qquad
 \|e\|_w=\max\{\|Pe\|_2/w_1,\|Qe\|_2/w_2\}.
\]
Continuity of the derivative gives contraction on a small invariant
ball about \(C^\star\).
\end{proof}

For the sweep error \(e=\mathcal T_G(C)-C^\star\), a single correction
cannot change \(Qe\). By orthogonality, the optimal offline target is
\(-Pe\), leaving error \(\|Qe\|_2\). This measures error relative to the
fine solution. Against an independent reference, the discretization
error remains after convergence, and early stopping may leave a larger
iteration error.

\subsection{Auxiliary derivations for the additive variants}
\label{sm:sec:sm_additive_details}
Let $C^\star$ be the fine trajectory, $r_j(C)=C_j-F_\varepsilon(C_{j-1})$,
$J_r=Dr(C^\star)$, and $E_G=D\mathcal T_G(C^\star)$. For scalar block
multipliers $f$ (fine) and $g$ (coarse) with backward shift $\mathsf L$
and zero initial perturbation, Parareal gives
$(I-g\mathsf L)e^+=(f-g)\mathsf L e$, so
\[
J_r=I-f\mathsf L,\qquad
E_G=(I-g\mathsf L)^{-1}(f-g)\mathsf L=I-(I-g\mathsf L)^{-1}J_r.
\]
Hence $E_G=0$ when $f=g$ even for unit-modulus $f$. The full inverse
difference is $J_r^{-1}-(I-g\mathsf L)^{-1}$, while restricting
corrections to $\operatorname{range}(P)$ targets $B_\star J_r\approx PE_G$.

For real cubic Klein--Gordon with
$u_0=e^{it/\varepsilon^2}z+e^{-it/\varepsilon^2}\bar z$, the cubic term
produces $3\lambda|z|^2z$ at the fundamental carrier and $\lambda z^3$
at the third harmonic. The leading positive envelope formally solves
$2iz_t-\Delta z+3\lambda|z|^2z=0$, and the nonresonant third-harmonic
response is
\[
\frac{\lambda\varepsilon^2}{8}
\left(e^{3it/\varepsilon^2}z^3+e^{-3it/\varepsilon^2}\bar z^{\,3}\right),
\]
alongside the demodulated dispersion offset
$|k|^2/(\sqrt{1+\varepsilon^2|k|^2}+1)$ at wavenumber $k$. (These
formal expressions are heuristic, not integrator error bounds.)

In the multidimensional block-local variant with free propagation $G_s$,
retained basis $W$, and channel maps $M_{\theta,s}$, the stage
contributions to $\Delta F_\theta(C_j)$ are
\[
 L_{H-s}W^*M_{\theta,s}(G_s(C_j))WL_s,\qquad
 L_s=W^*G_sW,\qquad s=0,H/2,H,
\]
approximating the Duhamel tangent identity
\[
 D\varphi_H(u)-G_H
 =\int_0^H G_{H-s}D\mathcal N(\varphi_s(u))D\varphi_s(u)\,ds
\]
for $\dot u=Lu+\mathcal N(u)$ by replacing the exact flow and tangent
with free propagation at Simpson nodes (without fixed Simpson weights,
trained on finite differences of $F_\varepsilon-G_H$). By induction from
$\xi_0=0$, an exact prefix $C_0,\dots,C_j$ implies $C_j^+=C_j$ and an
exact next fine endpoint. Letting $A_j=DG_H(C_j^\star)$,
$F'_j=DF_\varepsilon(C_j^\star)$, and
$K_j=\beta W\Delta F_\theta(C_j^\star)W^*$, differentiating at the root
($\xi_j=0$) gives
$e_{j+1}^+=(A_j+K_j)e_j^++(F'_j-A_j-K_j)e_j$, or in shift form with
$P_K=I-\mathbb A-\mathbb K$, $P_G=I-\mathbb A$, and $J_r=I-\mathbb F$,
\begin{equation}\label{sm:eq:sm_additive_nd_jacobian}
E_K=I-P_K^{-1}J_r=E_G-(P_K^{-1}-P_G^{-1})J_r.
\end{equation}
Here $P_K^{-1}-P_G^{-1}$ need not remain inside the retained space once
subsequent coarse sweeps mix modes. The first-sweep stage diagnostic on a
spatial projector $\Pi$ is
\[
 R_\Pi=
 \left(\frac{\sum_j\|\Pi e_{j+1}^+\|_2^2}
 {\sum_j\|\Pi e_{j+1}^-\|_2^2+10^{-30}}\right)^{1/2}
 \qquad (j\ge1),
\]
measured immediately before and after the local correction; for
$\Pi=I-WW^*$ it verifies support invariance rather than full-sweep
contraction.

\section{Additional numerical results}
\subsection{Choice of the neural representation}
\begin{figure}[tbhp]
\centering
\includegraphics[width=\linewidth]{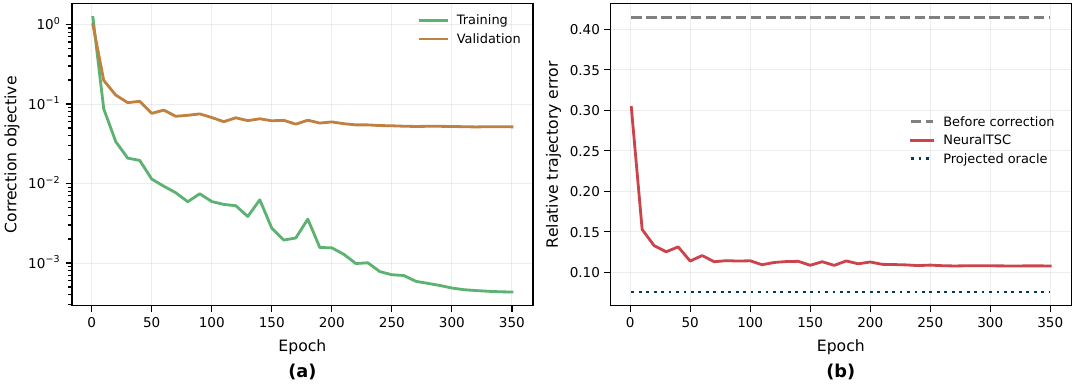}
\caption{1D NLKG: (a)~training and validation losses; (b)~validation trajectory errors.}
\label{sm:fig:num_training}
\end{figure}

With the Schur features and data split fixed, the spectral trunk
more than halves the single-shot relative error, from $1.92\times10^{-1}$
to $8.98\times10^{-2}$. This places it between the projected oracle
at $7.56\times10^{-2}$ and the earlier FNO at $1.08\times10^{-1}$.
To select a checkpoint, we measure how the correction performs over
the full validation trajectory, as shown in \cref{sm:fig:num_training}.

We test whether the gain on the validation grid persists when
both the initial condition and the oscillation frequency change.
The validation grid uses nine values of $\varepsilon$ at $m=8$
and $16$. On the eight unseen values, the mean cycle count for
DeepONet--Schur remains unchanged while that for C3 increases.

Continuing across windows to $T=10.24$ reveals a dependence on
the oscillation regime. At $\varepsilon=1$ both methods keep the
global trajectory error below $10^{-5}$. At $\varepsilon=0.4$
and $0.1$ the correction reduces the error by roughly an order
of magnitude.

\subsection{Convergence of the NLKG iteration}
\begin{figure*}[tbhp]
\centering
\includegraphics[width=\textwidth]{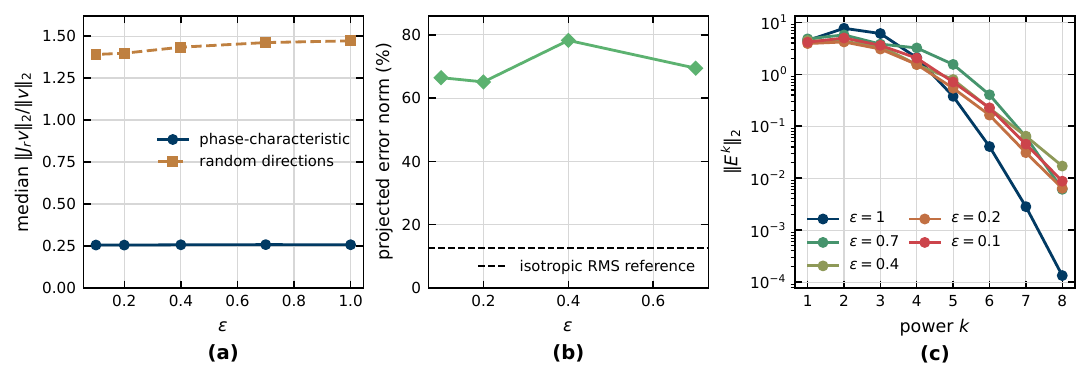}
\caption{C-point residual Jacobian: (a)~directional gain; (b)~localization; (c)~nonnormal growth.}
\label{sm:fig:num_jacobian_audit}
\end{figure*}

We extract the trailing directions from the preconditioned matrix
and measure their gains with the raw Schur Jacobian in
\cref{sm:fig:num_jacobian_audit}. Panel~(b) uses the root-mean-square
share of the norm as its isotropic reference. This reference was
unavailable at $\varepsilon=1$.

NeuralTSC has the lowest mean cycle count in
\cref{sm:tab:num_specialized_baselines}, but C4 reaches the fine
trajectory first in eight cases. The last column compares each
method with NeuralTSC. For a missed tolerance we count the full
recorded history, and a run is finite only if every cycle is finite.

To test sensitivity to the coupling strength, we compare the frozen
model with the earlier of the C3 and C4 crossings of the same tolerance
in \cref{sm:tab:num_lambda_continuation}.

\begin{table}[tbhp]
\centering
\caption{Cycle counts and finite runs for analytic and learned methods in 18 constant-coefficient cases.}
\label{sm:tab:num_specialized_baselines}
\footnotesize
\begin{tabular}{lccc}
\toprule
Arm & Mean terminal-coded cycle & Finite & W/T/L vs \textbf{NeuralTSC} \\
\midrule
C3 exact linear & 6.11 & 12/18 & 0/0/18 \\
C4 exponential & 3.67 & 15/18 & 8/2/8 \\
C5 averaged phase & 4.89 & 11/18 & 6/2/10 \\
C3+\textbf{NeuralTSC} & 3.39 & 18/18 & 0/18/0 \\
\bottomrule
\end{tabular}
\end{table}

\begin{table}[tbhp]
\centering
\caption{Cycle and fine-step comparisons for the frozen 1D NLKG model across coupling strengths.}
\label{sm:tab:num_lambda_continuation}
{\footnotesize
\begin{tabular}{cccc}
\toprule
$\lambda$ & W/T/L vs.\ C3 & W/T/L vs.\ stronger control & Fewer fine steps vs.\ stronger control \\
\midrule
1  & 11/21/0 & 0/12/20  & 0/32 \\
3  & 20/12/0 & 0/8/24   & 0/32 \\
5  & 30/2/0  & 0/16/16  & 0/32 \\
7  & 32/0/0  & 4/11/17  & 0/32 \\
9  & 32/0/0  & 12/4/16  & 4/32 \\
11 & 32/0/0  & 12/4/16  & 8/32 \\
\midrule
All & 157/35/0 & 28/55/109 & 12/192 \\
\bottomrule
\end{tabular}}
\end{table}

The correction reduces the characteristic error more than the total
error at every block size in \cref{sm:tab:num_2d_by_blocking}.
The longest blocks yield smaller savings in both cycles and time,
although the cases and seeds also vary with block size.
We include the correction in the online cost and reuse the fine
endpoints from the sweep. The bootstrap resamples both seeds and
physical cases.

\begin{table*}[tbhp]
\centering
\caption{Cycle and time savings, contraction, and correction factors by block size across four 2D seeds.}
\label{sm:tab:num_2d_by_blocking}
\footnotesize
\resizebox{\textwidth}{!}{%
\begin{tabular}{ccccccccc}
\toprule
$m$ & pairs & W/T/L & $\overline{\Delta K}_{\rm disc}$ & $\overline{\Delta t}_{\rm disc}$ (s) & $\overline{q_e^{\rm N}/q_e^{\rm C3}}$ & $\overline{q_r^{\rm N}/q_r^{\rm C3}}$ & $\overline{f_{\rm char}}$ & $\overline{f_{\rm total}}$ \\
\midrule
4 & 20 & 18/2/0 & $1.35$ & $0.48$ & $0.90$ & $0.90$ & $0.64$ & $0.72$ \\
8 & 20 & 19/1/0 & $1.30$ & $0.44$ & $0.78$ & $0.80$ & $0.65$ & $0.72$ \\
16 & 16 & 9/7/0 & $0.75$ & $0.11$ & $0.81$ & $0.78$ & $0.68$ & $0.74$ \\
pooled & 56 & 46/10/0 & $1.16$ & $0.36$ & $0.83$ & $0.83$ & $0.66$ & $0.73$ \\
\bottomrule
\end{tabular}}
\end{table*}

\subsection{Hybrid preconditioning in three dimensions}
The 3D hybrid modal-complement solver uses the learned mask $P_h$ and complementary projector $Q_h=I-P_h$.
Let $L_{\varepsilon,m}$ be the exact-linear Schur map in right-endpoint
sign convention with the initial correction fixed. Write $V^{(k)}$ for the corrected interfaces and $C^{(k+1)}$ for the swept interfaces. The first three
correction cycles use
\begin{equation}\label{sm:eq:method_r4d_complement}
 C^{(k+1)}=\mathcal T_G(V^{(k)}),\qquad
 V^{(k+1)}=C^{(k+1)}+P_h\delta C_\theta^{(k+1)}
 -Q_hL_{\varepsilon,m}^{-1}r(C^{(k+1)}).
\end{equation}
We evaluate $\delta C_\theta^{(k+1)}$ on the swept state. The minus
sign follows from $r=-\mathcal S_{\varepsilon,m}$ after stacking.
Since the update acts after the sweep, the prefix argument for the
old-state additive recurrence in \cref{prop:additive-prefix} does
not apply directly.

The learned and analytic corrections act on disjoint spatial modes.
Combining them lowers the mean cycle count relative to either
correction alone in \cref{sm:tab:num_3d_component_ablation}.
All four methods use blind variant~4, the same seed and fine target,
and a budget of six cycles. We resample parameter clusters to form
the intervals.

\begin{table}[tbhp]
\caption{Cycle savings for learned and analytic corrections in 3D at fixed initial data, with intervals.}
\label{sm:tab:num_3d_component_ablation}
\centering
\footnotesize
\begin{tabular}{lccc}
\toprule
Arm & Mean $K_{\rm disc}$ & Mean saving [95\% CI] & W/T/L \\
\midrule
C3 & 3.00 & 0 & 0/24/0 \\
Learned only & 2.46 & $0.54\ [0.33,0.71]$ & 13/11/0 \\
Analytic complement only & 2.83 & $0.17\ [0.04,0.29]$ & 4/20/0 \\
Hybrid & 1.83 & $1.17\ [1.04,1.29]$ & 24/0/0 \\
\bottomrule
\end{tabular}
\end{table}

\begin{figure*}[tbhp]
\centering
\includegraphics[width=\textwidth]{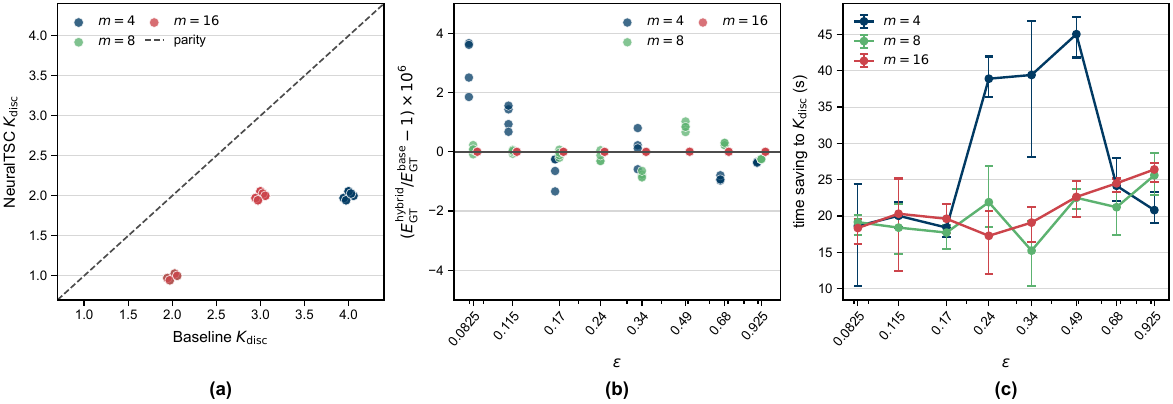}
\caption{3D hybrid modal-complement solver: (a)~cycles to tolerance; (b)~independent-reference error ratio; (c)~exploratory timing.}
\label{sm:fig:num_3d_results}
\end{figure*}

For variant~7 the hybrid solver reaches tolerance earlier in all
96 comparisons. The confidence interval for the final error ratio
includes unity, so the evidence points to faster convergence with
little change in terminal accuracy. We use fourth-order Yoshida
splitting~\NTSCsuppcite{yoshida1990} as an independent reference and
check spatial refinement at representative settings. The timings in
\cref{sm:fig:num_3d_results} come from single runs.

\subsection{Spectral properties of the additive correction}
For each of the 212 finite pairs in \cref{sm:tab:allseed-stage-mechanism},
we divide the error in each band after a stage by its value before
that stage. The product of the two stage medians need not equal the
median ratio over a full cycle. The sweep attenuates both spatial bands
almost equally, whereas the correction leaves the high spatial band
unchanged by construction and reduces the median error ratio below one
in both temporal bands after demodulation.

\subsection{Convergence for other wave equations}
We train a separate map for each of the four 1D equations and
compare it with the specified coarse map using a common sequential
MTI-FP target. The cycle outcomes are summarized in
\cref{sm:tab:compact-other-1d}. The linear Dirac test evaluates
fixed-parameter generalization, whereas the nonlinear Dirac test uses
a disjoint parameter grid.

\begin{table}[tbp]
\centering
\begin{minipage}[t]{0.49\linewidth}
\vspace{0pt}
\centering
\caption{Median spatial and temporal band-error ratios.}
\label{sm:tab:allseed-stage-mechanism}
{\scriptsize\setlength{\tabcolsep}{3pt}
\begin{tabular*}{\linewidth}{@{\extracolsep{\fill}}lcccc@{}}
\toprule
\multirow{2}{*}{Spectrum} & \multicolumn{2}{c}{Sweep} & \multicolumn{2}{c}{Added correction}\\
& Low & High & Low & High\\
\midrule
Spatial & 0.50 & 0.49 & 0.10 & 1.00\\
Temporal & 0.47 & 0.76 & 0.48 & 0.69\\
\bottomrule
\end{tabular*}}
\end{minipage}\hfill
\begin{minipage}[t]{0.49\linewidth}
\vspace{0pt}
\centering
\caption{Cycle outcomes for four 1D equations.}
\label{sm:tab:compact-other-1d}
{\scriptsize\setlength{\tabcolsep}{3pt}
\begin{tabular*}{\linewidth}{@{\extracolsep{\fill}}lclc@{}}
\toprule
Equation & $N_x$ & Coarse flow & W/T/L\\
\midrule
KGS ($\lambda=4$) & 256 & uncoupled & 9/3/0\\
Linear Dirac & 128 & potential-free & 57/15/0\\
NLDE & 128 & free Dirac & 12/0/0\\
KGD & 64 & uncoupled & 9/3/0\\
\bottomrule
\end{tabular*}}
\end{minipage}
\end{table}

On previously used 2D KGS initial data, extrapolation and the
strongest control reach tolerance in the same cycle. Against two
half MTI steps, extrapolation saves FFTs at the cost of a larger
trajectory error in both cases. \Cref{sm:tab:num_kgs2d_work}
expresses relative errors in units of $10^{-5}$.

\begin{table}[tbhp]
\centering
\caption{Trajectory errors and FFT counts for 2D KGS extrapolation and its control at common first hits.}
\label{sm:tab:num_kgs2d_work}
{\footnotesize\setlength{\tabcolsep}{4pt}
\begin{tabular}{ccclccccc}
\toprule
 & & & & & \multicolumn{2}{c}{Relative trajectory error}
 & \multicolumn{2}{c}{Scalar FFT/IFFT count}\\
\cmidrule(lr){6-7}\cmidrule(lr){8-9}
$\varepsilon$ & $m$ & Variant & Strongest control & $k$ &
 Control & Extrap.\ policy & Control & Extrap.\ policy \\
\midrule
0.24 & 16 & 3 & Two-half MTI    & 1 & $2.53$ & $3.06$ & 3318 & 3138 \\
0.24 & 16 & 4 & Two-half MTI    & 1 & $2.87$ & $3.41$ & 3318 & 3138 \\
0.24 & 32 & 3 & Two-half Strang & 2 & $3.21$ & $3.21$ & 4866 & 4866 \\
0.24 & 32 & 4 & Two-half Strang & 2 & $3.58$ & $3.58$ & 4866 & 4866 \\
0.42 & 16 & 3 & Two-half Strang & 1 & $1.25$ & $1.25$ & 2958 & 2958 \\
0.42 & 16 & 4 & Two-half Strang & 1 & $1.71$ & $1.71$ & 2958 & 2958 \\
0.42 & 32 & 3 & Two-half Strang & 2 & $1.40$ & $1.40$ & 4866 & 4866 \\
0.42 & 32 & 4 & Two-half Strang & 2 & $1.83$ & $1.83$ & 4866 & 4866 \\
\bottomrule
\end{tabular}}
\end{table}

\renewcommand{\topfraction}{0.95}
\renewcommand{\bottomfraction}{0.92}
\renewcommand{\textfraction}{0.04}
\renewcommand{\floatpagefraction}{0.85}
\setcounter{topnumber}{4}
\setcounter{bottomnumber}{3}
\setcounter{totalnumber}{6}
\section{Work--precision comparisons}
With $N_t=512$ and $m=16$, we vary the number of concurrent fine
intervals and time only the fine-interval block. The solution trajectories
are identical across configurations.
\Cref{sm:tab:num_wallclock} reports the speedup of this block
alone.

\begin{table}[tbhp]
\centering
\caption{Fine-block speedup across concurrency levels over one and eight cycles.}
\label{sm:tab:num_wallclock}
{\footnotesize\resizebox{\linewidth}{!}{%
\begin{tabular}{cccccc}
\toprule
Concurrent intervals & One-cycle time (s) & speedup & efficiency & 8-cycle speedup & max.\ trajectory diff. \\
\midrule
1 & 0.59 & 1.00$\times$ & 100\% & 1.00$\times$ & 0.00 \\
2 & 0.39 & 1.50$\times$ & 75\% & 1.36$\times$ & 0.00 \\
4 & 0.23 & 2.60$\times$ & 65\% & 2.20$\times$ & 0.00 \\
8 & 0.15 & 3.79$\times$ & 47\% & 2.67$\times$ & 0.00 \\
\bottomrule
\end{tabular}}}
\end{table}

\subsection{Computational cost for cubic NLKG}\label{sm:subsec:work_precision_full}
For cubic NLKG~\NTSCsuppcite{bao2019jcp}, we compare finite differences
\NTSCsuppcite{bao2012analy,bao2019jcp}, splitting
\NTSCsuppcite{yoshida1990,dong2014time}, and exponential wave integration
\NTSCsuppcite{bao2012analy} with methods that exploit the fast time scale.
Limit integrators approximate the limiting dynamics
\NTSCsuppcite{faou2014asymptotic,bao2019jcp}, whereas multiscale
\NTSCsuppcite{bao2014mti,bao2019jcp,baumstark2018ua}, two-scale
\NTSCsuppcite{chartier2015}, and nested Picard methods
\NTSCsuppcite{cai2022npi} retain the dependence on $\varepsilon$.
To identify which modes warrant correction, we use ten training packets
and 256 NPI-FP3 steps in 32 blocks, as in Section~6.4. After three sweeps,
the slower half of the modes accounts for $0.03\%$ to $42.85\%$ of the
envelope error energy. Weighting decay by residual error energy raises
this share to at least $99.90\%$ for all seven values of $\varepsilon$.

\Cref{sm:tab:work_precision_all18} reports each method's fastest
qualifying grid, on which all four seeds meet both tolerances; reported
times are medians over five runs per seed and over the four seeds.
\Cref{sm:tab:work_precision_partB_breakdown} fixes the grid to separate
the inference cost from the sweeps saved, averaging final errors over
seeds. Bold type marks the shortest time among the uniformly accurate
and parallel solvers and, in the weakly oscillatory regime, the fastest
classical fixed-$\varepsilon$ solver when it is faster overall; daggers
mark grids selected on all seeds, and asterisks mark a C3 run that
missed tolerance after ten cycles.

A shared-memory implementation removes the inter-process communication
overhead of the parallel propagator, so that C3 and NeuralTSC run the
identical fine propagator with identical arithmetic. On this basis
NeuralTSC attains the shortest wall-clock time in every transition and
stiff regime at both tolerances, and, with the relativistic
$G_{\mathrm{split2}}$ base, it also leads the weakly oscillatory regime
at $10^{-6}$. The per-case times and speedups are listed in the tables;
the ideal runtime for $P$ time blocks is
$T_{\mathrm{seq}}\bar K_{\mathrm{NT}}/P$ plus coarse propagation and
inference. In the weakly oscillatory regime, classical serial splitting
remains fastest overall, and a like-for-like implementation of the same
correction still lowers the first-cycle error and the cycle count, but
the neural evaluation per sweep exceeds the time saved. The
preconditioner is therefore deactivated in practice when
$H/\varepsilon^2<1$, retaining classical splitting directly.

\begin{table}[tbp]
\centering
\caption{Cubic NLKG: wall-clock time (ms) to terminal accuracy for serial, parallel, and shared-memory solvers, at the $10^{-4}$ and $10^{-6}$ tolerances across the relativistic and nonrelativistic regimes.}
\label{sm:tab:work_precision_all18}
{\scriptsize\setlength{\tabcolsep}{3pt}\resizebox{\linewidth}{!}{%
\begin{tabular}{llccccccc}
\toprule
 & & \multicolumn{3}{c}{Relativistic ($H/\varepsilon^2<1$)} & \multicolumn{4}{c}{Transition \& nonrelativistic ($H/\varepsilon^2\ge1$)} \\
\cmidrule(lr){3-5}\cmidrule(l){6-9}
Method & Family & $\varepsilon=1$ & $2^{-1}$ & $2^{-2}$ & $2^{-3}$ & $2^{-4}$ & $2^{-5}$ & $2^{-6}$ \\
\midrule
\multicolumn{9}{l}{\emph{Tolerance $10^{-4}$}} \\
LFFD & FDTD & $(6.89\times10^{-3})$ & $(8.66\times10^{-3})$ & $(1.30\times10^{-2})$ & $(1.53\times10^{-2})$ & $(4.21\times10^{-2})$ & $(6.69\times10^{-1})$ & $(4.26\times10^{-1})$ \\
SIFD & FDTD & $(9.62\times10^{-3})$ & $(1.13\times10^{-2})$ & $(1.45\times10^{-2})$ & $(2.40\times10^{-2})$ & $(2.20\times10^{-1})$ & $(3.77\times10^{-1})$ & $(5.57\times10^{-1})$ \\
ECFD & FDTD & $(9.63\times10^{-3})$ & $(1.13\times10^{-2})$ & $(1.45\times10^{-2})$ & $(2.43\times10^{-2})$ & $(2.21\times10^{-1})$ & $(4.54\times10^{-1})$ & $(8.47\times10^{-1})$ \\
Strang TS-FP & TS-FP & 4.83 & 19.63 & 39.62 & 78.66 & 155.77 & 314.36 & 620.50 \\
Yoshida4 & TS-FP & 5.28 & 10.76 & 21.20 & 83.17 & 169.20 & 333.02 & 1324.90 \\
EWI-FP (stab.) & EWI & 11.03 & 20.89 & 81.27 & 323.67 & 1291.06 & 5084.72 & $(7.45\times10^{-4})$ \\
EWI-FP (unstab.) & EWI & 9.63 & 18.03 & 76.56 & 296.07 & 1469.02 & 4862.98 & $(5.42\times10^{-4})$ \\
LI-FP1 & Limit & $(8.26\times10^{-1})$ & $(4.69\times10^{-1})$ & $(1.83\times10^{-1})$ & $(5.38\times10^{-2})$ & $(1.28\times10^{-2})$ & $(3.25\times10^{-3})$ & $(8.31\times10^{-4})$ \\
LI-FP2 & Limit & $(8.28\times10^{-1})$ & $(4.72\times10^{-1})$ & $(1.88\times10^{-1})$ & $(5.98\times10^{-2})$ & $(1.62\times10^{-2})$ & $(4.13\times10^{-3})$ & $(1.04\times10^{-3})$ \\
MTI-FP & MTI (UA1) & 84.36 & 82.03 & 83.86 & 163.50 & 329.14 & $(2.33\times10^{-4})$ & $(1.93\times10^{-4})$ \\
MTI-FP2 & MTI (UA2) & 105.62 & 103.84 & 103.09 & 204.07 & 101.41 & 103.52 & 103.34 \\
BFS-UA1 & BFS (UA1) & $(2.60\times10^{-4})$ & $(1.91\times10^{-4})$ & $(2.00\times10^{-4})$ & $(1.93\times10^{-4})$ & $(1.83\times10^{-4})$ & $(2.09\times10^{-4})$ & $(1.66\times10^{-4})$ \\
BFS-UA2 & BFS (UA2) & 98.85 & 48.63 & 50.06 & 48.87 & 97.05 & 24.97 & 24.71 \\
TSF-FP1 & TSF (UA1) & $(1.20\times10^{-3})$ & $(2.33\times10^{-3})$ & $(1.57\times10^{-3})$ & $(7.36\times10^{-4})$ & $(7.53\times10^{-4})$ & $(7.68\times10^{-4})$ & $(7.72\times10^{-4})$ \\
TSF-FP2 & TSF (UA2) & 441.07 & 908.76 & 875.17 & 438.33 & 223.99 & 222.67 & 224.16 \\
NPI-FP1 & NPI (UA1) & $(2.75\times10^{-4})$ & $(4.52\times10^{-4})$ & $(6.50\times10^{-4})$ & $(7.10\times10^{-4})$ & $(7.49\times10^{-4})$ & $(8.74\times10^{-4})$ & $(9.31\times10^{-4})$ \\
NPI-FP2 & NPI (UA2) & 50.68 & 99.01 & 98.94 & 97.75 & 101.03 & 99.87 & 98.40 \\
NPI-FP3 & NPI (UA3) & 39.95 & 76.39 & 153.91 & 153.53 & 153.42 & 154.89 & 151.54 \\
\cmidrule{1-9}
C3 Parareal & BFS-UA2 & 81.47 & 66.30 & 126.46 & 131.59 & 121.11 & 114.25 & 157.59 \\
C3 Parareal & NPI-FP3 & 98.51 & 149.30 & 154.42 & 151.51 & 141.11 & 155.46 & 151.42 \\
\textbf{NeuralTSC} & BFS-UA2 & 73.05 & 79.94 & 120.07 & 108.11 & 87.47 & 99.63 & 85.54 \\
\textbf{NeuralTSC} & NPI-FP3 & 139.31 & 161.71 & 95.72 & 74.10 & 68.49 & 70.13 & 74.14 \\
C3 Parareal (shm) & BFS-UA2 & 38.26 & 25.19 & 22.54 & 24.96 & 42.86 & 16.78 & 18.62 \\
\textbf{NeuralTSC} (shm) & BFS-UA2 & \textbf{20.84}$^{\dagger}$ & \textbf{19.32}$^{\dagger}$ & 33.50 & \textbf{23.13} & \textbf{25.80} & \textbf{14.15} & \textbf{13.97} \\
\midrule
\multicolumn{9}{l}{\emph{Tolerance $10^{-6}$}} \\
LFFD & FDTD & $(6.89\times10^{-3})$ & $(8.66\times10^{-3})$ & $(1.30\times10^{-2})$ & $(1.53\times10^{-2})$ & $(4.21\times10^{-2})$ & $(6.69\times10^{-1})$ & $(4.26\times10^{-1})$ \\
SIFD & FDTD & $(9.62\times10^{-3})$ & $(1.13\times10^{-2})$ & $(1.45\times10^{-2})$ & $(2.40\times10^{-2})$ & $(2.20\times10^{-1})$ & $(3.77\times10^{-1})$ & $(5.57\times10^{-1})$ \\
ECFD & FDTD & $(9.63\times10^{-3})$ & $(1.13\times10^{-2})$ & $(1.45\times10^{-2})$ & $(2.43\times10^{-2})$ & $(2.21\times10^{-1})$ & $(4.54\times10^{-1})$ & $(8.47\times10^{-1})$ \\
Strang TS-FP & TS-FP & 74.71 & 155.04 & 361.88 & 688.75 & 1231.70 & 2944.04 & 5659.69 \\
Yoshida4 & TS-FP & 10.60 & 41.68 & 84.59 & 167.74 & 671.79 & 1347.53 & 5323.81 \\
EWI-FP (stab.) & EWI & 84.91 & 161.24 & 641.91 & 3156.43 & $(2.90\times10^{-6})$ & $(4.65\times10^{-5})$ & $(7.45\times10^{-4})$ \\
EWI-FP (unstab.) & EWI & 148.48 & 143.50 & 594.54 & 2791.85 & $(2.16\times10^{-6})$ & $(3.39\times10^{-5})$ & $(5.42\times10^{-4})$ \\
LI-FP1 & Limit & $(8.26\times10^{-1})$ & $(4.69\times10^{-1})$ & $(1.83\times10^{-1})$ & $(5.38\times10^{-2})$ & $(1.28\times10^{-2})$ & $(3.25\times10^{-3})$ & $(8.31\times10^{-4})$ \\
LI-FP2 & Limit & $(8.28\times10^{-1})$ & $(4.72\times10^{-1})$ & $(1.88\times10^{-1})$ & $(5.98\times10^{-2})$ & $(1.62\times10^{-2})$ & $(4.13\times10^{-3})$ & $(1.04\times10^{-3})$ \\
MTI-FP & MTI (UA1) & $(4.19\times10^{-6})$ & $(2.48\times10^{-6})$ & $(5.49\times10^{-6})$ & $(1.82\times10^{-5})$ & $(7.15\times10^{-5})$ & $(2.33\times10^{-4})$ & $(1.93\times10^{-4})$ \\
MTI-FP2 & MTI (UA2) & 845.12 & 824.14 & $(1.36\times10^{-6})$ & 1971.18 & 1968.12 & 2089.83 & $(1.02\times10^{-6})$ \\
BFS-UA1 & BFS (UA1) & $(2.60\times10^{-4})$ & $(1.91\times10^{-4})$ & $(2.00\times10^{-4})$ & $(1.93\times10^{-4})$ & $(1.83\times10^{-4})$ & $(2.09\times10^{-4})$ & $(1.66\times10^{-4})$ \\
BFS-UA2 & BFS (UA2) & 797.60 & 780.71 & 395.69 & 388.97 & 387.53 & 774.88 & 199.80 \\
TSF-FP1 & TSF (UA1) & $(1.20\times10^{-3})$ & $(2.33\times10^{-3})$ & $(1.57\times10^{-3})$ & $(7.36\times10^{-4})$ & $(7.53\times10^{-4})$ & $(7.68\times10^{-4})$ & $(7.72\times10^{-4})$ \\
TSF-FP2 & TSF (UA2) & 4169.75 & 7355.29 & $(1.60\times10^{-6})$ & $(2.52\times10^{-6})$ & 7042.34 & 3480.72 & 1731.76 \\
NPI-FP1 & NPI (UA1) & $(2.75\times10^{-4})$ & $(4.52\times10^{-4})$ & $(6.50\times10^{-4})$ & $(7.10\times10^{-4})$ & $(7.49\times10^{-4})$ & $(8.74\times10^{-4})$ & $(9.31\times10^{-4})$ \\
NPI-FP2 & NPI (UA2) & 403.32 & 784.67 & 797.56 & 775.64 & 793.19 & 787.04 & 783.74 \\
NPI-FP3 & NPI (UA3) & 316.97 & 303.83 & 623.99 & 607.69 & 615.91 & 621.63 & 606.41 \\
\cmidrule{1-9}
C3 Parareal & BFS-UA2 & 369.09 & 487.59 & 371.58 & 273.94 & 265.77 & 533.25 & 167.97 \\
C3 Parareal & NPI-FP3 & 188.40 & 223.17 & 203.27 & 391.14 & 474.24 & 425.02 & 243.51 \\
\textbf{NeuralTSC} & BFS-UA2 & $(1.12\times10^{-6})$ & 291.36 & 123.64 & 108.11 & 96.69 & 175.84 & 85.54 \\
\textbf{NeuralTSC} & NPI-FP3 & 148.45 & 161.71 & 222.78 & 178.70 & 154.01 & 151.43 & 146.70 \\
C3 Parareal (shm) & UA2/NPI3$^*$ & 95.89$^*$ & 221.19$^*$ & 185.60 & 163.53 & 140.53 & 229.48$^*$ & 105.43 \\
\textbf{NeuralTSC} (shm) & UA2/NPI3$^*$ & \textbf{48.27}$^{*\dagger}$ & \textbf{47.90}$^{*\dagger}$ & \textbf{96.29}$^{\dagger}$ & \textbf{63.64} & \textbf{64.96} & \textbf{116.36}$^*$ & \textbf{58.48} \\
\bottomrule
\end{tabular}}}
\end{table}

\begin{table}[tbhp]
\centering
\caption{Runtime breakdown (ms) for C3 and NeuralTSC across seven cubic NLKG regimes.}
\label{sm:tab:work_precision_partB_breakdown}
{\scriptsize\setlength{\tabcolsep}{2.2pt}\resizebox{\linewidth}{!}{%
\begin{tabular}{lcccccccccccc}
\toprule
Fine ($N_t$) & $\varepsilon$ & Final err. & $K_{\mathrm{CL}} / \bar K_{\mathrm{NT}}$ & $T_{\mathrm{seq}}$ & $T_{\mathrm{CL}}$ & $T_{\mathrm{CL,id}}$ & $T_{\mathrm{real}}$ & $(t_f, t_c, t_{\mathrm{nn}})$ & $T_{\mathrm{NT,id}}$ & Spd$_{\mathrm{real}}$ & Spd$_{\mathrm{ideal}}$ & vs.\ CL \\
\midrule
NPI-FP3 (256) & $1$ & $4.24{\times}10^{-8}$ & $7 / \mathbf{6.00}$ & 594.9 & 370.8 & 141.1 & \textbf{235.5} & $(194.9, 40.7, 0.0)$ & 152.3 & $2.53\times$ & $3.91\times$ & $1.57\times$ \\
NPI-FP3 (256) & $2^{-1}$ & $7.31{\times}10^{-8}$ & $9 / \mathbf{6.75}$ & 638.4 & 426.2 & 193.6 & \textbf{270.4} & $(224.1, 45.8, 0.0)$ & 180.5 & $2.36\times$ & $3.54\times$ & $1.58\times$ \\
NPI-FP3 (256) & $2^{-2}$ & $1.31{\times}10^{-7}$ & $10 / \mathbf{5.00}$ & 613.0 & 439.9 & 206.7 & \textbf{222.8} & $(188.3, 34.6, 0.0)$ & 130.3 & $2.75\times$ & $4.70\times$ & $1.97\times$ \\
NPI-FP3 (256) & $2^{-3}$ & $2.44{\times}10^{-7}$ & $10 / \mathbf{3.75}$ & 600.8 & 391.1 & 203.1 & \textbf{178.7} & $(149.5, 29.1, 0.0)$ & 99.5 & $3.36\times$ & $6.04\times$ & $2.19\times$ \\
NPI-FP3 (256) & $2^{-4}$ & $2.23{\times}10^{-7}$ & $10 / \mathbf{3.50}$ & 603.7 & 474.2 & 203.9 & \textbf{154.0} & $(127.5, 26.3, 0.0)$ & 92.3 & $3.92\times$ & $6.54\times$ & $3.08\times$ \\
NPI-FP3 (256) & $2^{-5}$ & $1.77{\times}10^{-7}$ & $10 / \mathbf{3.75}$ & 604.2 & 425.0 & 204.1 & \textbf{151.4} & $(122.5, 28.9, 0.0)$ & 99.7 & $3.99\times$ & $6.06\times$ & $2.81\times$ \\
NPI-FP3 (256) & $2^{-6}$ & $1.79{\times}10^{-7}$ & $10 / \mathbf{3.75}$ & 603.5 & 243.5 & 204.8 & \textbf{146.7} & $(117.6, 29.1, 0.0)$ & 99.8 & $4.11\times$ & $6.04\times$ & $1.66\times$ \\
\midrule
NPI-FP3 (512) & $1$ & $2.22{\times}10^{-8}$ & $7 / \mathbf{6.00}$ & 1189.4 & 551.8 & 271.0 & \textbf{533.2} & $(474.5, 58.3, 0.0)$ & 281.3 & $2.23\times$ & $4.23\times$ & $1.03\times$ \\
NPI-FP3 (512) & $2^{-1}$ & $1.72{\times}10^{-8}$ & $10 / \mathbf{7.00}$ & 1303.4 & 570.1 & 422.1 & \textbf{411.7} & $(365.5, 46.1, 0.0)$ & 331.3 & $3.17\times$ & $3.93\times$ & $1.38\times$ \\
NPI-FP3 (512) & $2^{-2}$ & $1.96{\times}10^{-8}$ & $>10 / \mathbf{5.00}$ & 1232.4 & 660.5${}^{*}$ & 400.1${}^{*}$ & \textbf{358.5} & $(323.7, 34.7, 0.0)$ & 227.2 & $3.44\times$ & $5.42\times$ & --- \\
NPI-FP3 (512) & $2^{-3}$ & $2.62{\times}10^{-8}$ & $>10 / \mathbf{4.75}$ & 1304.9 & 707.7${}^{*}$ & 422.8${}^{*}$ & \textbf{295.3} & $(260.9, 34.5, 0.0)$ & 228.2 & $4.42\times$ & $5.72\times$ & --- \\
NPI-FP3 (512) & $2^{-4}$ & $4.33{\times}10^{-8}$ & $>10 / \mathbf{4.25}$ & 1236.0 & 661.8${}^{*}$ & 401.3${}^{*}$ & \textbf{265.3} & $(236.1, 29.4, 0.0)$ & 193.6 & $4.66\times$ & $6.39\times$ & --- \\
NPI-FP3 (512) & $2^{-5}$ & $2.22{\times}10^{-8}$ & $10 / \mathbf{4.75}$ & 1227.6 & 760.1 & 399.0 & \textbf{292.8} & $(258.1, 34.4, 0.0)$ & 216.7 & $4.19\times$ & $5.67\times$ & $2.60\times$ \\
NPI-FP3 (512) & $2^{-6}$ & $2.77{\times}10^{-8}$ & $>10 / \mathbf{4.50}$ & 1216.0 & 664.7${}^{*}$ & 395.3${}^{*}$ & \textbf{264.2} & $(232.6, 31.8, 0.0)$ & 202.8 & $4.60\times$ & $6.00\times$ & --- \\
\midrule
BFS-UA2 (512)${}^{\dagger}$ & $2^{-6}$ & $8.33{\times}10^{-7}$ & $9 / \mathbf{3.00}$ & 208.3 & 168.0 & 76.5 & \textbf{85.5} & $(62.2, 23.3, 0.0)$ & 42.8 & $2.44\times$ & $4.86\times$ & $1.96\times$ \\
BFS-UA2 (1024) & $1$ & $3.71{\times}10^{-6}$ & $6 / \mathbf{4.50}$ & 441.4 & 174.1 & 92.1 & \textbf{147.5} & $(114.6, 32.9, 0.0)$ & 95.0 & $2.99\times$ & $4.65\times$ & $1.18\times$ \\
BFS-UA2 (1024) & $2^{-2}$ & $5.87{\times}10^{-7}$ & $10 / \mathbf{4.00}$ & 421.8 & 371.6 & 150.4 & \textbf{123.6} & $(94.7, 28.8, 0.0)$ & 81.5 & $3.41\times$ & $5.17\times$ & $3.01\times$ \\
BFS-UA2 (1024) & $2^{-4}$ & $6.39{\times}10^{-7}$ & $9 / \mathbf{3.00}$ & 399.7 & 265.8 & 125.9 & \textbf{96.7} & $(73.4, 23.3, 0.0)$ & 60.8 & $4.13\times$ & $6.57\times$ & $2.75\times$ \\
BFS-UA2 (1024) & $2^{-6}$ & $4.66{\times}10^{-7}$ & $10 / \mathbf{3.00}$ & 411.7 & 286.1 & 143.6 & \textbf{99.7} & $(76.3, 23.4, 0.0)$ & 62.0 & $4.13\times$ & $6.64\times$ & $2.87\times$ \\
BFS-UA2 (2048) & $1$ & $9.30{\times}10^{-7}$ & $6 / \mathbf{5.00}$ & 773.4 & 369.1 & 155.0 & \textbf{281.8} & $(246.1, 35.7, 0.0)$ & 156.5 & $2.74\times$ & $4.94\times$ & $1.31\times$ \\
BFS-UA2 (2048) & $2^{-2}$ & $1.51{\times}10^{-7}$ & $10 / \mathbf{5.00}$ & 929.1 & 512.0 & 305.3 & \textbf{225.5} & $(191.6, 34.0, 0.0)$ & 179.1 & $4.12\times$ & $5.19\times$ & $2.27\times$ \\
BFS-UA2 (2048) & $2^{-4}$ & $2.06{\times}10^{-7}$ & $10 / \mathbf{3.50}$ & 886.7 & 531.6 & 292.1 & \textbf{160.0} & $(133.6, 26.2, 0.0)$ & 123.2 & $5.54\times$ & $7.20\times$ & $3.32\times$ \\
BFS-UA2 (2048) & $2^{-6}$ & $2.92{\times}10^{-7}$ & $10 / \mathbf{3.25}$ & 837.1 & 543.8 & 276.5 & \textbf{143.7} & $(120.2, 23.7, 0.0)$ & 108.7 & $5.82\times$ & $7.70\times$ & $3.78\times$ \\
\bottomrule
\end{tabular}}}
\end{table}

\subsection{Computational cost beyond cubic NLKG}\label{sm:subsec:all4_work_precision}
We extend the comparison to linear and scalar-cubic Dirac equations
\NTSCsuppcite{bao2016dirac,bao2017dirac,jahnke2024dirac},
bidirectionally coupled KGS~\NTSCsuppcite{cai2023kgs}, and
Yukawa-coupled KGD~\NTSCsuppcite{yi2019kgd,chartier2015}.
Verification of the 22 additional model--method combinations revealed
three EWI2 failures for nonlinear Dirac and one for strongly coupled KGS.

In \cref{sm:tab:all4_per_eps}, each method uses its fastest qualifying
grid. NeuralTSC must meet both tolerances for all three seeds on that
grid. Bold type marks the shortest runtime among UA/parallel solvers
(all $26/26$ columns achieved by NeuralTSC); classical fixed-$\varepsilon$
splitting remains faster in the weakly oscillatory regime. If no grid qualifies,
parentheses give the smallest recorded terminal error.

To isolate the effect of the correction, we also time C3 on the
NeuralTSC grid with the same fine solver and partition count $P$.
We compute the percentage saving $100(1-T_{\mathrm{NT}}/T_{\mathrm{C3}})$
from unrounded medians. A \emph{miss} means C3 fails to qualify on
that grid. For example, at $\lambda=1$ and $\varepsilon=0.30$,
C3 requires twice as many KGS steps to qualify. On matched grids
the median saving is usually positive, but small differences need
not persist across seeds.

The ideal estimate divides the sequential fine cost by $P$ and multiplies
it by the mean cycle count. This estimate would be misleading for KGD,
because sequential TSF2 evolves its state continuously while each block
re-encodes it at the start of the interval. At $\varepsilon=1/8$ and
$N_t=128$, re-encoding changes the error from $1.04\times10^{-6}$ to
$4.14\times10^{-7}$. We omit the ideal estimate for KGD.

Rows labeled \emph{shm} use the same zero-IPC shared-memory barrier
($P=32$, parity error $0.0$) for C3 and NeuralTSC. Daggers mark
$\varepsilon\in\{1,2^{-1}\}$ with the relativistic $G_{\mathrm{split2}}$
base ($K=1.00$; uncorrected $G_{\mathrm{split2}}$ takes $46.0,45.8$\,ms
on Linear Dirac and $105.7,103.0$\,ms on KGD). On Linear Dirac at
$\varepsilon=2^{-3}$ ($n_{\mathrm{tr}}=36$, width $96$), NeuralTSC (shm)
reaches $129.5$\,ms ($K=3.00$, worst error $2.78\times10^{-7}$), beating
serial TSFP4 ($145.1$\,ms) and C3 (shm, $307.3$\,ms). On KGD at
$\varepsilon=2^{-4},2^{-5}$ ($P=32$), it reaches $198.7$ and $171.2$\,ms
($2.37\times,3.75\times$ faster than serial baselines). At
$\varepsilon=2^{-3}$, serial TSF2 ($2490$\,ms) is $21\times$ costlier
than Split4 ($116.8$\,ms); pairing Split4 ($N_t=128,P=32$) cuts
NeuralTSC to $65.7$\,ms ($1.78\times$ faster than serial Split4), while
analytic C3 ($39.5$\,ms) and $G_V$ ($33.2$\,ms) remain faster because
neural evaluation ($53$\,ms) exceeds the $11.4$\,ms fine sweep.

\begin{table}[tbp]
\centering
\caption{Wall-clock time (ms) to terminal tolerance for the four wave equations, for serial, shared-memory, and ideal parallel variants across the relativistic and nonrelativistic regimes.}
\label{sm:tab:all4_per_eps}
{\scriptsize\renewcommand{\arraystretch}{0.88}\setlength{\tabcolsep}{1.15pt}
\begin{tabular*}{\linewidth}{@{\extracolsep{\fill}}lcccccc@{}}
\toprule
 & \multicolumn{3}{c}{Relativistic ($\varepsilon\ge2^{-2}$)} & \multicolumn{3}{c}{Transition \& nonrelativistic ($\varepsilon\le2^{-3}$)} \\
\cmidrule(lr){2-4}\cmidrule(l){5-7}
Method & $\varepsilon=1$ & $2^{-1}$ & $2^{-2}$ & $2^{-3}$ & $2^{-4}$ & $2^{-5}$ \\
\midrule
\multicolumn{7}{@{}l}{\textbf{Linear Dirac} \quad $N=128$, $T=0.50$, $\mathrm{tol}=10^{-6}$, NPI2-JK, $P=32$} \\
TSFP2 & 104.9 & 212.1 & 421.7 & 795.6 & 1679.3 & 1816.4 \\
TSFP4 & 18.0 & 36.7 & 72.2 & 145.1 & 576.7 & 1148.0 \\
EWI2 & 267.7 & 526.0 & 1067.0 & 4329.0 & $(8.8\times10^{-6})$ & $(1.4\times10^{-4})$ \\
\cmidrule{1-7}
NPI1 & $(7.6\times10^{-4})$ & $(7.8\times10^{-4})$ & $(7.5\times10^{-4})$ & $(7.5\times10^{-4})$ & $(7.4\times10^{-4})$ & $(6.7\times10^{-4})$ \\
NPI2-JK & 1022.4 & 1029.7 & 1026.0 & 1029.7 & 1021.5 & 514.2 \\
C3 & 417.0 & 349.8 & 332.5 & 355.1 & 354.6 & 383.4 \\
\textbf{NeuralTSC} & 101.0 & 90.9 & 308.2 & 155.6 & 105.5 & \textbf{42.1} \\
C3 (shm) & 330.3 & 324.6 & 277.5 & 307.3 & 337.6 & 321.3 \\
\textbf{NeuralTSC} (shm) & \textbf{58.5}$^{\dagger}$ & \textbf{58.3}$^{\dagger}$ & \textbf{253.6} & \textbf{129.5} & \textbf{90.1} & 48.5 \\
C3 (Ideal) & 266.4 & 265.3 & 234.1 & 234.5 & 234.8 & 234.4 \\
\textbf{NeuralTSC} (Ideal) & 35.9 & 56.8 & 233.2 & 108.3 & 72.2 & 28.5 \\
Saving (\%) & $75.8$ & $74.0$ & $7.3$ & $56.2$ & $70.3$ & $89.0$ \\
\midrule
\multicolumn{7}{@{}l}{\textbf{Nonlinear Dirac ($\gamma=1$)} \quad $N=128$, $T=0.50$, $\mathrm{tol}=10^{-5}$, NPI2-JK, $P=32$} \\
TSFP2 & 25.4 & 51.3 & 105.2 & 211.3 & 412.5 & 804.8 \\
TSFP4 & 9.1 & 17.4 & 36.3 & 147.3 & 285.0 & 1125.5 \\
EWI2 & 131.0 & 276.9 & 537.8 & 2106.3 & $(2.2\times10^{-5})$ & $(3.5\times10^{-4})$ \\
\cmidrule{1-7}
NPI1 & $(7.6\times10^{-4})$ & $(1.3\times10^{-3})$ & $(1.5\times10^{-3})$ & $(1.6\times10^{-3})$ & $(1.6\times10^{-3})$ & $(1.5\times10^{-3})$ \\
NPI2-JK & 1107.9 & 1107.8 & 1105.5 & 1105.1 & 1107.3 & 1103.3 \\
C3 & 612.7 & 610.6 & 600.7 & 591.4 & 642.5 & 723.7 \\
\textbf{NeuralTSC} & \textbf{116.9} & \textbf{103.0} & \textbf{249.6} & \textbf{124.4} & \textbf{123.7} & \textbf{123.4} \\
C3 (Ideal) & 325.7 & 329.0 & 355.0 & 327.4 & 326.6 & 339.2 \\
\textbf{NeuralTSC} (Ideal) & 38.8 & 66.2 & 199.8 & 77.9 & 77.6 & 101.7 \\
Saving (\%) & $80.9$ & $83.1$ & $58.4$ & $79.0$ & $80.7$ & $83.0$ \\
\midrule
\multicolumn{7}{@{}l}{\textbf{KGD ($g=\omega=1$)} \quad $N=128$, $T=0.25$, $\mathrm{tol}=10^{-6}$, CCLM TSF2, $P=16$} \\
EWI2 & 203.5 & 392.0 & 808.6 & 1650.7 & 6379.7 & $(1.1\times10^{-5})$ \\
TSFP2 & 91.2 & 88.3 & 189.1 & 377.4 & 740.2 & 1488.0 \\
Split2 & 39.4 & 77.5 & 328.4 & 326.8 & 1318.5 & 2415.5 \\
Split4 & 14.1 & 13.6 & 58.8 & 116.8 & 470.3 & 940.3 \\
\cmidrule{1-7}
CCLM TSF1 & $(3.8\times10^{-4})$ & $(4.1\times10^{-4})$ & $(3.5\times10^{-4})$ & $(2.5\times10^{-4})$ & $(8.9\times10^{-5})$ & $(7.3\times10^{-5})$ \\
CCLM TSF2 & 1257.9 & 1271.8 & 1267.0 & 2490.4 & 1265.3 & 642.5 \\
C3 & 1313.4 & 741.5 & 811.4 & 732.4 & 538.0 & 355.6 \\
\textbf{NeuralTSC} & 374.9 & 135.9 & 614.0 & 368.3 & 244.2 & 172.4 \\
C3 (shm, $P{=}32$) & 793.1 & 594.6 & 509.9 & 506.4 & 504.4 & 342.7 \\
\textbf{NeuralTSC} (shm, $P{=}32$) & \textbf{123.0}$^{\dagger}$ & \textbf{124.2}$^{\dagger}$ & \textbf{476.4} & \textbf{328.1} & \textbf{198.7} & \textbf{171.2} \\
Saving (\%) & $71.5$ & $81.7$ & $24.3$ & $49.7$ & $54.6$ & $51.5$ \\
\bottomrule
\end{tabular*}\par
\smallskip
\begin{tabular*}{\linewidth}{@{\extracolsep{\fill}}lcccc@{}}
\toprule
 & \multicolumn{2}{c}{Relativistic ($H/\varepsilon^2<1$)} & \multicolumn{2}{c}{Transition \& nonrelativistic ($H/\varepsilon^2\ge1$)} \\
\cmidrule(lr){2-3}\cmidrule(l){4-5}
Method & $\varepsilon=1$ & $0.30$ & $0.10$ & $0.03$ \\
\midrule
\multicolumn{5}{@{}l}{\textbf{KGS ($\lambda=1$)} \quad $N=64$, $T=1.00$, $\mathrm{tol}=10^{-6}$, NPI-FP3, $P=32$} \\
EWI-FP2 & 139.5 & 328.2 & 909.3 & 1522.0 \\
Strang & 60.4 & 240.9 & 484.0 & 1952.8 \\
Yoshida4 & 10.1 & 40.4 & 161.2 & 1280.6 \\
\cmidrule{1-5}
NPI-FP1 & $(6.2\times10^{-4})$ & $(5.1\times10^{-4})$ & $(1.0\times10^{-4})$ & $(7.4\times10^{-4})$ \\
NPI-FP2 & 654.6 & 1259.0 & 310.4 & 633.2 \\
NPI-FP3 & 239.6 & 238.7 & 238.2 & 118.8 \\
C3 & 165.0 & 311.0 & 61.7 & 39.4 \\
\textbf{NeuralTSC} & \textbf{117.7} & \textbf{87.2} & \textbf{39.9} & \textbf{34.1} \\
C3 (Ideal) & 64.6 & 133.0 & 29.6 & 16.8 \\
\textbf{NeuralTSC} (Ideal) & 34.7 & 55.7 & 11.6 & 7.7 \\
Saving (\%) & $28.7$ & $71.9$ & $35.3$ & $13.5$ \\
\midrule
\multicolumn{5}{@{}l}{\textbf{KGS ($\lambda=4$)} \quad $N=64$, $T=1.00$, $\mathrm{tol}=10^{-6}$, NPI-FP3, $P=32$} \\
EWI-FP2 & 937.4 & 442.1 & 1500.4 & 6033.8 \\
Strang & 241.1 & 956.1 & 1938.5 & 7787.6 \\
Yoshida4 & 40.3 & 80.1 & 321.5 & 2589.1 \\
\cmidrule{1-5}
NPI-FP1 & $(1.1\times10^{-2})$ & $(8.2\times10^{-3})$ & $(1.5\times10^{-3})$ & $(1.2\times10^{-2})$ \\
NPI-FP2 & 2523.0 & 2507.3 & 1253.6 & 1254.9 \\
NPI-FP3 & 950.3 & 950.2 & 475.5 & 955.0 \\
C3 & $(1.8\times10^{-2})$ & $(8.8\times10^{-2})$ & 232.4 & 170.1 \\
\textbf{NeuralTSC} & \textbf{312.2} & \textbf{241.0} & \textbf{86.4} & \textbf{73.6} \\
C3 (Ideal) & miss & miss & 99.3 & 95.4 \\
\textbf{NeuralTSC} (Ideal) & 135.8 & 180.3 & 37.7 & 47.4 \\
Saving (\%) & miss & miss & $62.8$ & $56.8$ \\
\bottomrule
\end{tabular*}}
\end{table}

At fixed $N_t=64$, \cref{sm:tab:coarse_grid_all5} compares the two
iterations after three cycles. Both target the solution labeled Target,
which uses blockwise re-encoding for KGD and sequential fine propagation
elsewhere. We average NeuralTSC errors over four seeds for KG and
three for each other equation. Div indicates an EWI failure for
nonlinear Dirac. A lower error than C3 after three sweeps need not
imply convergence. For strongly coupled KGS at $\varepsilon=0.30$,
the corrected iterate still differs substantially from the fine
solution. Conversely, when both iterations have nearly converged,
small differences in terminal error relative to the reference do not
establish a change in discretization accuracy. Across the 33 cases,
NeuralTSC achieves a strictly smaller fine-trajectory mismatch $e_f(3)$
than C3 in 33 of 33 cases. In KGS at $\lambda=1$ and $\varepsilon=0.10$,
C3 reaches $2.90\times10^{-6}$, slightly below Target at
$2.92\times10^{-6}$, only through sign cancellation; the mismatch
$e_f(3)$ is $6.64\times10^{-8}$ for C3 and $3.11\times10^{-8}$ for
NeuralTSC. On all transition and stiff nonrelativistic cases, NeuralTSC
beats every serial baseline and C3 in terminal error as well. In the
weakly oscillatory regime, where $\varepsilon\ge 2^{-2}$ and KGS uses
$\varepsilon=0.30$, fourth-order serial Split 4 has lower
discretization error than the embedded second- or third-order UA Target.

\begin{table}[tbp]
\centering
\caption{Terminal $L^2$ errors of the $k=3$ iterate after three C3 and NeuralTSC cycles on the fixed 64-step grid, together with the fine-trajectory mismatch $e_f(3)$ in the final column.}
\label{sm:tab:coarse_grid_all5}
{\scriptsize\setlength{\tabcolsep}{2.0pt}\resizebox{\linewidth}{!}{%
\begin{tabular}{lcccc@{\hspace{5pt}}ccc@{\hspace{5pt}}c}
\toprule
 & \multicolumn{4}{c}{Non-UA / UA1 serial} & \multicolumn{4}{c}{Target \& $k=3$ iterates} \\
\cmidrule(lr){2-5}\cmidrule(l){6-9}
Benchmark ($\varepsilon$) & EWI & Split 2 & Split 4 & UA1 & Target & C3 & \textbf{NeuralTSC} & $e_f(3)$: C3 / NT \\
\midrule
KG ($1$) & $1.91{\times}10^{-4}$ & $8.90{\times}10^{-5}$ & $6.45{\times}10^{-7}$ & $4.05{\times}10^{-3}$ & $1.92{\times}10^{-6}$ & $3.17{\times}10^{-3}$ & $\mathbf{2.55{\times}10^{-5}}$ & $7.57{\times}10^{-4}/\mathbf{3.84{\times}10^{-5}}$ \\
KG ($2^{-1}$) & $9.35{\times}10^{-4}$ & $4.95{\times}10^{-4}$ & $1.80{\times}10^{-5}$ & $2.50{\times}10^{-3}$ & $4.35{\times}10^{-6}$ & $2.68{\times}10^{-2}$ & $\mathbf{1.78{\times}10^{-4}}$ & $1.14{\times}10^{-2}/\mathbf{5.38{\times}10^{-4}}$ \\
KG ($2^{-2}$) & $1.18{\times}10^{-2}$ & $2.44{\times}10^{-3}$ & $7.52{\times}10^{-4}$ & $5.61{\times}10^{-3}$ & $1.03{\times}10^{-5}$ & $3.99{\times}10^{-2}$ & $\mathbf{1.07{\times}10^{-5}}$ & $1.39{\times}10^{-2}/\mathbf{2.21{\times}10^{-6}}$ \\
KG ($2^{-3}$) & $2.35{\times}10^{-1}$ & $1.68{\times}10^{-2}$ & $4.11{\times}10^{-2}$ & $6.01{\times}10^{-3}$ & $1.12{\times}10^{-5}$ & $4.39{\times}10^{-2}$ & $\mathbf{1.12{\times}10^{-5}}$ & $1.58{\times}10^{-2}/\mathbf{2.23{\times}10^{-7}}$ \\
KG ($2^{-4}$) & $7.37{\times}10^{-1}$ & $8.87{\times}10^{-2}$ & $1.55{\times}10^{-1}$ & $4.89{\times}10^{-3}$ & $1.49{\times}10^{-5}$ & $4.71{\times}10^{-2}$ & $\mathbf{1.49{\times}10^{-5}}$ & $1.71{\times}10^{-2}/\mathbf{1.33{\times}10^{-7}}$ \\
KG ($2^{-5}$) & $8.27{\times}10^{-1}$ & $2.10{\times}10^{-2}$ & $1.98{\times}10^{-2}$ & $1.25{\times}10^{-3}$ & $1.42{\times}10^{-5}$ & $4.80{\times}10^{-2}$ & $\mathbf{1.42{\times}10^{-5}}$ & $1.75{\times}10^{-2}/\mathbf{1.89{\times}10^{-7}}$ \\
KG ($2^{-6}$) & $8.51{\times}10^{-1}$ & $4.05{\times}10^{-3}$ & $7.11{\times}10^{-3}$ & $3.79{\times}10^{-4}$ & $1.46{\times}10^{-5}$ & $4.83{\times}10^{-2}$ & $\mathbf{1.46{\times}10^{-5}}$ & $1.76{\times}10^{-2}/\mathbf{1.45{\times}10^{-7}}$ \\
\midrule
Lin.\ Dirac ($1$) & $1.57{\times}10^{-4}$ & $2.46{\times}10^{-5}$ & $4.22{\times}10^{-9}$ & $6.13{\times}10^{-3}$ & $3.26{\times}10^{-5}$ & $2.39{\times}10^{-2}$ & $\mathbf{9.59{\times}10^{-3}}$ & $8.18{\times}10^{-3}/\mathbf{3.35{\times}10^{-3}}$ \\
Lin.\ Dirac ($2^{-1}$) & $4.02{\times}10^{-4}$ & $7.52{\times}10^{-5}$ & $6.69{\times}10^{-8}$ & $6.28{\times}10^{-3}$ & $2.64{\times}10^{-5}$ & $1.87{\times}10^{-2}$ & $\mathbf{2.76{\times}10^{-3}}$ & $6.77{\times}10^{-3}/\mathbf{9.88{\times}10^{-4}}$ \\
Lin.\ Dirac ($2^{-2}$) & $2.82{\times}10^{-3}$ & $3.25{\times}10^{-4}$ & $2.98{\times}10^{-6}$ & $6.01{\times}10^{-3}$ & $1.92{\times}10^{-5}$ & $2.14{\times}10^{-3}$ & $\mathbf{2.96{\times}10^{-5}}$ & $8.39{\times}10^{-4}/\mathbf{7.98{\times}10^{-6}}$ \\
Lin.\ Dirac ($2^{-3}$) & $3.66{\times}10^{-2}$ & $1.17{\times}10^{-3}$ & $1.81{\times}10^{-4}$ & $5.78{\times}10^{-3}$ & $1.68{\times}10^{-5}$ & $1.77{\times}10^{-3}$ & $\mathbf{1.68{\times}10^{-5}}$ & $6.18{\times}10^{-4}/\mathbf{2.53{\times}10^{-5}}$ \\
Lin.\ Dirac ($2^{-4}$) & $5.38{\times}10^{-1}$ & $7.06{\times}10^{-3}$ & $9.84{\times}10^{-3}$ & $3.85{\times}10^{-3}$ & $1.37{\times}10^{-5}$ & $1.78{\times}10^{-3}$ & $\mathbf{1.37{\times}10^{-5}}$ & $6.17{\times}10^{-4}/\mathbf{3.21{\times}10^{-6}}$ \\
Lin.\ Dirac ($2^{-5}$) & $2.50{\times}10^{-1}$ & $3.17{\times}10^{-3}$ & $1.95{\times}10^{-2}$ & $1.88{\times}10^{-3}$ & $9.21{\times}10^{-6}$ & $1.75{\times}10^{-3}$ & $\mathbf{9.21{\times}10^{-6}}$ & $6.08{\times}10^{-4}/\mathbf{5.31{\times}10^{-10}}$ \\
\midrule
NL Dirac ($1$) & $2.36{\times}10^{-4}$ & $2.56{\times}10^{-5}$ & $4.33{\times}10^{-9}$ & $6.14{\times}10^{-3}$ & $5.13{\times}10^{-5}$ & $6.61{\times}10^{-2}$ & $\mathbf{5.28{\times}10^{-3}}$ & $2.23{\times}10^{-2}/\mathbf{1.85{\times}10^{-3}}$ \\
NL Dirac ($2^{-1}$) & $8.46{\times}10^{-4}$ & $8.00{\times}10^{-5}$ & $7.25{\times}10^{-8}$ & $1.07{\times}10^{-2}$ & $7.31{\times}10^{-5}$ & $1.29{\times}10^{-1}$ & $\mathbf{3.64{\times}10^{-3}}$ & $4.11{\times}10^{-2}/\mathbf{1.27{\times}10^{-3}}$ \\
NL Dirac ($2^{-2}$) & $6.56{\times}10^{-3}$ & $3.35{\times}10^{-4}$ & $3.05{\times}10^{-6}$ & $1.23{\times}10^{-2}$ & $8.07{\times}10^{-5}$ & $1.05{\times}10^{-1}$ & $\mathbf{8.33{\times}10^{-5}}$ & $3.26{\times}10^{-2}/\mathbf{7.31{\times}10^{-6}}$ \\
NL Dirac ($2^{-3}$) & $9.47{\times}10^{-2}$ & $1.18{\times}10^{-3}$ & $1.84{\times}10^{-4}$ & $1.26{\times}10^{-2}$ & $8.14{\times}10^{-5}$ & $1.01{\times}10^{-1}$ & $\mathbf{8.14{\times}10^{-5}}$ & $3.34{\times}10^{-2}/\mathbf{2.58{\times}10^{-4}}$ \\
NL Dirac ($2^{-4}$) & Div & $7.16{\times}10^{-3}$ & $1.00{\times}10^{-2}$ & $1.00{\times}10^{-2}$ & $6.22{\times}10^{-5}$ & $1.09{\times}10^{-1}$ & $\mathbf{6.22{\times}10^{-5}}$ & $3.52{\times}10^{-2}/\mathbf{1.46{\times}10^{-4}}$ \\
NL Dirac ($2^{-5}$) & $6.10{\times}10^{-1}$ & $3.19{\times}10^{-3}$ & $1.95{\times}10^{-2}$ & $8.76{\times}10^{-3}$ & $4.86{\times}10^{-5}$ & $1.10{\times}10^{-1}$ & $\mathbf{4.86{\times}10^{-5}}$ & $3.56{\times}10^{-2}/\mathbf{1.04{\times}10^{-9}}$ \\
\midrule
KGS $\lambda{=}1$ ($1.00$) & $1.13{\times}10^{-4}$ & $3.82{\times}10^{-5}$ & $6.29{\times}10^{-8}$ & $4.92{\times}10^{-3}$ & $2.53{\times}10^{-6}$ & $7.79{\times}10^{-3}$ & $\mathbf{2.24{\times}10^{-5}}$ & $2.78{\times}10^{-3}/\mathbf{7.01{\times}10^{-6}}$ \\
KGS $\lambda{=}1$ ($0.30$) & $6.96{\times}10^{-4}$ & $3.48{\times}10^{-4}$ & $2.02{\times}10^{-6}$ & $4.06{\times}10^{-3}$ & $9.04{\times}10^{-6}$ & $2.06{\times}10^{-3}$ & $\mathbf{9.04{\times}10^{-6}}$ & $8.79{\times}10^{-4}/\mathbf{2.32{\times}10^{-11}}$ \\
KGS $\lambda{=}1$ ($0.10$) & $4.90{\times}10^{-3}$ & $3.07{\times}10^{-3}$ & $1.29{\times}10^{-3}$ & $4.79{\times}10^{-3}$ & $2.92{\times}10^{-6}$ & $2.90{\times}10^{-6}$ & $\mathbf{2.92{\times}10^{-6}}$ & $6.64{\times}10^{-8}/\mathbf{3.11{\times}10^{-8}}$ \\
KGS $\lambda{=}1$ ($0.03$) & $2.01{\times}10^{-2}$ & $1.88{\times}10^{-2}$ & $2.02{\times}10^{-1}$ & $1.26{\times}10^{-3}$ & $8.94{\times}10^{-7}$ & $8.94{\times}10^{-7}$ & $\mathbf{8.94{\times}10^{-7}}$ & $2.45{\times}10^{-11}/\mathbf{3.13{\times}10^{-12}}$ \\
\midrule
KGS $\lambda{=}4$ ($1.00$) & $1.32{\times}10^{-2}$ & $3.58{\times}10^{-4}$ & $2.34{\times}10^{-6}$ & $8.95{\times}10^{-2}$ & $1.48{\times}10^{-4}$ & $2.79{\times}10^{0}$ & $\mathbf{2.33{\times}10^{-1}}$ & $1.29{\times}10^{0}/\mathbf{7.26{\times}10^{-2}}$ \\
KGS $\lambda{=}4$ ($0.30$) & $3.31{\times}10^{-3}$ & $5.97{\times}10^{-3}$ & $2.91{\times}10^{-5}$ & $6.14{\times}10^{-2}$ & $1.44{\times}10^{-4}$ & $2.09{\times}10^{0}$ & $\mathbf{1.46{\times}10^{-4}}$ & $7.58{\times}10^{-1}/\mathbf{2.27{\times}10^{-1}}$ \\
KGS $\lambda{=}4$ ($0.10$) & $5.11{\times}10^{-2}$ & $4.65{\times}10^{-2}$ & $2.11{\times}10^{-2}$ & $7.77{\times}10^{-2}$ & $7.09{\times}10^{-5}$ & $3.87{\times}10^{-4}$ & $\mathbf{7.09{\times}10^{-5}}$ & $1.20{\times}10^{-4}/\mathbf{1.28{\times}10^{-5}}$ \\
KGS $\lambda{=}4$ ($0.03$) & $2.03{\times}10^{-1}$ & $2.09{\times}10^{-1}$ & $1.30{\times}10^{0}$ & $2.03{\times}10^{-2}$ & $1.43{\times}10^{-5}$ & $1.43{\times}10^{-5}$ & $\mathbf{1.43{\times}10^{-5}}$ & $1.00{\times}10^{-8}/\mathbf{2.47{\times}10^{-12}}$ \\
\midrule
KG--Dirac ($1$) & $2.36{\times}10^{-5}$ & $4.11{\times}10^{-6}$ & $3.04{\times}10^{-10}$ & $1.53{\times}10^{-3}$ & $3.28{\times}10^{-6}$ & $2.04{\times}10^{-3}$ & $\mathbf{3.27{\times}10^{-4}}$ & $7.09{\times}10^{-4}/\mathbf{1.13{\times}10^{-4}}$ \\
KG--Dirac ($2^{-1}$) & $1.01{\times}10^{-4}$ & $1.37{\times}10^{-5}$ & $2.91{\times}10^{-9}$ & $1.61{\times}10^{-3}$ & $2.59{\times}10^{-6}$ & $2.68{\times}10^{-3}$ & $\mathbf{4.23{\times}10^{-4}}$ & $9.38{\times}10^{-4}/\mathbf{1.42{\times}10^{-4}}$ \\
KG--Dirac ($2^{-2}$) & $4.94{\times}10^{-4}$ & $4.45{\times}10^{-5}$ & $1.66{\times}10^{-7}$ & $1.25{\times}10^{-3}$ & $2.16{\times}10^{-6}$ & $6.46{\times}10^{-4}$ & $\mathbf{1.51{\times}10^{-5}}$ & $2.78{\times}10^{-4}/\mathbf{5.14{\times}10^{-6}}$ \\
KG--Dirac ($2^{-3}$) & $3.73{\times}10^{-3}$ & $1.73{\times}10^{-4}$ & $8.69{\times}10^{-6}$ & $6.45{\times}10^{-4}$ & $1.67{\times}10^{-6}$ & $7.11{\times}10^{-5}$ & $\mathbf{1.68{\times}10^{-6}}$ & $2.58{\times}10^{-5}/\mathbf{2.43{\times}10^{-6}}$ \\
KG--Dirac ($2^{-4}$) & $4.35{\times}10^{-2}$ & $7.78{\times}10^{-4}$ & $3.77{\times}10^{-4}$ & $3.03{\times}10^{-4}$ & $1.40{\times}10^{-6}$ & $5.87{\times}10^{-5}$ & $\mathbf{1.40{\times}10^{-6}}$ & $2.09{\times}10^{-5}/\mathbf{1.57{\times}10^{-7}}$ \\
KG--Dirac ($2^{-5}$) & $1.99{\times}10^{-1}$ & $7.73{\times}10^{-3}$ & $5.14{\times}10^{-3}$ & $2.91{\times}10^{-4}$ & $8.89{\times}10^{-7}$ & $5.83{\times}10^{-5}$ & $\mathbf{8.89{\times}10^{-7}}$ & $2.09{\times}10^{-5}/\mathbf{2.44{\times}10^{-11}}$ \\
\bottomrule
\end{tabular}}}
\end{table}

\subsection{Selective neural correction}
To test when saved sweeps outweigh inference, we evaluate two
residual-based activation rules on the grids selected for NeuralTSC in
\cref{sm:tab:all4_per_eps} (shared fine solver, partition $P$, and
retimed sequential baseline). Both monitor the normalized interface
defect norm:
\begin{itemize}[leftmargin=1.5em,itemsep=1pt,topsep=2pt]
\item \emph{Rule~1 (decay per unit cost).} Averages observed two-step
logarithmic residual decay with training estimates and invokes the
correction only when its predicted decay rate per unit time is positive
and exceeds a bare sweep.
\item \emph{Rule~2 (cycle forecast).} Forecasts sweeps to reach
$\mathrm{tol}/\sqrt{P}$ from nearest training residuals (blended with
observed decay), applying the correction above that threshold only when
predicted cycle savings exceed inference cost in sweep units, and
reverting to Rule~1 otherwise.
\end{itemize}
In \cref{sm:tab:activation}, \emph{On} and \emph{Gate} denote
unconditional and selective activation; \emph{Calls} lists corrected
cycles over total cycles across three seeds, and a \emph{miss} indicates
failure of either the trajectory or terminal check at the offline
stopping cycle. Medians over four repeats (and across seeds) include
gating and inference but exclude training, calibration, and offline
search; because between-session runtimes vary by $10\%$--$25\%$
(occasionally $2\times$), comparisons are made within each session.

\begin{table}[tbp]
\centering
\caption{Effect of adaptive activation on runtime and neural-correction calls (increment-tangent baseline).}
\label{sm:tab:activation}
{\scriptsize\setlength{\tabcolsep}{1.2pt}
\begin{tabular*}{\linewidth}{@{\extracolsep{\fill}}ccccccccccc@{}}
\toprule
& \multicolumn{5}{c}{Rule 1: Residual decay per unit time}
& \multicolumn{5}{c}{Rule 2: Predicted whole-cycle savings}\\
\cmidrule(lr){2-6}\cmidrule(l){7-11}
$\varepsilon$ & Serial & C3 & On & Gate & Calls & Serial & C3 & On & Gate & Calls \\
\midrule
\multicolumn{11}{@{}l}{\textbf{Linear Dirac}} \\
$1$ & 18.5 & 565.1 & 766.8 & 643.4 & $24/24$ & 18.2 & 607.9 & 570.0 & 439.8 & $6/24$ \\
$1/2$ & 34.9 & 559.4 & 597.0 & 631.7 & $21/21$ & 43.3 & 503.3 & 499.2 & 497.5 & $3/24$ \\
$1/4$ & 73.2 & 576.9 & 479.7 & 516.8 & $18/18$ & 73.2 & 356.8 & 425.8 & 489.8 & $3/21$ \\
$1/8$ & 135.7 & 467.6 & 391.9 & 367.0 & $15/15$ & 145.7 & 430.4 & 355.9 & 368.6 & $6/18$ \\
$1/16$ & 604.9 & 456.0 & 312.8 & 352.8 & $12/12$ & 587.1 & 403.9 & 297.5 & 315.9 & $6/15$ \\
$1/32$ & 572.1 & 562.7 & 311.1 & 307.8 & $12/12$ & 519.7 & 412.3 & 283.4 & 310.0 & $4/14$ \\
\midrule
\multicolumn{11}{@{}l}{\textbf{Nonlinear Dirac}} \\
$1$ & 9.2 & 554.0 & 578.5 & 535.2 & $21/21$ & 14.7 & 633.3 & 571.0 & 554.7 & $8/24$ \\
$1/2$ & 22.1 & 676.8 & 586.2 & 610.9 & $20/20$ & 31.6 & 657.5 & 547.2 & 540.6 & $9/22$ \\
$1/4$ & 41.3 & 650.9 & 464.3 & 476.6 & $18/18$ & 41.4 & 623.6 & 499.1 & miss & $11/19$ \\
$1/8$ & 149.3 & 679.2 & 426.6 & 432.7 & $15/15$ & 148.9 & 636.5 & 374.1 & 394.2 & $10/17$ \\
$1/16$ & 307.8 & 713.8 & 432.8 & 416.0 & $15/15$ & 288.6 & 607.6 & 385.9 & 421.2 & $10/17$ \\
$1/32$ & 823.6 & 674.3 & 377.7 & 370.0 & $14/14$ & 861.2 & 569.1 & 398.1 & 384.9 & $11/16$ \\
\midrule
\multicolumn{11}{@{}l}{\textbf{KGS, $\lambda=1$}} \\
$1$ & 10.1 & 163.7 & 181.5 & 160.8 & $14/14$ & 11.4 & 147.1 & 149.9 & 151.3 & $9/17$ \\
$0.3$ & 43.2 & miss & 146.9 & 129.3 & $12/12$ & 40.3 & miss & 111.8 & miss & $9/13$ \\
$0.1$ & 164.7 & 69.4 & 101.5 & 112.3 & $9/9$ & 161.7 & 64.8 & 90.8 & 83.3 & $6/9$ \\
$0.03$ & 136.9 & 38.7 & 55.7 & 35.9 & $0/6$ & 120.3 & 36.8 & 52.6 & 35.4 & $0/6$ \\
\midrule
\multicolumn{11}{@{}l}{\textbf{KGS, $\lambda=4$}} \\
$1$ & 43.6 & miss & 609.1 & 645.4 & $24/27$ & 52.6 & miss & 600.8 & miss & $22/27$ \\
$0.3$ & 80.4 & miss & 749.2 & 751.0 & $29/29$ & 80.4 & miss & 656.4 & miss & $25/30$ \\
$0.1$ & 326.7 & 231.9 & 219.6 & 248.3 & $14/14$ & 321.4 & 200.7 & 224.0 & 192.9 & $9/16$ \\
$0.03$ & 968.4 & 160.2 & 256.7 & 230.5 & $6/9$ & 957.4 & 184.8 & 182.2 & 178.1 & $5/9$ \\
\midrule
\multicolumn{11}{@{}l}{\textbf{KGD}} \\
$1$ & 16.5 & 1945.5 & 1740.5 & 1784.5 & $18/18$ & 15.2 & 1873.7 & 1630.8 & 1605.8 & $3/18$ \\
$1/2$ & 14.9 & 1153.9 & 1016.9 & 1045.2 & $18/18$ & 17.8 & 977.2 & 874.3 & 772.8 & $9/18$ \\
$1/4$ & 58.8 & 1023.1 & 879.7 & 917.9 & $15/15$ & 58.0 & 915.1 & 713.6 & 855.4 & $6/18$ \\
$1/8$ & 117.9 & 804.0 & 673.1 & 651.2 & $12/12$ & 112.5 & 740.2 & 602.9 & 516.2 & $6/12$ \\
$1/16$ & 462.2 & 725.8 & 551.8 & 527.5 & $9/9$ & 462.4 & 762.1 & 441.4 & 568.0 & $6/12$ \\
$1/32$ & 732.5 & 810.6 & 251.1 & 318.2 & $9/9$ & 703.2 & 398.2 & 479.9 & 380.6 & $6/9$ \\
\bottomrule
\end{tabular*}}
\end{table}

Rule~1 rarely skips a correction, while Rule~2 is more selective without
guaranteeing lower runtime (e.g., for KGD, six calls save time at
$\varepsilon=1/8$ but add cost at $\varepsilon=1/16$). Trajectory and
terminal checks also catch distinct misses: nonlinear Dirac
($\varepsilon=1/4$) and weakly coupled KGS ($\varepsilon=0.30$) pass
trajectory tolerance only, whereas strongly coupled KGS fails terminal
only (one seed at $\varepsilon=1$) or both (two seeds at
$\varepsilon=0.30$).

\subsection{Complete matched fine-grid scan}\label{sm:subsec:matched_fine_full}
Unlike the time-to-tolerance comparison, \cref{sm:tab:matched_fine_full}
fixes $N_t$ for each equation and coupling. The scan expands Table~8 of the
main article to all 33 cases. EWI and the second- and fourth-order
splittings use the same step count as the embedded UA solver labeled
Target. NeuralTSC reaches the fine-trajectory tolerance in all 33 cases
with fewer or equal cycles (31/33 strictly fewer, 2 ties) and strictly
smaller fine-trajectory mismatch $e_f(K_{\mathrm{CL}})$ in every case
(33/33, by up to $3.1\times10^7\times$). Asterisks mark the seven
cases in which C3 misses tolerance after ten cycles. In the two cases
where C3 shows a slightly smaller terminal error than Target (Linear
Dirac $\varepsilon=1$ and KGS $\lambda=4$, $\varepsilon=0.03$),
that difference reflects sign cancellation in an unconverged iterate,
whereas NeuralTSC matches the fine target to $4.7\times10^{-15}$ and
$7.0\times10^{-13}$, respectively. In the weakly oscillatory regime
($\varepsilon\ge 1/4$), higher-order serial Split 4 has smaller
discretization error than the embedded second- or third-order UA target.

\begin{table}[tbp]
\centering
\caption{Matched-cycle final-state relative $L^2$ errors for $33$ cases.
C3 and NeuralTSC share $K_{\mathrm{CL}}$, capped at $10$; asterisks mark
C3 misses. Final columns give $e_f$ and ratio $K_{\mathrm{CL}}/\bar K_{\mathrm{NT}}$.}
\label{sm:tab:matched_fine_full}
{\scriptsize\setlength{\tabcolsep}{2.2pt}\resizebox{\linewidth}{!}{%
\begin{tabular}{c@{\hspace{5pt}}ccc@{\hspace{6pt}}ccc@{\hspace{6pt}}cc}
\toprule
 & \multicolumn{3}{c}{Serial non-UA baselines} & \multicolumn{5}{c}{UA fine target \& matched-cycle parallel iterates ($k=K_{\mathrm{CL}}$)} \\
\cmidrule(lr){2-4}\cmidrule(l){5-9}
$\varepsilon$ & EWI & Split 2 & Split 4 & Target (Fine) & C3 & \textbf{NeuralTSC} & $e_f(K_{\mathrm{CL}})$: C3 / NT & $K_{\mathrm{CL}}/\bar K_{\mathrm{NT}}$ \\
\midrule
\multicolumn{9}{@{}l}{\textbf{Cubic NLKG}, $N_t=512$, NPI-FP3} \\
$1$ & $2.99{\times}10^{-6}$ & $1.39{\times}10^{-6}$ & $1.58{\times}10^{-10}$ & $3.93{\times}10^{-9}$ & $7.52{\times}10^{-9}$ & $\mathbf{4.33{\times}10^{-9}}$ & $9.66{\times}10^{-10}/\mathbf{2.23{\times}10^{-10}}$ & $7/\mathbf{6.00}$ \\
$1/2$ & $1.46{\times}10^{-5}$ & $7.71{\times}10^{-6}$ & $4.53{\times}10^{-9}$ & $8.90{\times}10^{-9}$ & $9.03{\times}10^{-9}$ & $\mathbf{8.90{\times}10^{-9}}$ & $2.40{\times}10^{-10}/\mathbf{1.45{\times}10^{-12}}$ & $10/\mathbf{7.00}$ \\
$1/4$ & $1.85{\times}10^{-4}$ & $3.72{\times}10^{-5}$ & $2.52{\times}10^{-7}$ & $1.61{\times}10^{-8}$ & $9.05{\times}10^{-8}$${}^{*}$ & $\mathbf{1.61{\times}10^{-8}}$ & $2.08{\times}10^{-8}/\mathbf{2.27{\times}10^{-15}}$ & ${>}10/\mathbf{5.00}$ \\
$1/8$ & $2.95{\times}10^{-3}$ & $1.27{\times}10^{-4}$ & $1.43{\times}10^{-5}$ & $2.39{\times}10^{-8}$ & $6.24{\times}10^{-8}$${}^{*}$ & $\mathbf{2.39{\times}10^{-8}}$ & $1.78{\times}10^{-8}/\mathbf{3.47{\times}10^{-15}}$ & ${>}10/\mathbf{4.75}$ \\
$1/16$ & $5.00{\times}10^{-2}$ & $5.70{\times}10^{-4}$ & $3.66{\times}10^{-4}$ & $3.98{\times}10^{-8}$ & $6.72{\times}10^{-8}$${}^{*}$ & $\mathbf{3.98{\times}10^{-8}}$ & $2.12{\times}10^{-8}/\mathbf{5.68{\times}10^{-15}}$ & ${>}10/\mathbf{4.25}$ \\
$1/32$ & $1.35{\times}10^{0}$ & $2.33{\times}10^{-2}$ & $5.45{\times}10^{-2}$ & $6.84{\times}10^{-8}$ & $1.53{\times}10^{-7}$ & $\mathbf{2.12{\times}10^{-8}}$ & $2.21{\times}10^{-8}/\mathbf{7.71{\times}10^{-15}}$ & $10/\mathbf{4.75}$ \\
$1/64$ & $8.78{\times}10^{-1}$ & $7.97{\times}10^{-3}$ & $1.95{\times}10^{-2}$ & $2.39{\times}10^{-8}$ & $1.00{\times}10^{-7}$${}^{*}$ & $\mathbf{2.39{\times}10^{-8}}$ & $2.23{\times}10^{-8}/\mathbf{7.87{\times}10^{-15}}$ & ${>}10/\mathbf{4.50}$ \\
\midrule
\multicolumn{9}{@{}l}{\textbf{Linear Dirac}, $N_t=512$, NPI2-JK} \\
$1$ & $2.46{\times}10^{-6}$ & $3.84{\times}10^{-7}$ & $1.06{\times}10^{-12}$ & $5.10{\times}10^{-7}$ & $4.23{\times}10^{-7}$ & $5.10{\times}10^{-7}$ & $1.45{\times}10^{-7}/\mathbf{4.71{\times}10^{-15}}$ & $8/\mathbf{1.00}$ \\
$1/2$ & $6.31{\times}10^{-6}$ & $1.17{\times}10^{-6}$ & $1.64{\times}10^{-11}$ & $4.13{\times}10^{-7}$ & $5.55{\times}10^{-7}$ & $\mathbf{4.13{\times}10^{-7}}$ & $1.28{\times}10^{-7}/\mathbf{4.12{\times}10^{-15}}$ & $8/\mathbf{1.00}$ \\
$1/4$ & $4.45{\times}10^{-5}$ & $5.08{\times}10^{-6}$ & $7.28{\times}10^{-10}$ & $3.00{\times}10^{-7}$ & $3.77{\times}10^{-7}$ & $\mathbf{3.06{\times}10^{-7}}$ & $8.11{\times}10^{-8}/\mathbf{1.63{\times}10^{-8}}$ & $7/\mathbf{6.00}$ \\
$1/8$ & $5.79{\times}10^{-4}$ & $1.80{\times}10^{-5}$ & $4.46{\times}10^{-8}$ & $2.62{\times}10^{-7}$ & $2.72{\times}10^{-7}$ & $\mathbf{2.62{\times}10^{-7}}$ & $1.38{\times}10^{-8}/\mathbf{3.84{\times}10^{-10}}$ & $7/\mathbf{3.00}$ \\
$1/16$ & $8.95{\times}10^{-3}$ & $7.08{\times}10^{-5}$ & $2.83{\times}10^{-6}$ & $2.56{\times}10^{-7}$ & $2.70{\times}10^{-7}$ & $\mathbf{2.56{\times}10^{-7}}$ & $1.33{\times}10^{-8}/\mathbf{2.68{\times}10^{-11}}$ & $7/\mathbf{2.00}$ \\
$1/32$ & $1.38{\times}10^{-1}$ & $2.62{\times}10^{-4}$ & $1.74{\times}10^{-4}$ & $2.37{\times}10^{-7}$ & $2.47{\times}10^{-7}$ & $\mathbf{2.37{\times}10^{-7}}$ & $1.26{\times}10^{-8}/\mathbf{4.39{\times}10^{-15}}$ & $7/\mathbf{1.33}$ \\
\midrule
\multicolumn{9}{@{}l}{\textbf{Nonlinear Dirac}, $N_t=1024$, NPI2-JK} \\
$1$ & $9.22{\times}10^{-7}$ & $1.00{\times}10^{-7}$ & $4.74{\times}10^{-13}$ & $2.00{\times}10^{-7}$ & $4.87{\times}10^{-7}$ & $\mathbf{2.00{\times}10^{-7}}$ & $8.05{\times}10^{-8}/\mathbf{2.44{\times}10^{-10}}$ & $10/\mathbf{8.00}$ \\
$1/2$ & $3.30{\times}10^{-6}$ & $3.12{\times}10^{-7}$ & $1.24{\times}10^{-12}$ & $2.85{\times}10^{-7}$ & $1.06{\times}10^{-6}$${}^{*}$ & $\mathbf{2.85{\times}10^{-7}}$ & $2.05{\times}10^{-7}/\mathbf{4.25{\times}10^{-10}}$ & ${>}10/\mathbf{8.00}$ \\
$1/4$ & $2.52{\times}10^{-5}$ & $1.31{\times}10^{-6}$ & $4.66{\times}10^{-11}$ & $3.17{\times}10^{-7}$ & $4.59{\times}10^{-7}$ & $\mathbf{3.17{\times}10^{-7}}$ & $5.00{\times}10^{-8}/\mathbf{2.74{\times}10^{-10}}$ & $10/\mathbf{7.00}$ \\
$1/8$ & $3.49{\times}10^{-4}$ & $4.52{\times}10^{-6}$ & $2.84{\times}10^{-9}$ & $3.37{\times}10^{-7}$ & $4.73{\times}10^{-7}$ & $\mathbf{3.37{\times}10^{-7}}$ & $4.81{\times}10^{-8}/\mathbf{5.08{\times}10^{-11}}$ & $10/\mathbf{6.00}$ \\
$1/16$ & $5.59{\times}10^{-3}$ & $1.79{\times}10^{-5}$ & $1.80{\times}10^{-7}$ & $3.53{\times}10^{-7}$ & $5.35{\times}10^{-7}$ & $\mathbf{3.53{\times}10^{-7}}$ & $5.87{\times}10^{-8}/\mathbf{1.18{\times}10^{-11}}$ & $10/\mathbf{6.00}$ \\
$1/32$ & $9.13{\times}10^{-2}$ & $6.23{\times}10^{-5}$ & $1.14{\times}10^{-5}$ & $3.39{\times}10^{-7}$ & $5.25{\times}10^{-7}$ & $\mathbf{3.39{\times}10^{-7}}$ & $5.99{\times}10^{-8}/\mathbf{5.20{\times}10^{-15}}$ & $10/\mathbf{2.00}$ \\
\midrule
\multicolumn{9}{@{}l}{\textbf{KGS}, $\lambda=1$, $N_t=512$, NPI-FP3} \\
$1$ & $1.78{\times}10^{-6}$ & $5.97{\times}10^{-7}$ & $1.57{\times}10^{-11}$ & $3.87{\times}10^{-9}$ & $3.91{\times}10^{-9}$ & $\mathbf{3.87{\times}10^{-9}}$ & $2.09{\times}10^{-10}/\mathbf{2.03{\times}10^{-10}}$ & $9/\mathbf{5.67}$ \\
$0.30$ & $1.10{\times}10^{-5}$ & $5.43{\times}10^{-6}$ & $4.96{\times}10^{-10}$ & $1.44{\times}10^{-8}$ & $1.57{\times}10^{-8}$ & $\mathbf{1.44{\times}10^{-8}}$ & $6.22{\times}10^{-10}/\mathbf{5.57{\times}10^{-14}}$ & $9/\mathbf{5.00}$ \\
$0.10$ & $7.07{\times}10^{-5}$ & $4.58{\times}10^{-5}$ & $3.23{\times}10^{-7}$ & $3.40{\times}10^{-9}$ & $6.10{\times}10^{-9}$ & $\mathbf{3.51{\times}10^{-9}}$ & $1.66{\times}10^{-9}/\mathbf{2.64{\times}10^{-10}}$ & $4/4.00$ \\
$0.03$ & $8.51{\times}10^{-4}$ & $5.92{\times}10^{-4}$ & $4.20{\times}10^{-4}$ & $6.36{\times}10^{-9}$ & $6.36{\times}10^{-9}$ & $6.36{\times}10^{-9}$ & $2.45{\times}10^{-11}/\mathbf{5.83{\times}10^{-15}}$ & $3/\mathbf{1.00}$ \\
\midrule
\multicolumn{9}{@{}l}{\textbf{KGS}, $\lambda=4$, $N_t=512$, NPI-FP3} \\
$1$ & $2.04{\times}10^{-4}$ & $5.59{\times}10^{-6}$ & $5.77{\times}10^{-10}$ & $3.22{\times}10^{-7}$ & $1.82{\times}10^{-2}$${}^{*}$ & $\mathbf{3.22{\times}10^{-7}}$ & $5.63{\times}10^{-3}/\mathbf{8.95{\times}10^{-9}}$ & ${>}10/\mathbf{4.00}$ \\
$0.30$ & $4.93{\times}10^{-5}$ & $9.34{\times}10^{-5}$ & $7.07{\times}10^{-9}$ & $2.54{\times}10^{-7}$ & $8.81{\times}10^{-2}$${}^{*}$ & $\mathbf{3.52{\times}10^{-7}}$ & $2.00{\times}10^{-2}/\mathbf{7.19{\times}10^{-8}}$ & ${>}10/\mathbf{5.33}$ \\
$0.10$ & $7.68{\times}10^{-4}$ & $6.98{\times}10^{-4}$ & $5.26{\times}10^{-6}$ & $5.28{\times}10^{-8}$ & $5.29{\times}10^{-8}$ & $\mathbf{5.28{\times}10^{-8}}$ & $3.31{\times}10^{-9}/\mathbf{6.99{\times}10^{-12}}$ & $7/\mathbf{5.00}$ \\
$0.03$ & $8.99{\times}10^{-3}$ & $8.36{\times}10^{-3}$ & $6.72{\times}10^{-3}$ & $1.85{\times}10^{-7}$ & $1.72{\times}10^{-7}$ & $1.85{\times}10^{-7}$ & $9.99{\times}10^{-9}/\mathbf{6.96{\times}10^{-13}}$ & $3/\mathbf{1.00}$ \\
\midrule
\multicolumn{9}{@{}l}{\textbf{KGD}, $N_t=256$, TSF2 (re-encoded)} \\
$1$ & $1.49{\times}10^{-6}$ & $2.29{\times}10^{-7}$ & $1.21{\times}10^{-12}$ & $2.05{\times}10^{-7}$ & $2.13{\times}10^{-7}$ & $\mathbf{2.05{\times}10^{-7}}$ & $8.51{\times}10^{-9}/\mathbf{8.74{\times}10^{-15}}$ & $7/\mathbf{1.00}$ \\
$1/2$ & $6.37{\times}10^{-6}$ & $9.00{\times}10^{-7}$ & $1.14{\times}10^{-11}$ & $1.62{\times}10^{-7}$ & $1.89{\times}10^{-7}$ & $\mathbf{1.62{\times}10^{-7}}$ & $1.61{\times}10^{-8}/\mathbf{5.29{\times}10^{-10}}$ & $7/\mathbf{6.00}$ \\
$1/4$ & $3.08{\times}10^{-5}$ & $4.99{\times}10^{-6}$ & $6.50{\times}10^{-10}$ & $1.35{\times}10^{-7}$ & $1.45{\times}10^{-7}$ & $\mathbf{1.36{\times}10^{-7}}$ & $4.32{\times}10^{-9}/\mathbf{7.77{\times}10^{-11}}$ & $7/\mathbf{6.00}$ \\
$1/8$ & $2.34{\times}10^{-4}$ & $1.31{\times}10^{-5}$ & $3.54{\times}10^{-8}$ & $1.03{\times}10^{-7}$ & $1.34{\times}10^{-7}$ & $\mathbf{1.02{\times}10^{-7}}$ & $4.57{\times}10^{-8}/\mathbf{2.09{\times}10^{-9}}$ & $5/5.00$ \\
$1/16$ & $2.89{\times}10^{-3}$ & $8.10{\times}10^{-5}$ & $2.39{\times}10^{-6}$ & $1.08{\times}10^{-7}$ & $1.32{\times}10^{-7}$ & $\mathbf{1.08{\times}10^{-7}}$ & $2.35{\times}10^{-8}/\mathbf{4.12{\times}10^{-11}}$ & $5/\mathbf{4.00}$ \\
$1/32$ & $4.24{\times}10^{-2}$ & $3.46{\times}10^{-4}$ & $1.00{\times}10^{-4}$ & $1.22{\times}10^{-7}$ & $1.41{\times}10^{-7}$ & $\mathbf{1.22{\times}10^{-7}}$ & $2.49{\times}10^{-8}/\mathbf{6.43{\times}10^{-15}}$ & $5/\mathbf{2.00}$ \\
\bottomrule
\end{tabular}}}
\end{table}

\subsection{Numerical setup}\label{sm:subsec:benchmark_specs}
The five benchmarks in Section~6.6 use periodic Fourier pseudospectral
discretizations retaining all external potentials and couplings, with
Pauli matrices $\boldsymbol{\alpha}=\sigma_1$, $\beta=\sigma_3$:
\par{\footnotesize
\allowdisplaybreaks[1]
\begin{align*}
\text{Cubic NLKG:}\ & \varepsilon^2 u_{tt} - u_{xx} + \varepsilon^{-2}u + u^3 = 0,\quad \Omega=[-16,16], \\
& u_0(x)=\frac{3\sin x}{e^{x^2/2}+e^{-x^2/2}},\quad p_0(x)=\frac{2}{\sqrt{\pi}}e^{-x^2}\ \text{\NTSCsuppcite{bao2019jcp}},\\
\text{Lin./NL Dirac:}\ & i\partial_t\Phi = \varepsilon^{-2}(-i\varepsilon\boldsymbol{\alpha}\cdot\nabla+\beta)\Phi + (VI-\boldsymbol{A}\cdot\boldsymbol{\alpha})\Phi + \gamma|\Phi|^2\Phi,\ \ \gamma\in\{0,1\}, \\
& \Omega=[-16,16],\ V(x)=\tfrac{1-x}{1+x^2},\ A(x)=\tfrac{(x+1)^2}{1+x^2}, \\
& \Phi_0(x)=\big(e^{-x^2/2},e^{-(x-1)^2/2}\big)^{\!\top}\ \text{\NTSCsuppcite{bao2016dirac,bao2017dirac}},\\
\text{KGS ($\lambda\in\{1,4\}$):}\ & i\psi_t + \Delta\psi + \lambda\phi\psi = 0,\quad \varepsilon^2\phi_{tt}-\Delta\phi+\varepsilon^{-2}\phi = \lambda|\psi|^2,\quad \Omega=[0,2\pi), \\
& \psi_0(x)=1+i\tfrac{\sin x}{2-\cos x},\ \phi_0(x)=\tfrac{\cos^2 x}{2(2-\cos x)},\ p_0(x)=\tfrac{\sin x\cos x}{2(2-\cos x)}\ \text{\NTSCsuppcite{cai2023kgs}},\\
\text{KG--Dirac:}\ & i\Psi_t = \varepsilon^{-2}(-i\varepsilon\boldsymbol{\alpha}\cdot\nabla+\omega\beta)\Psi + \omega(VI-\boldsymbol{A}\cdot\boldsymbol{\alpha})\Psi + g\phi\beta\Psi,\quad g=\omega=1,\\
& \varepsilon^2\phi_{tt}-\Delta\phi+\varepsilon^{-2}\phi = g\Psi^*\beta\Psi,\quad \Omega=[-16,16],\ V(x)=\tfrac{1-x}{1+x^2},\ A(x)=-\tfrac{(x+1)^2}{1+x^2},\\
& \Psi_0(x)=\big(e^{-x^2/2},e^{-(x-1)^2/2}\big)^{\!\top},\ \phi_0(x)=e^{-x^2/2},\ p_0(x)=\tfrac{3}{2}e^{-x^2/2}\ \text{\NTSCsuppcite{yi2019kgd}}.
\end{align*}}

For the block-local correction~\eqref{eq:main_block_local_update}, three
pointwise $1\times1$ heads act at the left, midpoint, and right nodes
on the demodulated increment
$\delta z_j=\mathsf D_{\varepsilon,j}(U_j^{(k)}-U_j^{(k-1)})$:
\begin{align*}
\delta y_j = \mathcal{P}_{\rm out}\!\big(&S_H M_0(z_j,\theta_j)\delta z_j^{\rm lo}
  + S_{H/2} M_m(S_{H/2}z_j,\theta_{j+1/2})S_{H/2}\delta z_j^{\rm lo}\\
  &+ M_1(S_H z_j,\theta_{j+1})S_H\delta z_j^{\rm lo}\big),
\end{align*}
where $S_\tau$ is the exact slow-envelope dispersion multiplier,
$\theta_t=(\cos(t/\varepsilon^2),\sin(t/\varepsilon^2))$, and
$\mathcal{P}_{\rm out}$ applies $|\ell_x|\le k_{\rm cut}$ (with
$\Lambda_\varepsilon^{-1}(k)=(1+\varepsilon^2k^2)^{-1/2}$ on KG
channels). Linear dependence on $\delta z_j^{\rm lo}$ guarantees exact
vanishing at fixed points. Each $\varepsilon$ trains for $220$ AdamW
epochs (loss weighted by $\|\delta z\|^{-2}$) on $6$--$10$ synthetic
wave packets (Fourier for KGS, Gaussian mixtures otherwise); see
\cref{sm:tab:benchmark_specs}.

The coarse-compensated form $G_{\mathrm{NT}}=G_{\mathrm{comm}}+\mathcal{R}_\theta$
acts on $z_j^{\rm lo}=\mathcal{P}_{\rm lo}\mathsf{D}_{\varepsilon,j}U_j$
via
\begin{align*}
\mathcal{R}_\theta(U_j) = \mathsf{D}_{\varepsilon,j+1}^{-1}\mathcal{P}_{\rm out}\!\Big(&
  S_H f_{\theta,0}(z_j^{\rm lo},\Theta_j)
  + S_{H/2} f_{\theta,m}(S_{H/2}z_j^{\rm lo},\Theta_{j+1/2}) \\
 &+ f_{\theta,1}(S_H z_j^{\rm lo},\Theta_{j+1})\Big),
\end{align*}
where $\Theta_t$ encodes $\cos(2t/\varepsilon^2),\sin(2t/\varepsilon^2)$
and, for KGS and KG--Dirac, also
$\cos(t/\varepsilon^2),\sin(t/\varepsilon^2)$. The network is fed with
exact nonlinear terms and, for Dirac and KG--Dirac, normalized
$\partial_x z,\partial_{xx}z$.

\begin{table}[tbp]
\centering
\caption{Model configurations for the increment-based tests.}
\label{sm:tab:benchmark_specs}
{\scriptsize\setlength{\tabcolsep}{1.0pt}
\begin{tabular*}{\linewidth}{@{\extracolsep{\fill}}lccccc@{}}
\toprule
Benchmark & $N$, $T$, tol & Fine UA ($P$, $H$) & $k_{\rm cut}$, $w_h$, params & Searched $N_t$ & Seeds \\[-0.2ex]
\midrule
Cubic NLKG & $256$, $1.60$, $10^{-6}$ & NPI3/UA2 ($32$, $0.05$) & $48$, $16$, $1{,}404$ & $\{64..512\}$/$\{256..2048\}$ & 4 \\
Linear Dirac & $128$, $0.50$, $10^{-6}$ & NPI2-JK ($32$, $1/64$) & $40$, $20$, $2{,}568$ & $\{64,128,256,512\}$ & 3 \\
NL Dirac & $128$, $0.50$, $10^{-5}$ & NPI2-JK ($32$, $1/64$) & $40$, $20$, $2{,}928$ & $\{64,128,256,512,1024\}$ & 3 \\
KGS ($\lambda=1$) & $64$, $1.00$, $10^{-6}$ & NPI-FP3 ($32$, $1/32$) & $24$, $20$, $2{,}928$ & $\{64,128,256,512\}$ & 3 \\
KGS ($\lambda=4$) & $64$, $1.00$, $10^{-6}$ & NPI-FP3 ($32$, $1/32$) & $24$, $20$, $2{,}928$ & $\{64,128,256,512\}$ & 3 \\
KG--Dirac & $128$, $0.25$, $10^{-6}$ & TSF2 ($16$, $1/64$) & $56$, $24$, $5{,}004$ & $\{32,64,128,256\}$ & 3 \\
\bottomrule
\end{tabular*}}
\end{table}

\subsection{Timing and stopping criteria}\label{sm:subsec:pinned_r3}
For each case in \cref{sm:tab:pinned_r3_full}, we run four repeats in
three independent sessions, reporting medians, cycle counts (parentheses),
and interquartile ranges (brackets). We compare symmetric splitting
$C_{\mathrm{split2}}$, first-order UA propagation $C_{\mathrm{UA1}}$,
and the faster frozen tangent $D_0$ (zero or training-trajectory), none
using online inference. Asterisks denote missed terminal tolerances
(e.g., premature stopping of $C_{\mathrm{UA1}}$ on weakly coupled KGS
and $C_{\mathrm{split2}}$ on KG--Dirac), $\dagger$ marks continuous
TSF2, and dashes mark untested $\varepsilon=1$ or unqualified NLKG
($\varepsilon=2^{-6}$, $512$ UA2 steps) runs.

\begin{table}[tbp]
\centering
\caption{Median runtimes in milliseconds and cycle counts for 16 cases: Tangent~NT and NeuralTSC.}
\label{sm:tab:pinned_r3_full}
{\scriptsize\setlength{\tabcolsep}{2.4pt}\renewcommand{\arraystretch}{0.95}\resizebox{\linewidth}{!}{%
\begin{tabular}{@{}lccccccc@{}}
\toprule
Benchmark ($\varepsilon$, $N_t$) & Seq.\ UA & C3 & $C_{\mathrm{split2}}$ & $C_{\mathrm{UA1}}$ & $D_0$ & Tangent NT & \textbf{NeuralTSC} \\
\midrule
Lin.\ Dirac ($1$, $512$) & \shortstack{1008.2\\ \tiny[1006,1009]} & \shortstack{412.1 (8)\\ \tiny[376,459]} & \shortstack{\textbf{73.0} (1)\\ \tiny[69,75]} & \shortstack{215.8 (2)\\ \tiny[211,223]} & --- & \shortstack{451.8 (8.0)\\ \tiny[435,527]} & \shortstack{101.0 (1.0)\\ \tiny[100,102]} \\
Lin.\ Dirac ($2^{-5}$, $512$) & \shortstack{1005.7\\ \tiny[1005,1007]} & \shortstack{336.4 (7)\\ \tiny[319,376]} & \shortstack{421.8 (7)\\ \tiny[394,437]} & \shortstack{198.1 (2)\\ \tiny[189,209]} & \shortstack{233.7 (4)\\ \tiny[203,257]} & \shortstack{247.7 (4.0)\\ \tiny[232,255]} & \shortstack{\textbf{132.3} (1.7)\\ \tiny[125,142]} \\
NL Dirac ($1$, $256$) & \shortstack{1087.8\\ \tiny[1087,1092]} & \shortstack{500.5 (9)\\ \tiny[462,548]} & \shortstack{\textbf{65.1} (1)\\ \tiny[64,66]} & \shortstack{327.7 (3)\\ \tiny[321,340]} & --- & \shortstack{422.0 (7.0)\\ \tiny[408,439]} & \shortstack{116.9 (1.0)\\ \tiny[114,119]} \\
NL Dirac ($2^{-5}$, $256$) & \shortstack{1088.0\\ \tiny[1087,1090]} & \shortstack{455.9 (9)\\ \tiny[438,479]} & \shortstack{380.0 (6)\\ \tiny[371,394]} & \shortstack{338.8 (3)\\ \tiny[324,365]} & \shortstack{498.4 (7)\\ \tiny[489,508]} & \shortstack{289.8 (4.7)\\ \tiny[288,305]} & \shortstack{\textbf{121.8} (2.0)\\ \tiny[120,123]} \\
KGS $\lambda{=}1$ ($1$, $128$) & \shortstack{228.9\\ \tiny[229,229]} & \shortstack{131.7 (7)\\ \tiny[130,140]} & \shortstack{\textbf{38.9} (1)\\ \tiny[30,40]} & \shortstack{163.4 (4)\\ \tiny[147,167]} & --- & \shortstack{152.2 (4.7)\\ \tiny[137,160]} & \shortstack{117.7 (3.0)\\ \tiny[110,120]} \\
KGS $\lambda{=}1$ ($0.03$, $64$) & \shortstack{114.9\\ \tiny[115,115]} & \shortstack{37.8 (2)\\ \tiny[34,39]} & \shortstack{117.0 (4)\\ \tiny[113,117]} & \shortstack{44.4${}^{*}$ (1)\\ \tiny[44,45]} & \shortstack{58.1 (2)\\ \tiny[56,63]} & \shortstack{64.3 (2.0)\\ \tiny[61,67]} & \shortstack{\textbf{33.5} (1.3)\\ \tiny[31,38]} \\
KGS $\lambda{=}4$ ($1$, $512$) & \shortstack{918.1\\ \tiny[918,920]} & \shortstack{438.9${}^{*}$ ($>$10)\\ \tiny[431,458]} & \shortstack{\textbf{100.0} (2)\\ \tiny[100,100]} & \shortstack{548.0${}^{*}$ ($>$10)\\ \tiny[542,567]} & --- & \shortstack{469.0 (8.7)\\ \tiny[451,486]} & \shortstack{312.2 (4.0)\\ \tiny[307,313]} \\
KGS $\lambda{=}4$ ($0.03$, $512$) & \shortstack{917.2\\ \tiny[917,918]} & \shortstack{129.9 (3)\\ \tiny[129,131]} & \shortstack{491.8${}^{*}$ ($>$10)\\ \tiny[485,527]} & \shortstack{167.8 (3)\\ \tiny[163,176]} & \shortstack{188.0 (3)\\ \tiny[181,194]} & \shortstack{153.9 (3.3)\\ \tiny[150,167]} & \shortstack{\textbf{76.4} (1.0)\\ \tiny[75,77]} \\
KG--Dirac ($1$, $256$) & \shortstack{2467.1${}^{\dagger}$\\ \tiny[2466,2469]} & \shortstack{1335.6 (7)\\ \tiny[1332,1343]} & \shortstack{\textbf{204.7} (1)\\ \tiny[204,206]} & \shortstack{826.5 (2)\\ \tiny[816,842]} & --- & \shortstack{1204.8 (6.0)\\ \tiny[1193,1218]} & \shortstack{374.9 (1.0)\\ \tiny[373,379]} \\
KG--Dirac ($2^{-5}$, $64$) & \shortstack{637.4${}^{\dagger}$\\ \tiny[637,638]} & \shortstack{380.0 (5)\\ \tiny[380,380]} & \shortstack{429.3${}^{*}$ (5)\\ \tiny[426,433]} & \shortstack{600.2 (2)\\ \tiny[591,619]} & \shortstack{240.9 (3)\\ \tiny[240,241]} & \shortstack{250.1 (3.0)\\ \tiny[249,251]} & \shortstack{\textbf{167.4} (2.0)\\ \tiny[167,169]} \\
NLKG ($1$, NPI3 $256$) & \shortstack{671.3\\ \tiny[670,672]} & \shortstack{256.4 (7)\\ \tiny[234,274]} & \shortstack{\textbf{86.3} (2)\\ \tiny[85,88]} & \shortstack{184.1 (4)\\ \tiny[182,189]} & --- & \shortstack{240.5 (5.0)\\ \tiny[236,243]} & \shortstack{122.6 (2.0)\\ \tiny[120,125]} \\
NLKG ($2^{-4}$, UA2 $1024$) & \shortstack{405.2\\ \tiny[405,406]} & \shortstack{237.3 (9)\\ \tiny[230,242]} & \shortstack{239.0 (8)\\ \tiny[231,243]} & \shortstack{208.5 (6)\\ \tiny[195,217]} & \shortstack{219.3 (7)\\ \tiny[213,224]} & \shortstack{225.6 (6.0)\\ \tiny[219,232]} & \shortstack{\textbf{99.8} (3.0)\\ \tiny[95,104]} \\
NLKG ($2^{-4}$, NPI3 $256$) & \shortstack{603.1\\ \tiny[602,604]} & \shortstack{340.8 (10)\\ \tiny[321,357]} & \shortstack{288.4 (8)\\ \tiny[284,290]} & \shortstack{277.7 (6)\\ \tiny[273,283]} & \shortstack{339.5 (8)\\ \tiny[336,345]} & \shortstack{274.0 (6.0)\\ \tiny[260,288]} & \shortstack{\textbf{145.5} (3.5)\\ \tiny[138,156]} \\
NLKG ($2^{-6}$, UA2 $512$) & \shortstack{201.2\\ \tiny[201,202]} & \shortstack{173.5 (9)\\ \tiny[162,187]} & \shortstack{142.2 (6)\\ \tiny[135,146]} & \shortstack{180.9 (6)\\ \tiny[162,198]} & --- & \shortstack{167.5${}^{*}$ (5.5)\\ \tiny[158,188]} & \shortstack{\textbf{92.2} (3.0)\\ \tiny[84,102]} \\
NLKG ($2^{-6}$, UA2 $1024$) & \shortstack{410.2\\ \tiny[410,411]} & \shortstack{260.1 (10)\\ \tiny[253,268]} & \shortstack{180.3 (6)\\ \tiny[176,186]} & \shortstack{199.4 (6)\\ \tiny[196,203]} & \shortstack{249.3 (8)\\ \tiny[247,254]} & \shortstack{220.1 (6.0)\\ \tiny[215,224]} & \shortstack{\textbf{112.2} (3.5)\\ \tiny[109,139]} \\
NLKG ($2^{-6}$, NPI3 $256$) & \shortstack{613.3\\ \tiny[612,615]} & \shortstack{328.0 (10)\\ \tiny[324,346]} & \shortstack{219.3 (6)\\ \tiny[214,227]} & \shortstack{241.8 (6)\\ \tiny[237,247]} & \shortstack{351.5 (8)\\ \tiny[331,363]} & \shortstack{256.9 (6.0)\\ \tiny[249,261]} & \shortstack{\textbf{161.9} (4.0)\\ \tiny[154,176]} \\
\bottomrule
\end{tabular}}}
\end{table}

On the $105$ convergent runs in \cref{sm:tab:online_1d_stopping}, the
iterate-increment rule $\delta^{(k)}\le c\,\mathrm{tol}$ succeeds in
every run for all three $c$ without an extra sweep, whereas the Schur
residual $\rho_S\le c\,\mathrm{tol}$ matches that reliability only at
$c=0.01$ (parentheses give mean cycle change relative to offline
stopping).

\begin{table}[tbp]
\centering
\caption{Reliability of online stopping by the iterate increment and the C-point Schur residual.}
\label{sm:tab:online_1d_stopping}
{\scriptsize\setlength{\tabcolsep}{2.0pt}
\begin{tabular*}{\linewidth}{@{\extracolsep{\fill}}lccccc@{}}
\toprule
Rule \& $c$ & C3 ($15$) & $C_{\mathrm{split2}}$ ($14$) & $C_{\mathrm{UA1}}$ ($14$) & $D_0$ ($9$) & Tangent NT ($53$) \\
\midrule
Increment $c=1.0$ & \textbf{15/15} ($+0.40$) & \textbf{14/14} ($+0.43$) & \textbf{14/14} ($+0.36$) & \textbf{9/9} ($+0.44$) & \textbf{53/53} ($+0.30$) \\
Increment $c=0.1$ & \textbf{15/15} ($+0.80$) & \textbf{14/14} ($+1.00$) & \textbf{14/14} ($+1.00$) & \textbf{9/9} ($+1.11$) & \textbf{53/53} ($+1.06$) \\
Increment $c=0.01$ & \textbf{15/15} ($+1.07$) & \textbf{14/14} ($+1.71$) & \textbf{14/14} ($+1.64$) & \textbf{9/9} ($+1.67$) & \textbf{53/53} ($+1.81$) \\
\midrule
Schur res.\ $c=1.0$ & 3/15 ($-0.20$) & 7/14 ($+0.21$) & 3/14 ($-0.36$) & 2/9 ($-0.22$) & 14/53 ($-0.06$) \\
Schur res.\ $c=0.1$ & 14/15 ($+0.60$) & 12/14 ($+0.57$) & 11/14 ($+0.36$) & 7/9 ($+0.44$) & 41/53 ($+0.53$) \\
Schur res.\ $c=0.01$ & 15/15 ($+0.93$) & 14/14 ($+1.71$) & 14/14 ($+1.07$) & 9/9 ($+1.44$) & 53/53 ($+1.26$) \\
\bottomrule
\end{tabular*}}
\end{table}

\begin{table}[tbp]
\centering
\caption{Solution times in milliseconds for four stiff problems with shifted and rescaled initial data.}
\label{sm:tab:ood_d0_pinned}
{\scriptsize\setlength{\tabcolsep}{2.2pt}
\begin{tabular*}{\linewidth}{@{\extracolsep{\fill}}lcccc@{}}
\toprule
Stiff nonlinear benchmark ($\varepsilon$, $N_t$) & C3 (ms / cyc) & $D_0$ (ms / cyc) & Tangent NT & \textbf{NeuralTSC} \\
\midrule
NLKG ($2^{-4}$, NPI3 $256$) & 379.9${}^{*}$ ($>$10) & 423.6${}^{*}$ ($>$10) & 395.9 (8.00) & \textbf{220.0} (5.75) \\
NL Dirac ($2^{-5}$, $256$) & 593.0${}^{*}$ ($>$10) & 606.4 (9) & 387.4 (6.33) & \textbf{129.2}${}^{\ddagger}$ (2.00) \\
KGS $\lambda{=}4$ ($0.03$, $512$) & 232.7 (4) & 251.8 (4) & 395.1 (6.00) & \textbf{77.0} (1.00) \\
KG--Dirac ($2^{-5}$, $64$) & 228.7 (3) & 241.1 (3) & 250.5 (3.00) & \textbf{168.0}${}^{\ddagger}$ (2.00) \\
\bottomrule
\end{tabular*}}
\end{table}

\Cref{sm:tab:ood_d0_pinned} tests zero-shot transfer after a $+40\%$
amplitude scale and $12\%$ period shift. The symbol $*$ marks missed
tolerances, and $\ddagger$ marks same-session comparisons with the
uncorrected coarse map. NeuralTSC achieves the lowest runtime in all four
cases, outperforming C3, $D_0$, and Tangent~NT. \Cref{sm:tab:spectral_comp_v4}
isolates the learned term against $G_{\mathrm{comm}}$ alone, using four
seeds for NLKG and three otherwise. Here $e_0$ is the pre-sweep coarse
error versus the embedded fine UA solution. Timings after the slash use
online stopping $\delta^{(k)}\le0.1\,\mathrm{tol}$ and paired in-session
comparisons with identical causal-prefix skipping, except that NLKG uses
the C3 timings above. NeuralTSC saves time in all ten cases at the first
qualifying cycle and in four of the five paired online cases; weakly
coupled KGS is the only exception. All $35$ runs meet both tolerances
online.

\begin{table}[tbp]
\centering
\caption{Cost of NeuralTSC relative to its uncorrected coarse map on ten stiff problems.}
\label{sm:tab:spectral_comp_v4}
{\scriptsize\setlength{\tabcolsep}{1.2pt}\resizebox{\linewidth}{!}{%
\begin{tabular}{@{}lccccccccc@{}}
\toprule
Stiff benchmark ($\varepsilon$, $N_t$) & Base & Base alone (on) & $e_0$ & $\bar K_{\mathrm{NT}}$ & NT [IQR] (ms) & NT on (ms, $K$) & Max err & vs.\ Seq. \\
\midrule
NLKG ($2^{-4}$, UA2 $1024$) & $C_3$ & 237.3 (9) & $1.42{\times}10^{-3}$ & 3.00 & \textbf{99.8} [95,104] & 140.0 (4.5) & $6.61{\times}10^{-7}$ & $4.06\times$ \\
NLKG ($2^{-4}$, NPI3 $256$) & $C_3$ & 340.8 (10) & $1.42{\times}10^{-3}$ & 3.50 & \textbf{145.5} [138,156] & 182.5 (4.5) & $2.68{\times}10^{-7}$ & $4.14\times$ \\
NLKG ($2^{-6}$, UA2 $512$) & $C_3$ & 173.5 (9) & $6.15{\times}10^{-4}$ & 3.00 & \textbf{92.2} [84,102] & 119.3 (4.8) & $8.47{\times}10^{-7}$ & $2.18\times$ \\
NLKG ($2^{-6}$, UA2 $1024$) & $C_3$ & 260.1 (10) & $6.15{\times}10^{-4}$ & 3.50 & \textbf{112.2} [109,139] & 155.0 (4.8) & $4.80{\times}10^{-7}$ & $3.66\times$ \\
NLKG ($2^{-6}$, NPI3 $256$) & $C_3$ & 328.0 (10) & $6.15{\times}10^{-4}$ & 4.00 & \textbf{161.9} [154,176] & 191.4 (4.8) & $1.75{\times}10^{-7}$ & $3.79\times$ \\
Lin.\ Dirac ($2^{-5}$, $512$) & $G_V$ & 169.1 (3) / 220.1 & $1.03{\times}10^{-4}$ & 1.67 & \textbf{132.3} [125,142] & 194.7 (3.0) & $2.90{\times}10^{-7}$ & $7.60\times$ \\
NL Dirac ($2^{-5}$, $256$) & $G_{V,\gamma}$ & 148.9 (3) / 233.7 & $1.68{\times}10^{-3}$ & 2.00 & \textbf{121.8} [120,123] & 179.2 (3.0) & $3.94{\times}10^{-6}$ & $8.93\times$ \\
KGS $\lambda{=}1$ ($0.03$, $64$) & $C_3$ & 36.6 (2) / 48.3 & $2.28{\times}10^{-4}$ & 1.33 & \textbf{33.5} [31,38] & 80.8 (3.0) & $9.85{\times}10^{-7}$ & $3.43\times$ \\
KGS $\lambda{=}4$ ($0.03$, $512$) & $G_{\mathrm{KGS}}$ & 96.9 (2) / 142.5 & $9.28{\times}10^{-5}$ & 1.00 & \textbf{76.4} [75,77] & 121.5 (2.0) & $1.89{\times}10^{-7}$ & $12.00\times$ \\
KG--Dirac ($2^{-5}$, $64$) & $G_V$ & 229.9 (3) / 302.7 & $1.04{\times}10^{-3}$ & 2.00 & \textbf{167.4} [167,169] & 247.1 (3.0) & $8.90{\times}10^{-7}$ & $3.81\times$ \\
\bottomrule
\end{tabular}}}
\end{table}

\subsection{Postprocessing of the discretization error}
\begin{figure}[tbp]
\centering
\includegraphics[width=\linewidth]{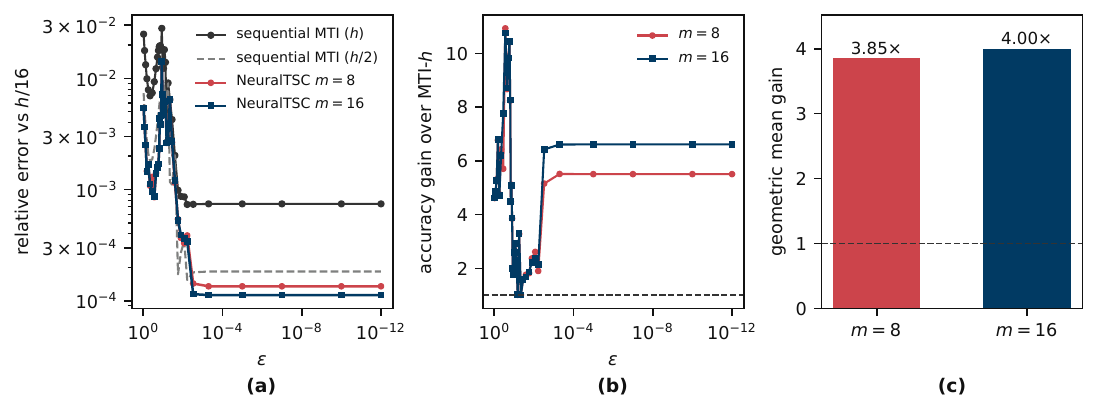}
\caption{Defect postprocessing: (a)~trajectory error; (b)~gain by $\varepsilon$; (c)~geometric mean gain.}
\label{fig:num_accuracy}
\end{figure}

We assess discretization error separately from Schur convergence.
On blind variant~4, \cref{fig:num_accuracy} compares the relative
trajectory $L^2$ errors before and after postprocessing against an
independent MTI-$h/16$ solution. Training excludes all 35 test values
of $\varepsilon$. A gain above one means that postprocessing reduces
the error of sequential MTI-$h$.

\FloatBarrier

\end{document}